\documentclass{article}
\usepackage{microtype,graphicx,booktabs}
\usepackage[hyperfootnotes=false]{hyperref}

\usepackage[preprint]{icml2027}
\ifdefined\ispreprint
  \usepackage{etoolbox}
  \patchcmd{\printAffiliationsAndNotice}
    {\bf AUTHORERR: Missing \textbackslash{}icmlcorrespondingauthor.}
    {}{}{\PackageError{LINE}{Unexpected ICML notice format}{}}
\else
  \icmlcorrespondingauthor{}{}
\fi
\usepackage{amsmath,amssymb,amsfonts,mathtools,amsthm,bm}
\usepackage{multirow,array,enumitem,pifont}

\newcommand{\cmark}{\ding{51}}
\newcommand{\xmark}{\ding{55}}
\newcommand{\method}{\textsc{LINE}}
\newcommand{\R}{\mathbf{R}}
\newcommand{\Q}{\mathbf{Q}}
\newcommand{\Y}{\mathbf{Y}}
\newcommand{\Kmat}{\mathbf{K}}
\newcommand{\Hmat}{\mathbf{H}}
\newcommand{\Pmat}{\mathbf{P}}

\newcommand{\meff}{M_{\mathrm{eff}}}
\newcommand{\simplex}{\Delta}
\newcommand{\ind}{\mathbb{I}}
\newcommand{\KL}{D_{\mathrm{KL}}}
\newcommand{\tr}{\operatorname{tr}}
\newcommand{\vecop}{\operatorname{vec}}

\newcommand{\argmax}{\operatorname*{arg\,max}}
\newcommand{\dist}{\operatorname{dist}}

\newtheorem{definition}{Definition}
\newtheorem{theorem}{Theorem}
\newtheorem{proposition}{Proposition}
\newtheorem{corollary}{Corollary}

\icmltitlerunning{Multiplicity Is Not Diversity: Replication-Invariant Ensemble Clustering}

\begin{document}

\twocolumn[
  \icmltitle{Multiplicity Is Not Diversity: Replication-Invariant Ensemble Clustering}

  \begin{icmlauthorlist}
    \icmlauthor{Jiaxuan Xu}{scu}
    \icmlauthor{Yidan Zhang}{scu}
    \icmlauthor{Yan Chen}{tyut}
    \icmlauthor{Yu Guo}{scu}    
    \icmlauthor{Liang Du}{sxu}
    \icmlauthor{Taiyong Li}{swufe}
    \icmlauthor{Lei Duan}{scuai}
  \end{icmlauthorlist}

  \icmlaffiliation{scu}{School of Computer Science, Sichuan University, Chengdu, Sichuan, China}
  \icmlaffiliation{tyut}{College of Computer Science and Technology, Taiyuan University of Technology, Taiyuan, Shanxi, China}
  \icmlaffiliation{sxu}{School of Computer and Information Technology, Shanxi University, Taiyuan, Shanxi, China}
  \icmlaffiliation{swufe}{School of Computing and Artificial Intelligence, Southwestern University of Finance and Economics, Chengdu, Sichuan, China}
  \icmlaffiliation{scuai}{School of Artificial Intelligence, Sichuan University, Chengdu, Sichuan, China}
  \icmlkeywords{Ensemble clustering, replication invariance, consensus learning, decision redundancy}
  \vskip 0.3in
]
\printAffiliationsAndNotice{}
\ifdefined\ispreprint
  \hypersetup{pdfsubject={Preprint}}
\fi

\begin{abstract}
Ensemble clustering combines multiple base partitions into a consensus, yet most formulations operate on the ensemble as a multiset. Presenting the same decision repeatedly can change the result even though no new decision information is introduced. We study this multiplicity failure in the decision-only setting and formulate \emph{replication invariance}. It requires the optimized consensus to remain unaffected by arbitrary copies of an observed partition. The challenge is to achieve replication invariance while retaining contributions from multiple distinct partitions. We propose \method{}, a rep\textbf{L}ication-\textbf{I}nvariant e\textbf{N}semble clust\textbf{E}ring method that addresses this challenge by coupling consensus fidelity with a geometry of decision redundancy. Each partition is represented by a normalized centered co-assignment kernel, while its fidelity to the consensus is measured by normalized conditional code length. We show that the resulting objective admits a quotient representation over decision-equivalence classes, establishing exact replication invariance. We further derive a redundancy-adjusted effective ensemble size and establish stability under near replication, with a perturbation bound independent of replication multiplicity. In addition, \method{} has linear time complexity with respect to the number of samples, supporting efficient large-scale ensemble clustering. Experiments on twelve datasets demonstrate strong clustering performance and substantially improved robustness to both exact and near replication. The source code is provided in the supplementary material.
\end{abstract}

\section{Introduction}
\label{sec:intro}

Ensemble clustering seeks a consensus partition from multiple base clustering results \citep{Li2026How,Wei2025Self,Zhou2025Fair}. It is particularly useful when the original features are heterogeneous, private, or no longer available, because the consensus can be learned directly from decision information \citep{zheng2025structured,zhang2025toward,chen2025contrastive}. A common intuition is that a larger ensemble provides stronger evidence: agreement across many partitions should make the recovered structure more reliable. This intuition is meaningful only when ensemble cardinality reflects the amount of distinct decision evidence.

In practice, however, a larger ensemble does not necessarily contain more distinct decision evidence \citep{xie2024parameter}. Identical or highly redundant decisions may occur through repeated generation or a replication attack, in which an adversary copies an existing partition to amplify its influence. Such an attack increases ensemble cardinality without adding decision evidence. Nevertheless, additive consensus losses, co-association averages, and voting rules count every occurrence separately, allowing the consensus to change solely with the multiplicity of an existing decision.

This distinction motivates \emph{replication invariance} (RI). Two ensembles that contain the same distinct decisions but differ only in how many times some of them are repeated should represent the same decision evidence. We therefore require ensembles with the same distinct partitions to induce the same set of optimal consensus solutions, regardless of partition multiplicities. However, replication invariance alone does not guarantee meaningful ensemble aggregation. A trivial way to satisfy RI is to rely on only one base partition, which avoids multiplicity effects but also discards the complementary information carried by other decisions \citep{xu2024enhancing,Ji2025Clustering}. Our goal is therefore more demanding: genuinely distinct decisions should be allowed to contribute jointly, while repeated versions of the same decision should not gain additional influence. We further require the consensus to remain stable when such redundant decisions are only approximately, rather than exactly, equivalent.

To meet these requirements, we develop \method{} (rep\textbf{L}ication-\textbf{I}nvariant e\textbf{N}semble clust\textbf{E}ring). For each base partition, we measure its fidelity to the latent consensus by a normalized conditional coding distortion, making partitions with different granularities comparable. We then characterize redundancy among partitions through a label-permutation-invariant geometry of normalized centered co-assignment kernels. The source weights are optimized jointly with the consensus under this geometry, allowing genuinely distinct decisions to contribute together without giving extra influence to exact replicas simply because they are repeated.
The resulting dependency-aware rate--distortion formulation admits a quotient representation over decision-equivalence classes. Consequently, replicating an existing decision changes only how its weight is distributed within the corresponding equivalence class, while leaving the reduced objective and its globally optimal consensus set unchanged. This establishes exact RI. The same geometry further induces a redundancy-adjusted effective ensemble size and yields a near-replication stability bound that is independent of the number of replicas. In addition, \method{} scales linearly with the number of samples for fixed ensemble and consensus sizes, making it suitable for large-scale ensemble clustering.
The main contributions of this paper are:
\begin{itemize}
\item We expose a previously overlooked multiplicity failure in decision-only ensemble clustering: repeating a clustering decision can alter the consensus without introducing new decision information. We formalize invariance to such repetitions as \emph{replication invariance}.

\item We propose \method{}, which separates consensus fidelity from decision redundancy. Normalized conditional coding makes heterogeneous partitions comparable, while a permutation-invariant co-assignment geometry allows distinct decisions to contribute jointly without rewarding repeated ones.

\item We establish theoretical properties of replication-invariant aggregation. We derive a quotient formulation over decision-equivalence classes and prove exact replication leaves the globally optimal consensus set unchanged. We characterize a redundancy-adjusted effective ensemble size and establish a near-replication stability bound independent of replication multiplicity.

\item We develop an efficient optimization scheme whose computation is linear in the number of samples for fixed ensemble and consensus sizes. Experiments on twelve datasets demonstrate competitive clustering performance and robustness to exact and near replication.
\end{itemize}

\section{Related Work}
\label{sec:related}
\textbf{Ensemble clustering.}
Ensemble clustering constructs a consensus through label alignment, co-association, graph partitioning, or spectral methods \citep{Zhou2024Clustering,treder2024ensemble,Hao2024Ensemble}. Large-scale approaches improve efficiency through sparse bipartite, anchor, and hypergraph representations \citep{zhang2025anchor,xu2026large,chen2023regularizing,Xu2026Dynamic,xu2025yacht}, while weighting and ensemble selection methods exploit partition reliability and diversity \citep{bian2024weighted,zhang2022weighted}. Recent theory further relates finite-ensemble performance to bias and diversity \citep{Zhang2025Generalization}. These approaches improve consensus quality and scalability, but generally treat the observed multiplicities of base partitions as part of the given ensemble \citep{Qin2025Latent,Zhang2025Similarity,zhou2024partial}. Although ensemble selection \citep{Ohl2025Discriminative,golalipour2024cluster} can reduce redundancy by retaining a subset of base partitions, it does not require the consensus to remain unchanged when a retained decision is replicated. Replication invariance addresses this different question by requiring arbitrary copies of an observed decision to leave the globally optimal consensus unchanged.

\textbf{Information-theoretic clustering.}
Information-theoretic clustering uses entropy, mutual information, and information-bottleneck objectives to learn compact representations that preserve cluster-relevant structure \citep{hu2024survey,hu2026calibrated,lou2026structure,guo2026ib2mc,hu2025multi}. Recent multi-view studies use variational mutual-information bounds to characterize shared, complementary, and redundant information across views \citep{huang2023generalized,cui2023novel,gao2025deep,Geng2025Explicit,dufumier2025align}. Later work improves the tractability and reliability of these objectives through deterministic estimation and information-guided modality weighting \citep{yan2024differentiable,lou2025peer}, while newer formulations explore contrastive bottlenecks, calibration, sufficiency, and balance \citep{lou2025super,hu2026calibrated,ren2026enhancing,guo2026ib2mc}. These methods primarily operate on feature views and study what information should be retained or combined during representation learning. Our setting instead observes only clustering decisions and asks whether their arbitrary multiplicities can change the resulting consensus.

\section{Replication-Invariant Consensus Learning}
\label{sec:method}
\subsection{Problem Formulation}
\label{sec:setup}

Let $\Pi=\{\pi^{(1)},\ldots,\pi^{(M)}\}$ be an observed ensemble of $M$ partitions over $n$ samples.
Partition $v$ contains $c_v$ clusters and assigns sample $i$ a label $y_i^{(v)}\in[c_v]$.
The decision-only input is $\Y=[\bm y^{(1)},\ldots,\bm y^{(M)}]$, where $\bm y^{(v)}\in[c_v]^n$. \method{} aims to infer a consensus partition with $K$ clusters from $\Y$ that is invariant to the multiplicity of equivalent decisions. Two partitions $\pi^{(u)}$ and $\pi^{(v)}$ are \emph{decision-equivalent}, denoted by $\pi^{(u)}\simeq\pi^{(v)}$, if they induce the same co-assignment relation:
\begin{equation}
\label{eq:decision_equivalence}
\ind[y_i^{(u)}=y_j^{(u)}]
=
\ind[y_i^{(v)}=y_j^{(v)}],
\qquad
\forall i,j.
\end{equation}
Thus partitions that differ only by a permutation of their cluster labels represent the same decision. Let $\Pi_j^{+L}$ be obtained by replacing $\pi^{(j)}$ with $L$ decision-equivalent copies. The two ensembles differ only in the multiplicity of partitions equivalent to $\pi^{(j)}$.

\begin{definition}[Replication invariance]
\label{def:replication}
An ensemble clustering objective is replication invariant if, for every $\Pi$, every $\pi^{(j)}\in\Pi$, and every $L\ge1$, the optimal consensus set is identical for $\Pi$ and $\Pi_j^{+L}$.
\end{definition}
Definition~\ref{def:replication} concerns the optimized consensus objective rather than a particular split of source weights. It first requires a representation in which decision-equivalent partitions induce the same signal for every candidate consensus. A useful ensemble rule must satisfy an additional requirement not contained in RI itself: it should combine support from multiple distinct decisions rather than satisfy the axiom by selecting a single source. We therefore proceed in three steps. We first construct a decision-invariant and granularity-comparable fidelity; we then show why exact RI and non-degenerate source weighting are in tension under index-wise regularization. Finally, we regularize the weighted mean of partition embeddings, so that exact replicas contribute only through their aggregate weight.

\subsection{Decision-Invariant Consensus Fidelity}
\label{sec:fidelity}
Replication invariance first requires equivalent decisions to exert the same fidelity signal on any candidate consensus. A direct comparison of cluster labels is unsuitable because the indices are arbitrary, while unnormalized fitting losses are not comparable when partitions have different cluster numbers or label uncertainties. We therefore characterize consensus fidelity through conditional uncertainty: how much of each partition's uncertainty remains unexplained by the shared consensus?

For sample $i$, let $Z_i\in[K]$ be a latent consensus state with posterior $\bm q_i\in\simplex_K$. The posterior assignment of sample $i$ is $\bm q_i=(q_{i1},\ldots,q_{iK})$, and all posterior assignments form $\Q=[q_{ic}]\in\mathbb R^{n\times K}$. Because the consensus states and the clusters in each observed partition have unrelated indices and may have different cardinalities, imposing a one-to-one correspondence would be inappropriate. Instead, partition $v$ is interpreted as an observation of $Z$ through its own conditional channel:
\begin{equation}
\theta_{r\mid c}^{(v)}
=
p(Y^{(v)}=r\mid Z=c),
\qquad
\bm\theta_{\cdot\mid c}^{(v)}\in\simplex_{c_v}.
\end{equation}
This construction accommodates $c_v\ne K$ without aligning numeric cluster labels across partitions. Its expected conditional code length is:
\begin{equation}
\label{eq:code}
\mathcal C_v(\Q,\bm\Theta^{(v)})
=
-\frac1n
\sum_{i=1}^{n}\sum_{c=1}^{K}
q_{ic}\log\theta_{y_i^{(v)}\mid c}^{(v)}.
\end{equation}
The raw code length is still not comparable across partitions: a partition with larger marginal label entropy has a larger coding scale even when the same fraction of its structure is explained. To measure explanatory quality rather than absolute label uncertainty, we normalize by the marginal entropy:
\begin{equation}
\label{eq:distortion}
\begin{aligned}
D_v(\Q,\bm\Theta^{(v)})
&= \frac{\mathcal C_v(\Q,\bm\Theta^{(v)})}{H(Y^{(v)})},\\
H(Y^{(v)})
&= -\sum_{r=1}^{c_v}p_r^{(v)}\log p_r^{(v)},
\end{aligned}
\end{equation}
where $p_r^{(v)}=n^{-1}\sum_i\ind[y_i^{(v)}=r]$ is the empirical cluster proportion. Partitions with $H(Y^{(v)})=0$ contain no clustering decision and are removed. The fidelity of partition $v$ is then the shortest normalized description attainable through its channel:
\begin{equation}
\label{eq:reduced_distortion}
\begin{aligned}
d_v(\Q)
&\coloneqq \min_{\bm\Theta^{(v)}}D_v(\Q,\bm\Theta^{(v)})\\
&= \frac{H_{\Q}(Y^{(v)}\mid Z)}{H(Y^{(v)})}\in[0,1].
\end{aligned}
\end{equation}
The conditional entropy is evaluated under the soft joint distribution induced by $\Q$ and the observed labels. Thus $d_v(\Q)$ is the fraction of partition uncertainty left unexplained by the consensus: zero means that $Z$ determines partition $v$, whereas one means that $Z$ explains none of its uncertainty. Crucially, conditional and marginal entropies are unchanged by a permutation of the observed labels. Hence decision-equivalent partitions induce the same function $d_v(\Q)$, satisfying the first requirement imposed by replication invariance.

Fidelity, however, only measures how well the observed decisions are predicted from $Z$; it does not express how much object-specific assignment information the consensus retains for that fit. Two consensus posteriors can therefore achieve comparable partition fidelity using different amounts of information. To prefer a compact shared explanation, let $I$ be a uniformly sampled object index, define $p_{\Q}(I=i,Z=c)=q_{ic}/n$, and control the retained assignment information by the rate:
\begin{equation}
\label{eq:rate}
\mathcal R(\Q)
=
I_{\Q}(I;Z).
\end{equation}

With all partition distortions on a common scale, the most direct criterion distributes a unit weight vector $\bm w\in\simplex_M$ over them:
\begin{equation}
\label{eq:rd_objective}
\mathcal F_{\mathrm{RD}}(\Q,\bm w)
=
\tau I_{\Q}(I;Z)
+
\bm d_{\Pi}(\Q)^\top\bm w,
\end{equation}
where $\bm d_{\Pi}(\Q)=(d_1(\Q),\ldots,d_M(\Q))^\top$. This formulation already reveals why exact RI alone is insufficient for useful ensemble aggregation.

\begin{proposition}[Why exact RI alone is insufficient]
\label{prop:ri_tension}
Fix any feasible $\Q$.
\begin{enumerate}[leftmargin=1.5em,label=(\roman*)]
    \item The fidelity-only weight problem satisfies
    \begin{equation}
    \label{eq:linear_simplex}
    \min_{\bm w\in\simplex_M}
    \bm d_{\Pi}(\Q)^\top\bm w
    =
    \min_{v\in[M]}d_v(\Q).
    \end{equation}
    Hence exact replication leaves this value unchanged for every $\Q$, so the fidelity-only reduced objective is exactly RI. If the minimum distortion is unique, however, the unique optimizer is the corresponding simplex vertex, so the rule collapses to a single source.
    \item Consider instead the isotropically regularized problem
    $\bm d_{\Pi}(\Q)^\top\bm w+\lambda\|\bm w\|_2^2$ with $\lambda>0$. If one decision carrying aggregate mass $\alpha$ is represented by $L$ equivalent copies, the minimum within-group quadratic contribution is $\lambda\alpha^2/L$, rather than $\lambda\alpha^2$ for one presentation. Thus the regularized objective is multiplicity-sensitive in general.
\end{enumerate}
\end{proposition}

Proposition~\ref{prop:ri_tension} shows that exact RI alone is insufficient for useful aggregation. Fidelity-only simplex weighting satisfies exact RI through minimum-distortion source selection, whereas generic anti-concentration regularization can reward replication by operating on source indices. We therefore need a regularizer that spreads mass across genuinely distinct decisions, with exact replicas entering only through their aggregate mass.
\subsection{Decision Redundancy Geometry}
\label{sec:geometry}

To determine whether a well-explained partition contributes new or repeated support, redundancy must be measured on clustering decisions rather than on their numeric labels.
A co-assignment relation provides such a representation because it is unchanged by label permutations and remains well defined when cluster numbers differ.
Let $\Hmat^{(v)}\in\{0,1\}^{n\times c_v}$ be the one-hot assignment matrix of partition $v$, and define:
\begin{equation}
\begin{gathered}
\Kmat^{(v)}=\Hmat^{(v)}\Hmat^{(v)\top},\qquad
\Pmat=\mathbf I-\frac1n\mathbf1\mathbf1^\top,\\
\widetilde{\Kmat}^{(v)}=\Pmat\Kmat^{(v)}\Pmat.
\end{gathered}
\end{equation}
The raw co-assignment kernel contains partition-dependent baseline and magnitude effects induced by cluster sizes and label granularity. Centering removes the constant component, while unit normalization prevents these scale effects from being mistaken for structural agreement. For every non-degenerate partition, define
\begin{equation}
\label{eq:phi}
\begin{aligned}
\bm\phi_v
&= \frac{\vecop(\widetilde{\Kmat}^{(v)})}{\|\widetilde{\Kmat}^{(v)}\|_F},\\
R_{uv}
&= \langle\bm\phi_u,\bm\phi_v\rangle
= \frac{\langle\widetilde{\Kmat}^{(u)},\widetilde{\Kmat}^{(v)}\rangle_F}
{\|\widetilde{\Kmat}^{(u)}\|_F\|\widetilde{\Kmat}^{(v)}\|_F}.
\end{aligned}
\end{equation}
The entry $R_{uv}$ therefore measures alignment between two decision structures without requiring equal cluster numbers or aligned labels.
Exact replicas occupy the same point in this geometry, while near replicas remain close.

\begin{proposition}[Redundancy geometry]
\label{prop:R}
For all non-degenerate active partitions,
\begin{equation}
\R\succeq0,
\qquad
0\le R_{uv}\le1,
\qquad
R_{vv}=1.
\end{equation}
Moreover, $\pi^{(u)}\simeq\pi^{(v)}$ implies $\bm\phi_u=\bm\phi_v$ and $R_{uv}=1$.
\end{proposition}

Proposition~\ref{prop:R} supplies the structure needed to resolve Proposition~\ref{prop:ri_tension}. Equivalent decisions occupy the same point, while non-equivalent decisions can occupy different directions; positive semidefiniteness further allows their concentration to be controlled by a convex quadratic form. The key is to regularize the \emph{mean decision direction} rather than the Euclidean norm of the coordinate vector $\bm w$. Exact replicas can then share mass without reducing the penalty simply because more coordinates are available.

\subsection{Replication-Invariant Decision Aggregation}
\label{sec:aggregation}

We interpret $\bm w\in\simplex_M$ as one fixed unit of \emph{decision mass}. Its image in the redundancy geometry is the weighted decision mean
\begin{equation}
\label{eq:kernel_mean}
\begin{aligned}
\bm\mu_{\bm w}&=\sum_{v=1}^{M}w_v\bm\phi_v,\\
\Omega(\bm w;\R)&=\|\bm\mu_{\bm w}\|_2^2=\bm w^\top\R\bm w.
\end{aligned}
\end{equation}
The penalty $\Omega$ discourages concentration on mutually aligned decision directions while allowing mass to spread across less redundant support. Unlike $\|\bm w\|_2^2$, it is insensitive to how a fixed mass is split among exact replicas. Indeed, for any equivalence class $\mathcal C_g$ with aggregate mass $\alpha_g=\sum_{v\in\mathcal C_g}w_v$,
\begin{equation}
\label{eq:replica_block_penalty}
\sum_{u,v\in\mathcal C_g}w_uw_vR_{uv}
=
\left(\sum_{v\in\mathcal C_g}w_v\right)^2
=
\alpha_g^2,
\end{equation}
because $R_{uv}=1$ within the class. The fidelity term has the same class-mass property because all equivalent members share the same $d_v(\Q)$. This geometry-aware regularization therefore discourages single-source collapse without rewarding additional presentations of an existing decision. The resulting \method{} objective is:
\begin{equation}
\label{eq:reduced_objective}
\begin{aligned}
\min_{\Q,\bm w}\quad
\overline{\mathcal F}_{\Pi}(\Q,\bm w)
&= \tau I_{\Q}(I;Z)+\bm d_{\Pi}(\Q)^\top\bm w\\
&\quad +\lambda\bm w^\top\R\bm w\\
\mathrm{s.t.}\quad
&\bm q_i\in\simplex_K,\quad\bm w\in\simplex_M.
\end{aligned}
\end{equation}
The rate term controls the amount of object-specific information retained by the consensus, the distortion term measures how well the consensus explains each observed decision, and the quadratic term regulates how the single unit of decision mass is distributed over decision space. The same $\bm w$ governs fidelity and redundancy, so a source cannot receive one weight for fit and another for dependence.
To determine whether replication can alter the optimized consensus, we minimize over the partition weights:
\begin{equation}
\label{eq:J}
\mathcal J_{\Pi}(\Q)
=
\min_{\bm w\in\simplex_M}
\overline{\mathcal F}_{\Pi}(\Q,\bm w).
\end{equation}
Let $\mathcal C_1,\ldots,\mathcal C_G$ be the equivalence classes of $\Pi$ under $\simeq$. All members of $\mathcal C_g$ share the same distortion function $d_g(\Q)$ and embedding $\bm\phi_g$. Their aggregate mass $\alpha_g$ and class-level Gram matrix $S_{gh}$ are:
\begin{align}
\label{eq:group_mass}
\alpha_g
&=
\sum_{v\in\mathcal C_g}w_v,
\quad
\bm\alpha\in\simplex_G,\quad
S_{gh}=\langle\bm\phi_g,\bm\phi_h\rangle.
\end{align}
The fidelity and redundancy terms therefore depend on each equivalence class only through its aggregate mass $\alpha_g$. Changing its multiplicity can alter how this mass is distributed among equivalent members, but not its class-level contribution.

\begin{theorem}[Quotient representation]
\label{thm:quotient}
For every feasible consensus posterior $\Q$,
\begin{equation}
\label{eq:quotient}
\begin{aligned}
&\mathcal J_{\Pi}(\Q)=\tau I_{\Q}(I;Z)\\
&\quad +\min_{\bm\alpha\in\simplex_G}
\left\{\sum_{g=1}^{G}\alpha_gd_g(\Q)
+\lambda\bm\alpha^\top\mathbf S\bm\alpha\right\}.
\end{aligned}
\end{equation}
Hence $\mathcal J_{\Pi}$ depends on the distinct decision classes and their geometry, but not on their observed multiplicities.
\end{theorem}

Every feasible class mass can be distributed arbitrarily among the members of its class without changing either source-dependent term. Replication therefore changes only the within-class parameterization of $\bm w$, which yields the desired invariance.

\begin{corollary}[Exact replication invariance]
\label{cor:replication}
For any $\Pi$, $\pi^{(j)}\in\Pi$, and $L\ge1$,
\begin{equation}
\mathcal J_{\Pi_j^{+L}}(\Q)
=
\mathcal J_{\Pi}(\Q)
\qquad
\text{for every }\Q.
\end{equation}
Consequently, the two ensembles have identical globally optimal consensus sets and objective values.
\end{corollary}

Replication invariance is an observational property of the supplied decisions. In the decision-only setting, exact replicas introduce no new decision structure beyond the partition already observed and therefore provide no additional decision evidence. Accordingly, \method{} prevents repeated presentations of the same decision from gaining additional influence through multiplicity alone. Corollary~\ref{cor:replication} is also a statement about the reduced objective and its global minimizers.

\section{Experiments}
\label{sec:experiments}

\subsection{Experimental Setup}
\label{sec:exp_setup}
\begin{table}[t]
\centering
\caption{Characteristics of all datasets.}
\label{tab:infor1}
\setlength{\tabcolsep}{2.2pt}
\renewcommand{\arraystretch}{1}
\scriptsize
\begin{tabular*}{\linewidth}{@{\extracolsep{\fill}}llrrr@{}}
\toprule
ID & Dataset & \#Samples & \#Features & \#Classes \\
\midrule
D1  & Optdigits       & 5620    & 64  & 10  \\
D2  & GesturePhase    & 9873    & 32  & 5   \\
D3  & ALOI100         & 10000   & 128 & 100 \\
D4  & Pendigits       & 10992   & 16  & 10  \\
D5  & Nursery         & 12960   & 8   & 5   \\
D6  & DryBean         & 13611   & 16  & 7   \\
D7  & JungleChess2pcs & 44819   & 6   & 3   \\
D8  & SensIT          & 98528   & 50  & 3   \\
D9  & EMNIST          & 280000  & 784 & 10  \\
D10 & MHEALTH         & 343195  & 23  & 12  \\
D11 & NF-ToN-IoT      & 1157994 & 10  & 10  \\
D12 & KDDCup99        & 4898431 & 41  & 23  \\
\bottomrule
\end{tabular*}
\end{table}

\begin{table*}[!t]
\centering
\caption{Clustering performance on D1--D12, measured by ACC, ARI, and NMI (\%). The best results are highlighted in bold.}
\label{tab:overall_d1_d6}
\setlength{\tabcolsep}{5.65pt}
\renewcommand{\arraystretch}{1.05}

\resizebox{\linewidth}{!}{
\begin{tabular}{lccccccccc}
\toprule
\multirow{2}{*}{\textbf{Method}}
& \multicolumn{3}{c}{{Optdigits}}
& \multicolumn{3}{c}{{GesturePhase}}
& \multicolumn{3}{c}{{ALOI100}} \\
\cmidrule(lr){2-4}
\cmidrule(lr){5-7}
\cmidrule(lr){8-10}
& {ACC} & {ARI} & {NMI} & {ACC} & {ARI} & {NMI} & {ACC} & {ARI} & {NMI} \\
\midrule
$k$-means (base clusterings) & $75.55 \pm 6.15$ & $63.47 \pm 5.92$ & $73.36 \pm 2.67$ & $35.51 \pm 1.19$ & $3.19 \pm 0.62$ & $9.82 \pm 0.38$ & $64.80 \pm 1.76$ & $56.66 \pm 1.74$ & $83.76 \pm 0.52$ \\
SEC [\emph{KDD}, 2015] & $60.20 \pm 6.46$ & $46.08 \pm 8.65$ & $65.90 \pm 3.27$ & $33.70 \pm 3.02$ & $1.55 \pm 1.22$ & $5.83 \pm 3.68$ & $54.49 \pm 2.82$ & $25.61 \pm 7.68$ & $78.14 \pm 1.87$ \\
PTGP [\emph{TKDE}, 2016] & $76.61 \pm 3.43$ & $64.46 \pm 3.03$ & $73.23 \pm 1.40$ & $34.88 \pm 0.07$ & $2.92 \pm 0.06$ & $9.66 \pm 0.09$ & $57.41 \pm 1.29$ & $52.23 \pm 0.96$ & $82.10 \pm 0.33$ \\
LWGP [\emph{TCYB}, 2018] & $78.94 \pm 3.00$ & $66.81 \pm 2.85$ & $74.08 \pm 1.33$ & $34.94 \pm 0.05$ & $3.05 \pm 0.07$ & $9.78 \pm 0.10$ & $68.65 \pm 0.98$ & $59.73 \pm 0.70$ & $84.84 \pm 0.21$ \\
USENC [\emph{TKDE}, 2020] & $78.18 \pm 3.03$ & $66.01 \pm 2.50$ & $74.07 \pm 0.83$ & $35.04 \pm 0.30$ & $3.20 \pm 0.27$ & $9.88 \pm 0.14$ & $69.95 \pm 1.92$ & $61.09 \pm 1.68$ & $84.98 \pm 0.42$ \\
ECPCS-MC [\emph{TSMC}, 2021] & $79.09 \pm 2.85$ & $66.65 \pm 3.23$ & $74.37 \pm 1.16$ & $34.89 \pm 0.04$ & $2.92 \pm 0.06$ & $9.65 \pm 0.10$ & $67.53 \pm 1.02$ & $59.17 \pm 1.09$ & $84.64 \pm 0.31$ \\
FastMICE [\emph{TKDE}, 2023] & $78.32 \pm 3.17$ & $65.98 \pm 3.20$ & $74.03 \pm 1.02$ & $35.04 \pm 0.30$ & $3.20 \pm 0.27$ & $9.88 \pm 0.14$ & $64.54 \pm 1.49$ & $56.85 \pm 0.77$ & $83.72 \pm 0.21$ \\
FSEC [\emph{Inf. Fusion}, 2025] & $79.31 \pm 1.58$ & $66.44 \pm 2.40$ & $74.30 \pm 0.54$ & $35.04 \pm 0.30$ & $3.20 \pm 0.27$ & $9.88 \pm 0.14$ & $70.80 \pm 1.11$ & $61.85 \pm 0.84$ & $85.18 \pm 0.19$ \\
CEHM [\emph{AAAI}, 2025] & $74.96 \pm 2.73$ & $61.95 \pm 3.05$ & $72.74 \pm 1.03$ & $34.85 \pm 0.04$ & $2.87 \pm 0.08$ & $9.62 \pm 0.10$ & $68.02 \pm 0.73$ & $59.08 \pm 0.65$ & $84.77 \pm 0.25$ \\
YACHT [\emph{IJCAI}, 2025] & $79.50 \pm 3.13$ & $66.73 \pm 3.80$ & $74.26 \pm 1.44$ & $36.59 \pm 0.70$ & $4.57 \pm 0.97$ & $10.07 \pm 0.59$ & $71.94 \pm 1.18$ & $62.55 \pm 1.17$ & $85.06 \pm 0.33$ \\
RANGE [\emph{CVPR}, 2026] & $79.01 \pm 2.40$ & $66.24 \pm 2.13$ & $73.91 \pm 1.27$ & $36.53 \pm 0.82$ & $\mathbf{5.41 \pm 0.97}$ & $10.47 \pm 0.63$ & $73.21 \pm 0.83$ & $63.35 \pm 1.28$ & $85.36 \pm 0.29$ \\
DREAM [\emph{TKDE}, 2026] & $79.62 \pm 2.05$ & $66.94 \pm 2.71$ & $74.24 \pm 0.98$ & $36.03 \pm 0.55$ & $3.24 \pm 0.55$ & $10.10 \pm 0.23$ & $73.78 \pm 1.19$ & $63.63 \pm 1.21$ & $85.38 \pm 0.36$ \\
\midrule
\textbf{LINE (Ours)} & $\mathbf{81.38 \pm 3.37}$ & $\mathbf{68.79 \pm 3.06}$ & $\mathbf{75.36 \pm 1.69}$ & $\mathbf{37.29 \pm 0.88}$ & $4.95 \pm 1.06$ & $\mathbf{10.83 \pm 0.71}$ & $\mathbf{74.14 \pm 0.85}$ & $\mathbf{63.99 \pm 0.82}$ & $\mathbf{85.57 \pm 0.24}$ \\
\bottomrule
\end{tabular}}
\resizebox{\linewidth}{!}{
\begin{tabular}{lccccccccc}
\multirow{2}{*}{\textbf{Method}}
& \multicolumn{3}{c}{{Pendigits}}
& \multicolumn{3}{c}{{Nursery}}
& \multicolumn{3}{c}{{DryBean}} \\
\cmidrule(lr){2-4}
\cmidrule(lr){5-7}
\cmidrule(lr){8-10}
& {ACC} & {ARI} & {NMI} & {ACC} & {ARI} & {NMI} & {ACC} & {ARI} & {NMI} \\
\midrule
$k$-means (base clusterings) & $68.85 \pm 5.14$ & $54.84 \pm 3.82$ & $67.92 \pm 1.38$ & $10.03 \pm 7.20$ & $3.96 \pm 3.18$ & $19.31 \pm 5.46$ & $56.32 \pm 1.70$ & $38.66 \pm 1.90$ & $51.62 \pm 0.42$ \\
SEC [\emph{KDD}, 2015] & $57.05 \pm 7.36$ & $36.40 \pm 11.10$ & $58.39 \pm 5.38$ & $32.00 \pm 4.54$ & $3.04 \pm 5.30$ & $5.77 \pm 7.20$ & $51.35 \pm 3.87$ & $31.64 \pm 6.49$ & $43.98 \pm 5.95$ \\
PTGP [\emph{TKDE}, 2016] & $72.19 \pm 3.99$ & $56.48 \pm 2.52$ & $68.44 \pm 0.94$ & $33.93 \pm 5.54$ & $4.51 \pm 5.01$ & $7.55 \pm 7.37$ & $55.64 \pm 0.48$ & $36.32 \pm 1.55$ & $51.09 \pm 0.32$ \\
LWGP [\emph{TCYB}, 2018] & $70.22 \pm 4.76$ & $54.96 \pm 3.37$ & $67.99 \pm 1.15$ & $34.92 \pm 5.11$ & $5.76 \pm 5.73$ & $10.69 \pm 8.39$ & $55.12 \pm 0.03$ & $37.70 \pm 0.01$ & $51.29 \pm 0.02$ \\
USENC [\emph{TKDE}, 2020] & $69.01 \pm 3.30$ & $54.26 \pm 1.83$ & $68.02 \pm 0.26$ & $30.06 \pm 4.82$ & $3.59 \pm 4.55$ & $5.66 \pm 5.70$ & $55.77 \pm 1.13$ & $37.77 \pm 1.18$ & $51.22 \pm 0.39$ \\
ECPCS-MC [\emph{TSMC}, 2021] & $68.38 \pm 3.88$ & $54.03 \pm 2.54$ & $67.97 \pm 0.61$ & $35.19 \pm 8.00$ & $\mathbf{12.02 \pm 10.39}$ & $16.12 \pm 12.65$ & $55.12 \pm 0.03$ & $37.70 \pm 0.01$ & $51.30 \pm 0.00$ \\
FastMICE [\emph{TKDE}, 2023] & $70.18 \pm 4.25$ & $54.94 \pm 3.09$ & $68.00 \pm 1.00$ & $28.95 \pm 4.52$ & $3.47 \pm 4.43$ & $5.16 \pm 5.57$ & $55.12 \pm 0.03$ & $37.70 \pm 0.01$ & $51.29 \pm 0.02$ \\
FSEC [\emph{Inf. Fusion}, 2025] & $69.42 \pm 4.07$ & $54.67 \pm 2.56$ & $68.14 \pm 0.48$ & $29.00 \pm 4.54$ & $3.62 \pm 4.45$ & $5.59 \pm 5.60$ & $56.82 \pm 1.81$ & $38.35 \pm 0.75$ & $50.98 \pm 0.38$ \\
CEHM [\emph{AAAI}, 2025] & $67.33 \pm 2.52$ & $52.82 \pm 2.35$ & $67.17 \pm 1.32$ & $32.66 \pm 4.86$ & $3.12 \pm 5.27$ & $6.63 \pm 7.94$ & $55.12 \pm 0.03$ & $37.70 \pm 0.01$ & $51.30 \pm 0.00$ \\
YACHT [\emph{IJCAI}, 2025] & $71.30 \pm 3.65$ & $56.11 \pm 3.26$ & $67.26 \pm 1.28$ & $33.43 \pm 9.92$ & $7.96 \pm 12.25$ & $11.30 \pm 13.35$ & $55.42 \pm 3.81$ & $37.12 \pm 1.49$ & $50.67 \pm 0.22$ \\
RANGE [\emph{CVPR}, 2026] & $72.96 \pm 3.42$ & $55.65 \pm 2.92$ & $67.94 \pm 1.08$ & $30.91 \pm 5.59$ & $5.27 \pm 5.91$ & $7.72 \pm 8.49$ & $55.87 \pm 2.42$ & $37.54 \pm 0.89$ & $50.95 \pm 0.30$ \\
DREAM [\emph{TKDE}, 2026] & $72.78 \pm 4.47$ & $56.58 \pm 3.68$ & $67.94 \pm 1.68$ & $32.97 \pm 5.65$ & $4.94 \pm 4.46$ & $8.00 \pm 7.77$ & $59.33 \pm 2.15$ & $38.91 \pm 2.71$ & $50.67 \pm 0.62$ \\
\midrule
\textbf{LINE (Ours)} & $\mathbf{74.34 \pm 0.24}$ & $\mathbf{57.80 \pm 0.48}$ & $\mathbf{68.63 \pm 0.54}$ & $\mathbf{37.32 \pm 9.75}$ & $11.36 \pm 11.63$ & $\mathbf{17.25 \pm 17.41}$ & $\mathbf{60.14 \pm 0.32}$ & $\mathbf{39.79 \pm 0.26}$ & $\mathbf{51.87 \pm 0.13}$ \\
\bottomrule
\end{tabular}}

\resizebox{\linewidth}{!}{
\begin{tabular}{lccccccccc}

\multirow{2}{*}{\textbf{Method}}
& \multicolumn{3}{c}{{JungleChess2pcs}}
& \multicolumn{3}{c}{{SensIT}}
& \multicolumn{3}{c}{{EMNIST}} \\
\cmidrule(lr){2-4}
\cmidrule(lr){5-7}
\cmidrule(lr){8-10}
& {ACC} & {ARI} & {NMI} & {ACC} & {ARI} & {NMI} & {ACC} & {ARI} & {NMI} \\
\midrule
$k$-means (base clusterings) & $9.64 \pm 9.06$ & $1.85 \pm 1.82$ & $8.83 \pm 1.42$ & $65.70 \pm 1.86$ & $33.89 \pm 1.76$ & $29.07 \pm 1.50$ & $54.27 \pm 3.89$ & $37.27 \pm 2.94$ & $48.94 \pm 1.82$ \\
SEC [\emph{KDD}, 2015] & $46.85 \pm 3.72$ & $2.62 \pm 2.99$ & $3.01 \pm 1.30$ & $60.36 \pm 7.55$ & $23.84 \pm 15.64$ & $21.56 \pm 13.16$ & $51.13 \pm 3.94$ & $34.27 \pm 3.42$ & $47.92 \pm 1.60$ \\
PTGP [\emph{TKDE}, 2016] & $41.28 \pm 1.67$ & $1.84 \pm 0.23$ & $1.25 \pm 0.03$ & $65.71 \pm 1.29$ & $34.41 \pm 1.10$ & $29.32 \pm 0.65$ & $53.44 \pm 2.95$ & $36.99 \pm 2.11$ & $48.99 \pm 1.02$ \\
LWGP [\emph{TCYB}, 2018] & $41.28 \pm 1.67$ & $1.84 \pm 0.23$ & $1.25 \pm 0.03$ & $64.74 \pm 1.18$ & $32.52 \pm 1.21$ & $30.12 \pm 0.66$ & $52.01 \pm 3.22$ & $35.27 \pm 3.20$ & $47.93 \pm 1.69$ \\
USENC [\emph{TKDE}, 2020] & $40.95 \pm 1.56$ & $1.89 \pm 0.21$ & $1.26 \pm 0.03$ & $64.37 \pm 0.00$ & $32.14 \pm 0.00$ & $30.31 \pm 0.00$ & $53.92 \pm 4.53$ & $37.63 \pm 3.02$ & $49.49 \pm 2.05$ \\
ECPCS-MC [\emph{TSMC}, 2021] & $40.95 \pm 1.56$ & $1.89 \pm 0.21$ & $1.26 \pm 0.03$ & $65.46 \pm 1.43$ & $33.41 \pm 1.73$ & $30.14 \pm 0.25$ & $55.35 \pm 3.56$ & $38.73 \pm 2.97$ & $50.11 \pm 1.73$ \\
FastMICE [\emph{TKDE}, 2023] & $41.28 \pm 1.67$ & $1.84 \pm 0.23$ & $1.25 \pm 0.03$ & $64.58 \pm 0.66$ & $32.31 \pm 0.52$ & $30.30 \pm 0.02$ & $55.82 \pm 3.01$ & $38.89 \pm 2.53$ & $49.88 \pm 1.48$ \\
FSEC [\emph{Inf. Fusion}, 2025] & $41.28 \pm 1.67$ & $1.84 \pm 0.23$ & $1.25 \pm 0.03$ & $64.58 \pm 0.66$ & $32.31 \pm 0.52$ & $30.30 \pm 0.02$ & $55.34 \pm 3.50$ & $38.81 \pm 3.00$ & $49.88 \pm 1.77$ \\
CEHM [\emph{AAAI}, 2025] & $41.80 \pm 1.95$ & $2.11 \pm 0.58$ & $1.38 \pm 0.28$ & $64.07 \pm 1.14$ & $32.20 \pm 1.13$ & $30.32 \pm 0.31$ & $54.79 \pm 1.87$ & $37.93 \pm 1.32$ & $49.09 \pm 0.77$ \\
YACHT [\emph{IJCAI}, 2025] & $45.55 \pm 5.70$ & $2.92 \pm 2.78$ & $4.37 \pm 2.71$ & $64.67 \pm 1.57$ & $33.76 \pm 1.94$ & $29.16 \pm 1.18$ & $55.81 \pm 3.90$ & $38.72 \pm 2.91$ & $50.13 \pm 1.36$ \\
RANGE [\emph{CVPR}, 2026] & $44.17 \pm 2.44$ & $2.95 \pm 1.31$ & $4.27 \pm 2.20$ & $67.30 \pm 1.10$ & $34.80 \pm 1.79$ & $30.04 \pm 0.28$ & $57.64 \pm 1.93$ & $\mathbf{40.46 \pm 2.20}$ & $50.75 \pm 1.43$ \\
DREAM [\emph{TKDE}, 2026] & $\mathbf{50.47 \pm 3.76}$ & $3.95 \pm 3.79$ & $5.41 \pm 2.33$ & $66.80 \pm 2.23$ & $35.68 \pm 1.07$ & $\mathbf{30.81 \pm 0.02}$ & $56.95 \pm 3.05$ & $39.89 \pm 2.65$ & $50.61 \pm 1.45$ \\
\midrule
\textbf{LINE (Ours)} & $49.97 \pm 7.35$ & $\mathbf{7.36 \pm 6.82}$ & $\mathbf{6.81 \pm 5.65}$ & $\mathbf{67.60 \pm 0.14}$ & $\mathbf{36.51 \pm 0.45}$ & $29.50 \pm 0.20$ & $\mathbf{57.84 \pm 3.61}$ & $40.22 \pm 2.50$ & $\mathbf{50.92 \pm 1.47}$ \\
\bottomrule
\end{tabular}}

\resizebox{\linewidth}{!}{
\begin{tabular}{lccccccccc}
\multirow{2}{*}{\textbf{Method}}
& \multicolumn{3}{c}{{MHEALTH}}
& \multicolumn{3}{c}{{NF-ToN-IoT}}
& \multicolumn{3}{c}{{KDDCup99}} \\
\cmidrule(lr){2-4}
\cmidrule(lr){5-7}
\cmidrule(lr){8-10}
& {ACC} & {ARI} & {NMI} & {ACC} & {ARI} & {NMI} & {ACC} & {ARI} & {NMI} \\
\midrule
$k$-means (base clusterings) & $24.45 \pm 4.58$ & $18.49 \pm 6.32$ & $37.92 \pm 5.04$ & $43.35 \pm 4.96$ & $3.53 \pm 4.71$ & $8.33 \pm 10.73$ & $58.99 \pm 3.89$ & $4.18 \pm 13.26$ & $5.48 \pm 11.95$ \\
SEC [\emph{KDD}, 2015] & $24.90 \pm 5.02$ & $11.68 \pm 4.72$ & $30.43 \pm 5.68$ & $49.46 \pm 3.40$ & $8.84 \pm 3.11$ & $20.56 \pm 7.23$ & $69.93 \pm 10.80$ & $42.23 \pm 37.40$ & $39.37 \pm 33.88$ \\
PTGP [\emph{TKDE}, 2016] & $21.22 \pm 1.16$ & $9.53 \pm 1.48$ & $30.45 \pm 1.32$ & $\mathbf{50.26 \pm 0.32}$ & $10.25 \pm 0.64$ & $23.64 \pm 1.08$ & $62.64 \pm 9.34$ & $17.42 \pm 30.90$ & $17.99 \pm 26.48$ \\
LWGP [\emph{TCYB}, 2018] & $23.05 \pm 2.18$ & $12.40 \pm 2.27$ & $32.32 \pm 2.09$ & $39.94 \pm 0.03$ & $0.10 \pm 0.00$ & $0.55 \pm 0.00$ & $57.64 \pm 0.45$ & $0.75 \pm 1.11$ & $1.64 \pm 2.08$ \\
USENC [\emph{TKDE}, 2020] & $25.09 \pm 2.49$ & $14.27 \pm 2.63$ & $34.11 \pm 2.08$ & $47.28 \pm 5.12$ & $7.23 \pm 4.96$ & $16.69 \pm 11.17$ & $68.17 \pm 10.91$ & $36.32 \pm 36.50$ & $34.38 \pm 30.70$ \\
ECPCS-MC [\emph{TSMC}, 2021] & $20.86 \pm 0.92$ & $9.00 \pm 0.84$ & $28.90 \pm 0.75$ & $48.31 \pm 4.42$ & $7.93 \pm 4.13$ & $18.49 \pm 9.47$ & $58.23 \pm 0.08$ & $1.82 \pm 0.26$ & $3.92 \pm 0.47$ \\
FastMICE [\emph{TKDE}, 2023] & $25.75 \pm 1.88$ & $15.31 \pm 2.13$ & $34.66 \pm 1.59$ & $45.46 \pm 5.48$ & $5.26 \pm 5.30$ & $12.38 \pm 11.79$ & $61.98 \pm 7.43$ & $14.12 \pm 24.49$ & $15.62 \pm 20.76$ \\
FSEC [\emph{Inf. Fusion}, 2025] & $24.42 \pm 2.09$ & $13.96 \pm 2.45$ & $33.79 \pm 2.04$ & $46.23 \pm 5.48$ & $6.25 \pm 5.32$ & $14.45 \pm 11.99$ & $70.36 \pm 10.95$ & $43.67 \pm 36.58$ & $40.58 \pm 30.79$ \\
CEHM [\emph{AAAI}, 2025] & $16.69 \pm 2.47$ & $4.70 \pm 1.91$ & $23.49 \pm 4.36$ & $39.93 \pm 0.06$ & $0.08 \pm 0.03$ & $0.45 \pm 0.16$ & $57.72 \pm 0.40$ & $0.64 \pm 0.63$ & $1.28 \pm 1.25$ \\
YACHT [\emph{IJCAI}, 2025] & $33.31 \pm 4.89$ & $22.22 \pm 4.68$ & $37.32 \pm 3.58$ & $48.99 \pm 0.61$ & $9.86 \pm 1.00$ & $22.31 \pm 1.42$ & -- & -- & -- \\
RANGE [\emph{CVPR}, 2026] & $22.70 \pm 3.49$ & $11.47 \pm 3.31$ & $31.29 \pm 2.30$ & $49.02 \pm 0.38$ & $9.41 \pm 0.53$ & $22.94 \pm 1.03$ & $70.35 \pm 10.97$ & $\mathbf{44.03 \pm 36.37}$ & $40.74 \pm 30.19$ \\
DREAM [\emph{TKDE}, 2026] & $31.45 \pm 5.89$ & $21.03 \pm 5.50$ & $37.54 \pm 4.31$ & $40.94 \pm 3.33$ & $1.07 \pm 3.10$ & $2.76 \pm 7.10$ & $58.17 \pm 0.10$ & $1.46 \pm 0.19$ & $2.99 \pm 0.49$ \\
\midrule
\textbf{LINE (Ours)} & $\mathbf{34.38 \pm 1.64}$ & $\mathbf{23.67 \pm 2.03}$ & $\mathbf{38.36 \pm 2.60}$ & $50.11 \pm 0.39$ & $\mathbf{10.30 \pm 0.53}$ & $\mathbf{23.75 \pm 1.01}$ & $\mathbf{70.68 \pm 11.05}$ & $43.97 \pm 36.35$ & $\mathbf{41.17 \pm 30.62}$ \\
\bottomrule
\end{tabular}}
\end{table*}

\begin{figure*}[!t]
\centering
\begin{tabular}{@{}c@{\hspace{.03\linewidth}}c@{\hspace{.03\linewidth}}c@{\hspace{.03\linewidth}}c@{}}
\includegraphics[width=0.21\linewidth]{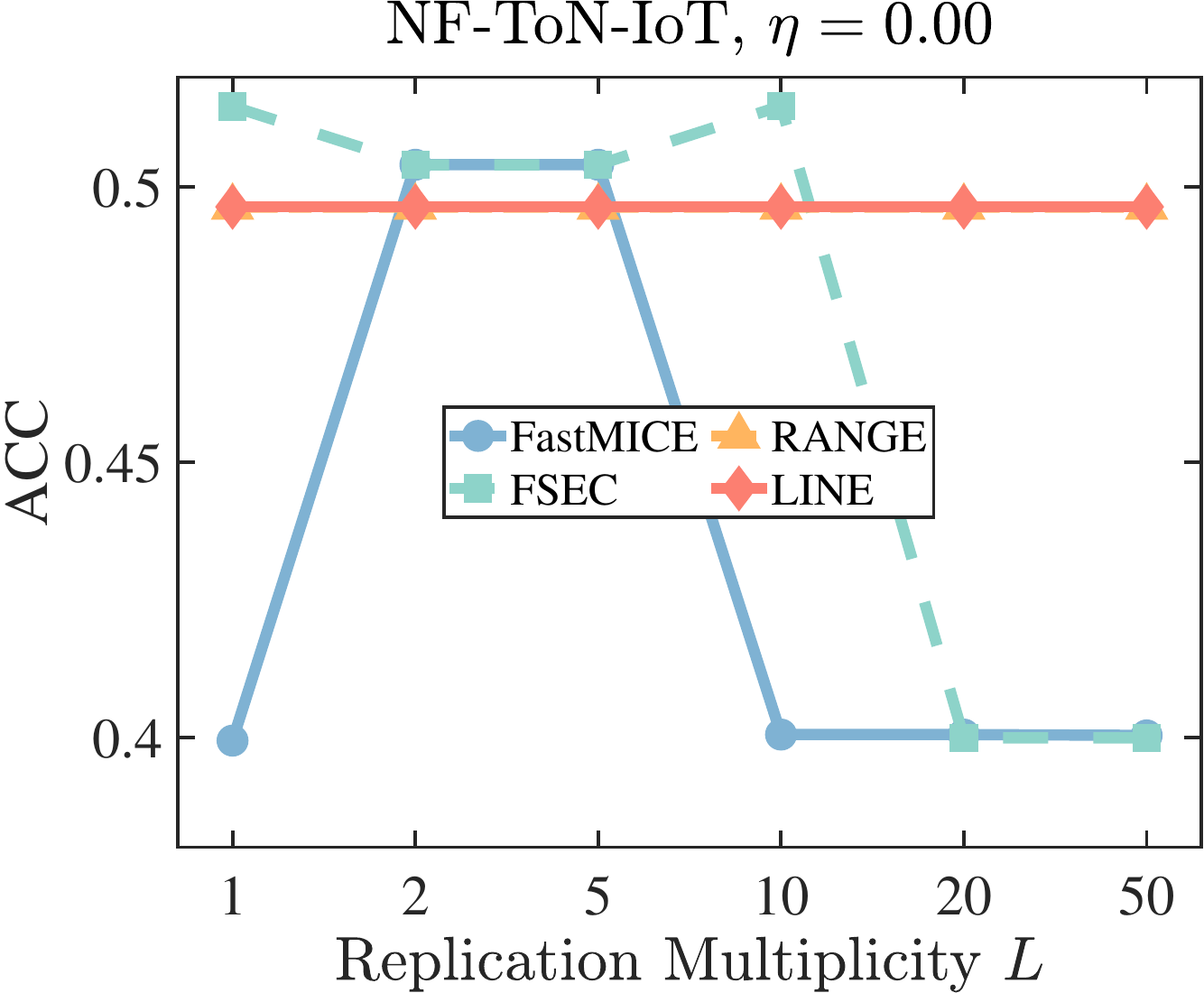}&
\includegraphics[width=0.21\linewidth]{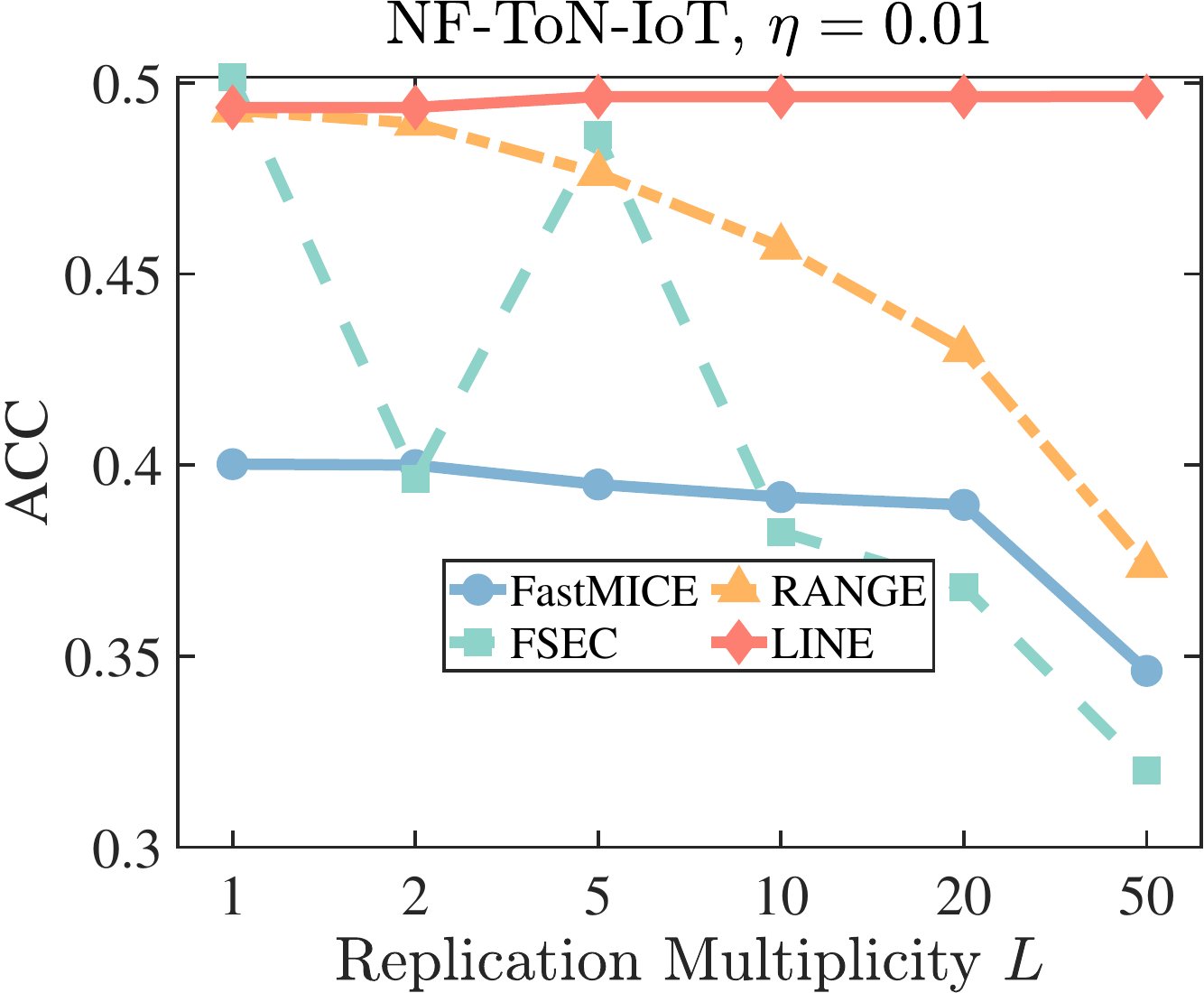}&
\includegraphics[width=0.21\linewidth]{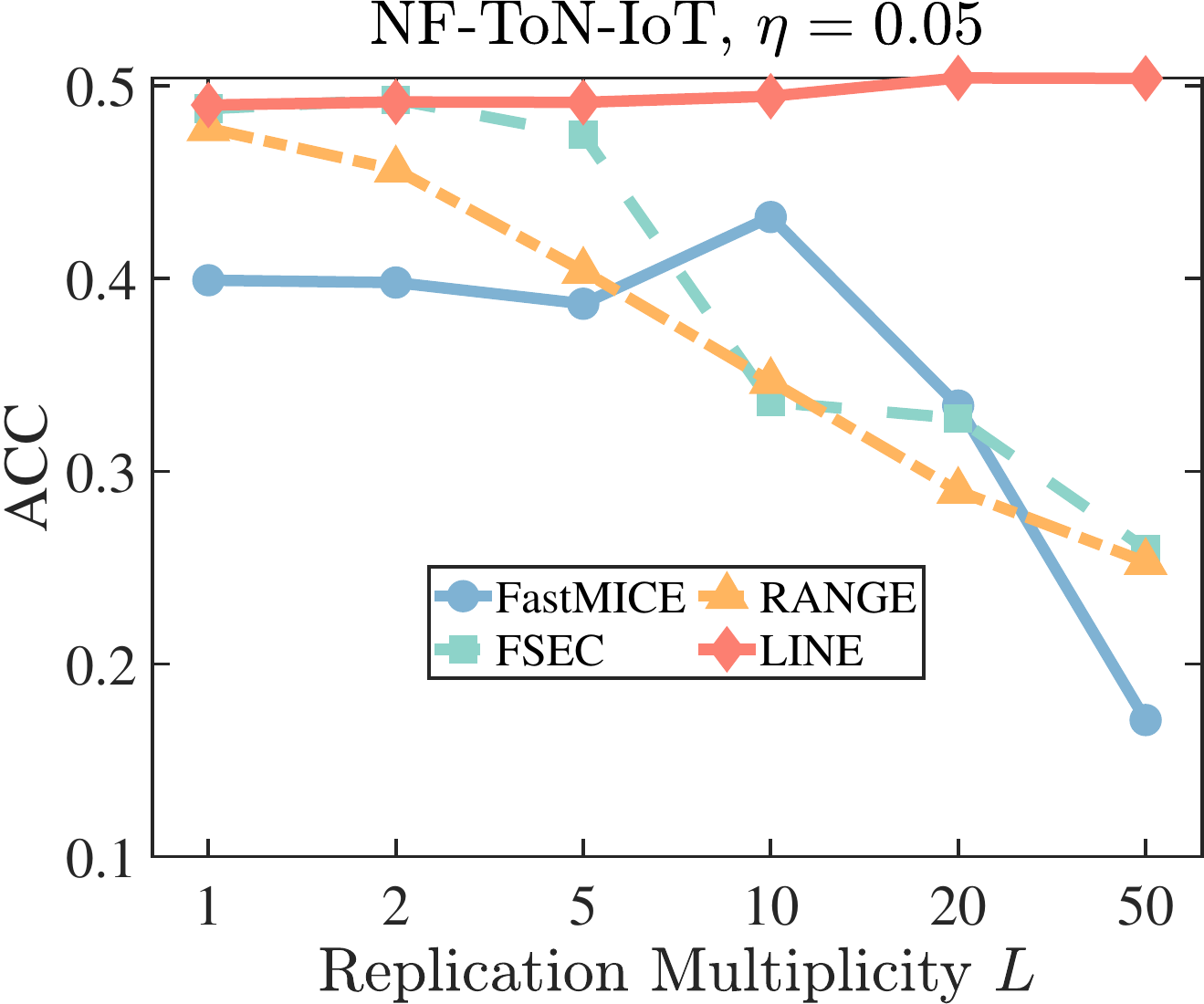}&
\includegraphics[width=0.21\linewidth]{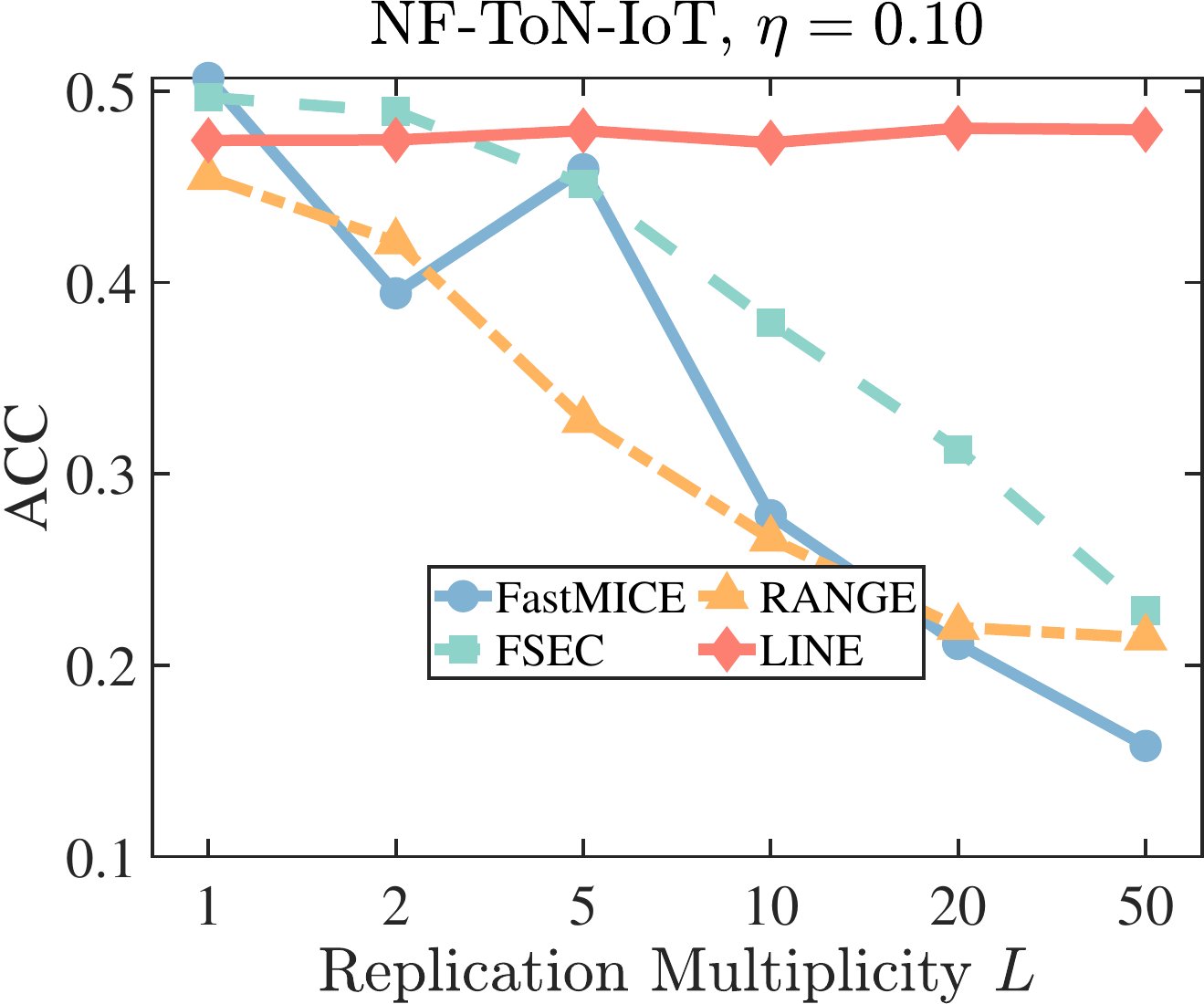}\\
(a) $\eta=0.00$ & (b) $\eta=0.01$ & (c) $\eta=0.05$ & (d) $\eta=0.10$
\end{tabular}
\caption{ACC on NF-ToN-IoT across replication multiplicities $L$ under different $\eta$ values.}\label{fig:replication}
\end{figure*}

\textbf{Datasets and Ensemble Construction.} We evaluate \method{} on twelve benchmark datasets spanning different data domains and scales. Their statistics are summarized in Table~\ref{tab:infor1}, and detailed descriptions are provided in the Appendix. Following the widely adopted setting in ensemble clustering~\citep{huang2021enhanced,xu2024enhancing}, we independently run $k$-means 100 times on each dataset to construct a pool of candidate base partitions. An ensemble contains $M=20$ base partitions sampled from this pool. We independently construct ten such ensembles and report the mean and standard deviation over the ten trials. Within each trial, all competing methods receive exactly the same set of observed partitions, thereby removing differences caused by the random generation of the ensemble. \textbf{Comparison Methods.} We compare LINE with eleven representative ensemble clustering methods: SEC \citep{liu2015spectral}, PTGP \citep{huang2016probability}, LWGP \citep{huang2018locally}, U-SENC \citep{huang2020usenc}, ECPCS-MC \citep{huang2021enhanced}, FastMICE \citep{huang2023fastmice}, FSEC \citep{zhang2025anchor}, CEHM \citep{li2025k}, YACHT \citep{xu2025yacht}, RANGE \citep{xu2026large}, and DREAM \citep{Xu2026Dynamic}.
For all competing methods, the hyperparameters are set according to the
recommendations in the original papers or released implementations.
\textbf{Evaluation Metrics.}
Clustering performance is evaluated using three widely adopted metrics:
clustering accuracy (ACC), normalized mutual information (NMI), and
adjusted Rand index (ARI). Higher values indicate better clustering
performance. The reported results are presented as the mean and standard
deviation over ten independent trials.
\textbf{Implementation Details.}
For \method{}, $\tau$ is varied over
$\{0.01, 0.02, 0.04, 0.08, 0.1, 0.2\}$ and $\lambda$ over
$\{0.1, 0.5, 1, 2, 5, 10\}$. Their sensitivity is further investigated
in Section~\ref{sec:exp_ablation}. The optimization is terminated when
the relative change of the objective value falls below a predefined
tolerance or the maximum number of iterations is reached. All methods
are evaluated under the same computing environment.

\subsection{Overall Clustering Performance}
\label{sec:exp_overall}
Table~\ref{tab:overall_d1_d6} reports the clustering performance on the original ensembles.
Overall, \method{} achieves the best mean result in 29 of the 36 dataset--metric comparisons, indicating that its replication-invariant formulation does not compromise consensus quality in the standard setting.
The advantage can be attributed to two aspects of the model.
First, the normalized conditional-entropy fidelity places partitions with different cluster granularities on a comparable scale, avoiding a systematic preference induced by their intrinsic label uncertainty.
Second, the redundancy geometry prevents highly overlapping decisions from receiving excessive aggregate support merely because they appear as separate ensemble members.
In contrast, conventional graph- or weight-based consensus methods mainly operate on the observed ensemble members and do not explicitly distinguish distinct decision support from redundant evidence, which may bias the consensus toward repeatedly represented structures.
This distinction is relevant even without artificial replication, since independently generated base partitions may still encode strongly overlapping decisions.
Recent methods such as YACHT, RANGE, and DREAM remain competitive on several datasets, but their advantages are less consistent across the three metrics.
For instance, on JungleChess2pcs and NF-ToN-IoT, \method{} does not attain the highest ACC but achieves the best ARI and NMI, suggesting a better recovery of the overall partition structure.
Overall, these results support the effectiveness of the proposed aggregation principle under ordinary ensembles, while its behavior under controlled replication is examined next.

\begin{table*}[!t]
\centering
\caption{Ablation results for \method{} on D1--D12 in ACC, ARI, and NMI (\%). The best results are in bold.}
\label{tab:ablation}
\setlength{\tabcolsep}{2.5pt}
\renewcommand{\arraystretch}{1.05}

\resizebox{\linewidth}{!}{
\begin{tabular}{lcccccccccccccccccccccc}
\toprule
\multirow{2}{*}{\textbf{Variant}}
& \multicolumn{4}{c}{\textbf{Components}}
& \multicolumn{3}{c}{\textbf{D1}}
& \multicolumn{3}{c}{\textbf{D2}}
& \multicolumn{3}{c}{\textbf{D3}}
& \multicolumn{3}{c}{\textbf{D4}}
& \multicolumn{3}{c}{\textbf{D5}}
& \multicolumn{3}{c}{\textbf{D6}} \\
\cmidrule(lr){2-5}
\cmidrule(lr){6-8}
\cmidrule(lr){9-11}
\cmidrule(lr){12-14}
\cmidrule(lr){15-17}
\cmidrule(lr){18-20}
\cmidrule(lr){21-23}

& Norm. & Rate & Geom. & Quad.
& ACC & ARI & NMI
& ACC & ARI & NMI
& ACC & ARI & NMI
& ACC & ARI & NMI
& ACC & ARI & NMI
& ACC & ARI & NMI \\
\midrule

{w/o Normalization}
&  & \checkmark & \checkmark & \checkmark
& 80.41 & 66.79 & 74.25
& 36.35 & 4.92 & 8.81
& 73.05 & 62.95 & 84.56
& 74.12 & 56.62 & 67.47
& 36.09 & 9.57 & 15.06
& 58.27 & 39.10 & 51.64 \\

{w/o Rate}
& \checkmark &  & \checkmark & \checkmark
& 80.40 & 67.80 & 75.34
& 36.25 & {4.95} & 9.23
& 72.12 & 62.55 & 84.35
& 73.78 & 57.57 & 66.40
& 32.29 & 6.15 & 9.49
& 58.14 & 39.12 & 51.64 \\

{w/o Decision Geometry}
& \checkmark & \checkmark &  & \checkmark
& 80.17 & 67.68 & 74.48
& 34.95 & 3.09 & 9.84
& \textbf{74.25} & 63.00 & 84.60
& 74.01 & 56.35 & 67.92
& 34.19 & 7.11 & 11.26
& 56.71 & 38.02 & 51.68 \\

{w/o Redundancy Penalty}
& \checkmark & \checkmark &  &
& 80.23 & 67.85 & 74.74
& 34.88 & 2.93 & 9.66
& 66.85 & 57.55 & 83.98
& 73.20 & 56.10 & 67.11
& 32.89 & 6.19 & 9.73
& 56.72 & 38.02 & 51.68 \\

\midrule
{\method{}}
& \checkmark & \checkmark & \checkmark & \checkmark
& \textbf{81.38} & \textbf{68.79} & \textbf{75.36}
& \textbf{37.29} & \textbf{4.95} & \textbf{10.83}
& 74.14 & \textbf{63.99} & \textbf{85.57}
& \textbf{74.34} & \textbf{57.80} & \textbf{68.63}
& \textbf{37.32} & \textbf{11.36} & \textbf{17.25}
& \textbf{60.14} & \textbf{39.79} & \textbf{51.87} \\
\bottomrule
\end{tabular}
}

\vspace{2mm}

\resizebox{\linewidth}{!}{
\begin{tabular}{lcccccccccccccccccccccc}
\toprule
\multirow{2}{*}{\textbf{Variant}}
& \multicolumn{4}{c}{\textbf{Components}}
& \multicolumn{3}{c}{\textbf{D7}}
& \multicolumn{3}{c}{\textbf{D8}}
& \multicolumn{3}{c}{\textbf{D9}}
& \multicolumn{3}{c}{\textbf{D10}}
& \multicolumn{3}{c}{\textbf{D11}}
& \multicolumn{3}{c}{\textbf{D12}} \\
\cmidrule(lr){2-5}
\cmidrule(lr){6-8}
\cmidrule(lr){9-11}
\cmidrule(lr){12-14}
\cmidrule(lr){15-17}
\cmidrule(lr){18-20}
\cmidrule(lr){21-23}

& Norm. & Rate & Geom. & Quad.
& ACC & ARI & NMI
& ACC & ARI & NMI
& ACC & ARI & NMI
& ACC & ARI & NMI
& ACC & ARI & NMI
& ACC & ARI & NMI \\
\midrule

{w/o Normalization}
&  & \checkmark & \checkmark & \checkmark
& 49.58 & 7.14 & 6.69
& {67.60} & {36.51} & 29.50
& 56.82 & 39.22 & 49.92
& 33.39 & 22.50 & 37.18
& 49.11 & 9.90 & 22.98
& 69.80 & 43.85 & 40.90 \\

{w/o Rate}
& \checkmark &  & \checkmark & \checkmark
& 49.88 & 7.23 & 6.70
& {67.60} & {36.51} & 29.50
& 56.80 & 39.07 & 49.70
& 33.16 & 22.27 & 37.11
& 49.03 & 9.41 & 22.94
& 69.68 & 42.00 & 39.15 \\

{w/o Decision Geometry}
& \checkmark & \checkmark &  & \checkmark
& 47.40 & 3.76 & 4.52
& 64.98 & 32.89 & \textbf{30.20}
& 55.55 & 39.03 & 50.12
& 33.66 & 22.80 & \textbf{41.38}
& 49.41 & 9.91 & 22.99
& 69.48 & 41.95 & 40.26 \\

{w/o Redundancy Penalty}
& \checkmark & \checkmark &  &
& 47.74 & 3.75 & 4.39
& 64.98 & 32.89 & {30.20}
& 55.62 & 38.64 & 49.80
& 26.23 & 12.86 & 32.64
& 49.02 & 9.91 & 23.02
& 69.37 & 42.84 & 40.37 \\

\midrule
\textbf{\method{}}
& \checkmark & \checkmark & \checkmark & \checkmark
& \textbf{49.97} & \textbf{7.36} & \textbf{6.81}
& \textbf{67.60} & \textbf{36.51} & 29.50
& \textbf{57.84} & \textbf{40.22} & \textbf{50.92}
& \textbf{34.38} & \textbf{23.67} & 38.36
& \textbf{50.11} & \textbf{10.30} & \textbf{23.75}
& \textbf{70.68} & \textbf{43.97} & \textbf{41.17} \\
\bottomrule
\end{tabular}}
\end{table*}

\begin{figure*}[!t]
\centering
\begin{tabular}{@{}c@{\hspace{.03\linewidth}}c@{\hspace{.03\linewidth}}c@{\hspace{.03\linewidth}}c@{}}
\includegraphics[width=0.21\linewidth]{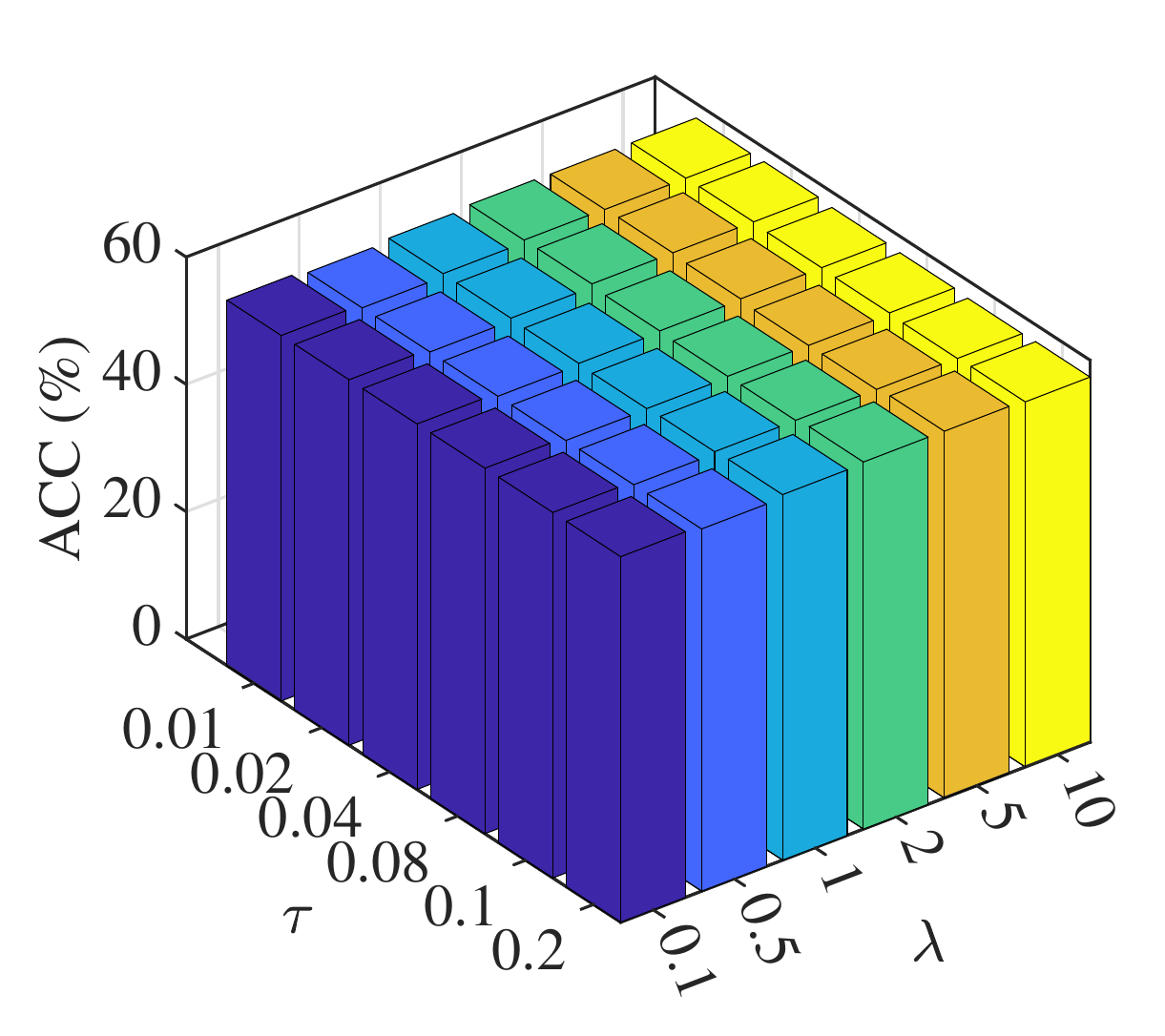}&
\includegraphics[width=0.21\linewidth]{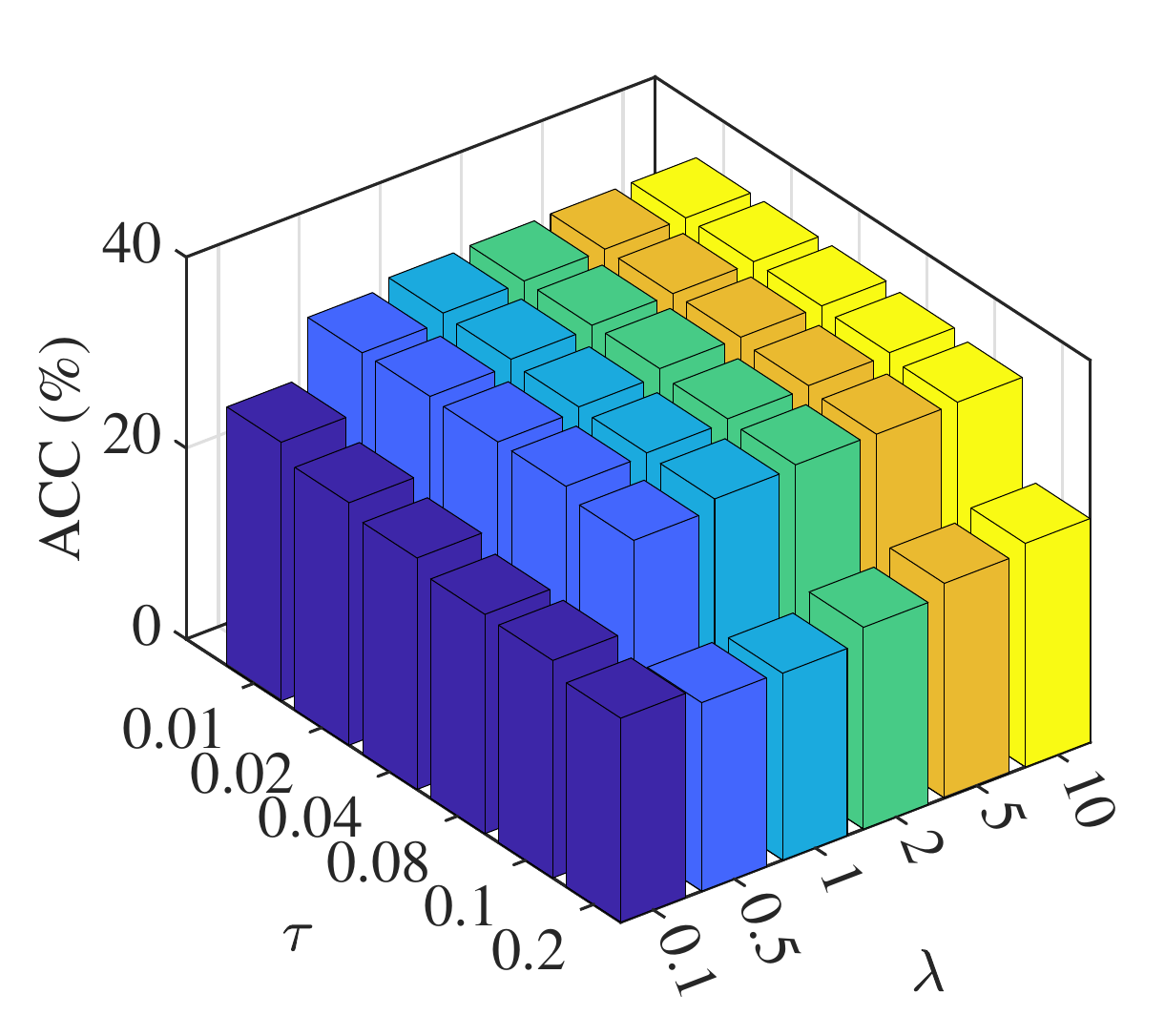}&
\includegraphics[width=0.21\linewidth]{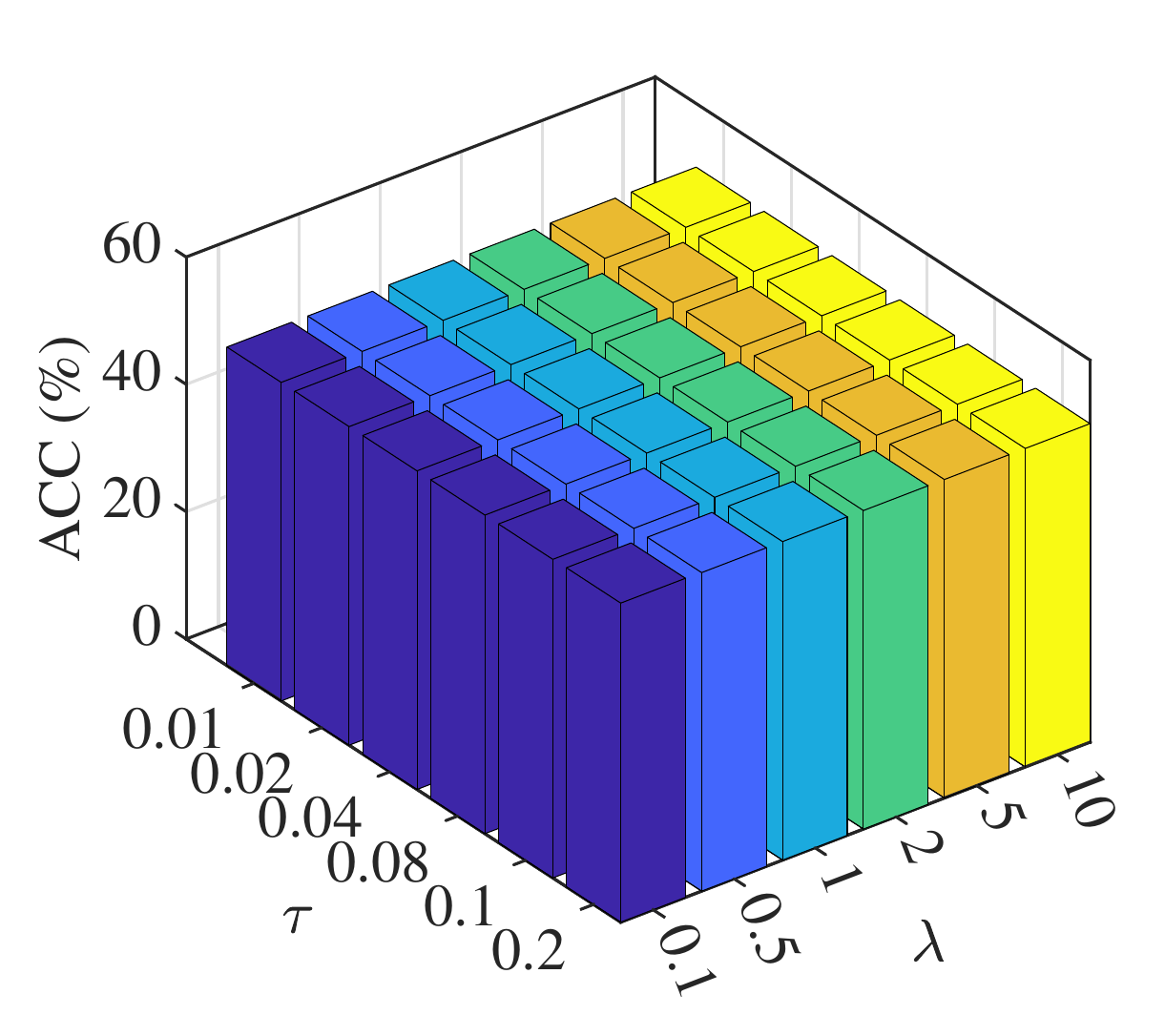}&
\includegraphics[width=0.21\linewidth]{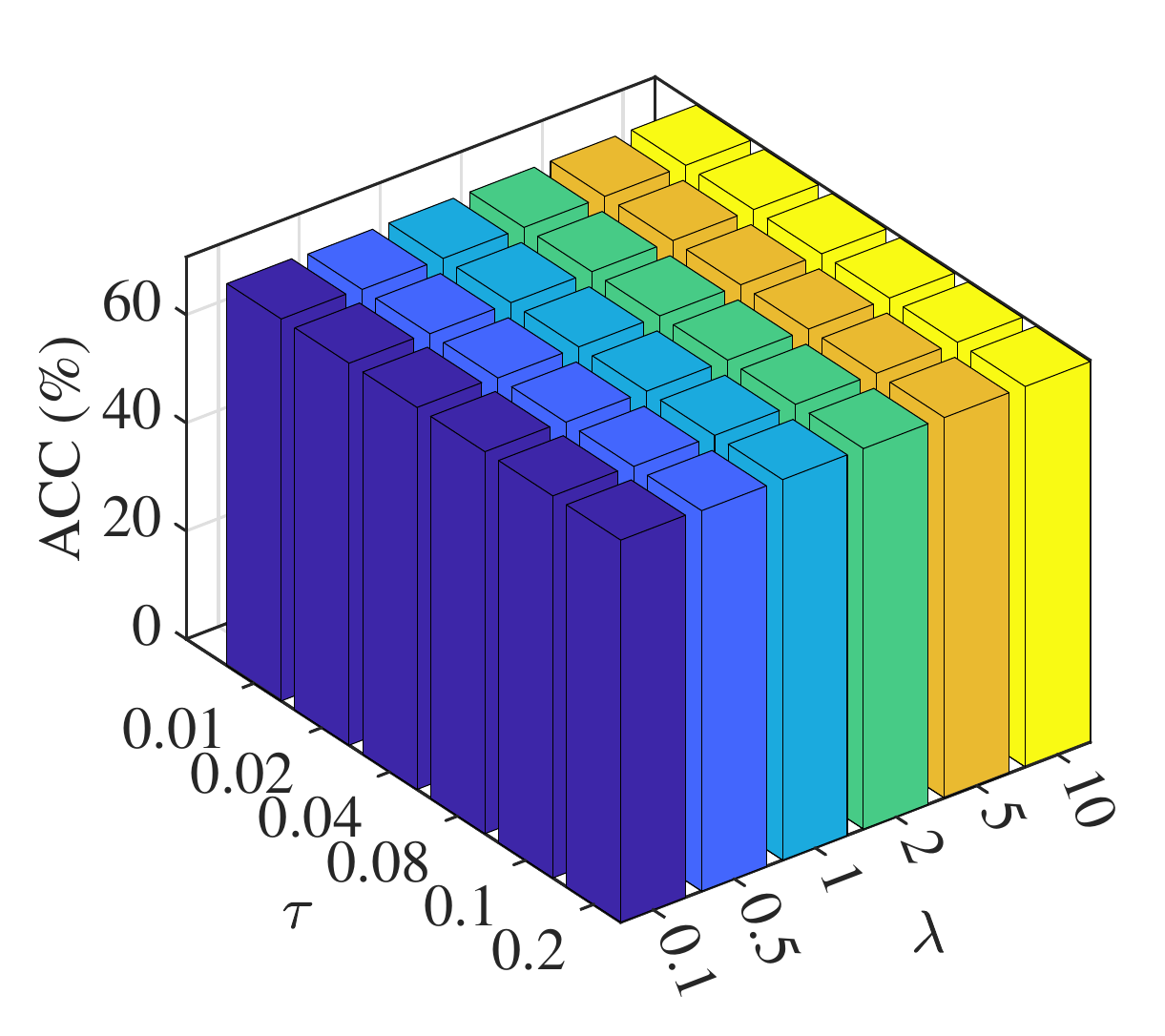}\\
(a) EMNIST & (b) MHEALTH & (c) NF-ToN-IoT & (d) KDDCup99
\end{tabular}
\caption{ACC w.r.t. $\tau$ and $\lambda$.}
\label{fig:parameter}
\end{figure*}

\subsection{Robustness to Exact and Near Replication}
\label{sec:exp_replication}
We evaluate robustness to decision multiplicity by comparing \method{} with FastMICE, FSEC, and RANGE under exact and near replication. For each dataset, we fix an ensemble of $M=20$ base partitions and randomly select one partition as the replication target. It is replaced with $L\in\{1,2,5,10,20,50\}$ replicas, where $L=1$ corresponds to the original ensemble without replication. We consider $\eta\in\{0,0.01,0.05,0.10\}$, where $\eta=0$ denotes exact replication and $\eta>0$ perturbs the corresponding fraction of object assignments to generate near replicas.

As shown in Fig.~\ref{fig:replication}, the performance of \method{} remains largely stable as $L$ increases under both exact and near replication, whereas the competing methods exhibit substantially larger variations. Under exact replication, repeated copies introduce no new clustering information but can still affect conventional aggregation methods. The consistent behavior under nonzero $\eta$ further shows that \method{} remains robust when replicated decisions are only approximately equivalent. This observation is consistent with Theorem~\ref{thm:near_replication}, which bounds the effect of near replication through coding and embedding perturbations independently of the replication multiplicity $L$.

\subsection{Ablation and Parameter Analysis}
\label{sec:exp_ablation}
\begin{figure}[!tb]
\centering
\includegraphics[width=1\linewidth]{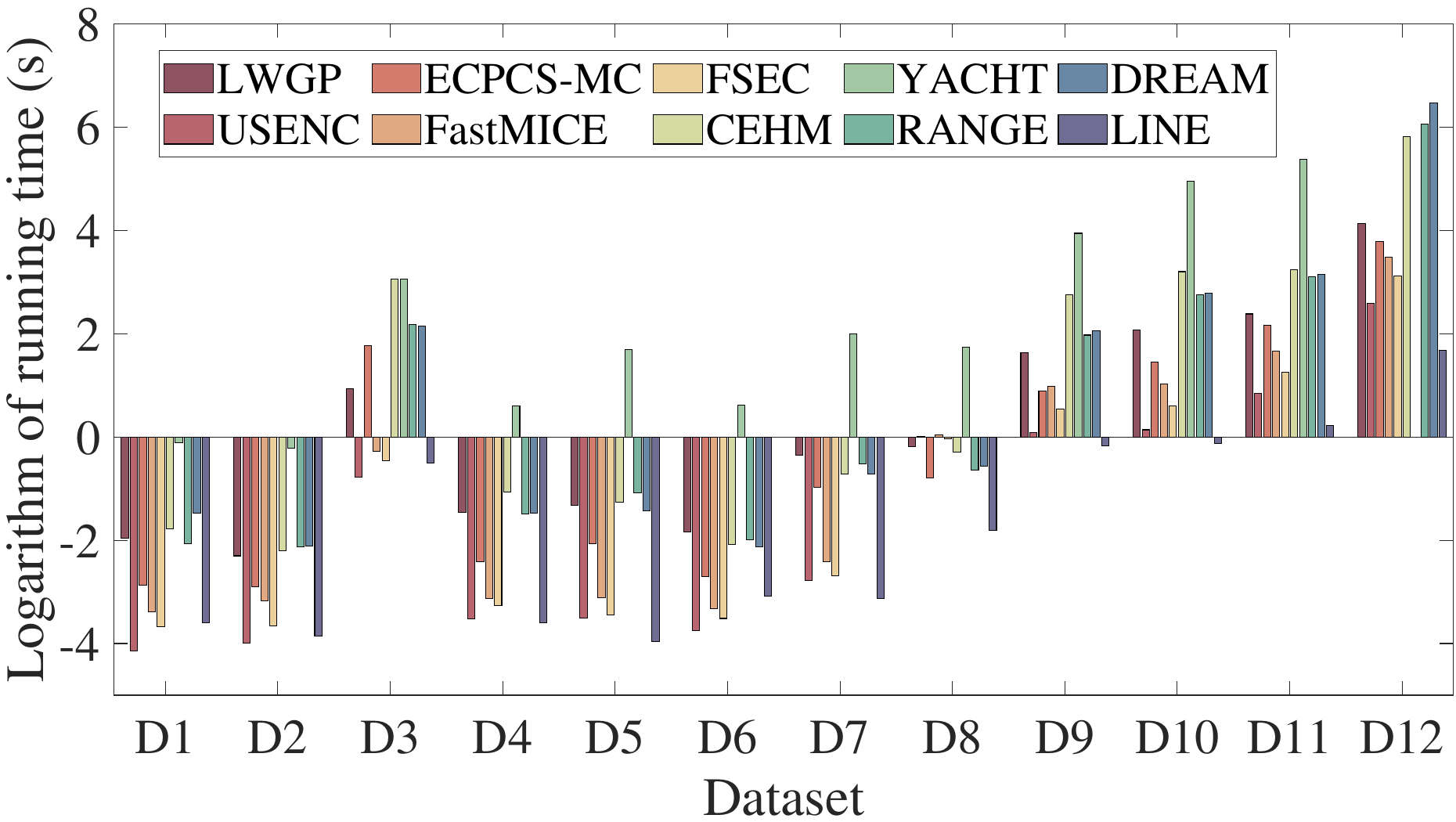}
\caption{Running-time comparison of different methods.}
\label{fig:runningtime}
\end{figure}

\textbf{Ablation Study.} We conduct ablation experiments on all datasets to examine the contribution of the main designs in \method{}. Four variants are considered. \textbf{w/o Normalization} removes the entropy normalization in Eq.~\eqref{eq:reduced_distortion} and directly uses $H_{\Q}(Y^{(v)}\mid Z)$ as the partition distortion. \textbf{w/o Rate} removes the consensus rate term by setting $\tau=0$. \textbf{w/o Decision Geometry} replaces $\R$ with the identity matrix, reducing the quadratic term to $\lambda\|\bm w\|_2^2$ while preserving generic weight regularization. \textbf{w/o Redundancy Penalty} removes the quadratic redundancy term by setting $\lambda=0$.

As shown in Table~\ref{tab:ablation}, the complete model generally yields the most consistent performance across the twelve datasets. Removing entropy normalization or the rate term leads to degradation on most datasets, supporting their complementary roles in making heterogeneous partition fidelities comparable and controlling the complexity of the shared consensus. Removing the decision geometry generally leads to further degradation, indicating the benefit of explicitly modeling dependence among base partitions. Performance also decreases on several datasets when the redundancy penalty is removed, showing the importance of redundancy-aware aggregation when multiple partitions convey overlapping decision information. Although a few individual metrics remain comparable or slightly improve under ablation, the full formulation provides the most stable overall performance. These results support the complementary contributions of normalized fidelity, consensus-rate control, and redundancy-aware aggregation in \method{}.

\textbf{Parameter Analysis.}
We further examine the sensitivity of \method{} to its two trade-off
parameters, with $\tau$ varied over
$\{0.01,0.02,0.04,0.08,0.1,0.2\}$ and $\lambda$ over
$\{0.1,0.5,1,2,5,10\}$.
As shown in Fig.~\ref{fig:parameter} and Fig.~\ref{fig:parameter_all}, the performance remains relatively stable over a broad range of parameter combinations on most datasets,  indicating that \method{} is not particularly sensitive to parameter selection. More noticeable variations are observed on Nursery, ALOI100, and MHEALTH, suggesting that the balance between consensus complexity and redundancy-aware aggregation can be more dataset dependent in these cases. Overall, \method{} exhibits favorable parameter robustness across the evaluated datasets.

\subsection{Computational Efficiency}
\label{sec:exp_efficiency}

To evaluate computational efficiency, we compare the running times of different methods across datasets of varying scales. As shown in Fig.~\ref{fig:runningtime}, \method{} maintains competitive efficiency on small- and medium-scale datasets, while its advantage becomes increasingly pronounced on larger datasets. In contrast, the computational costs of several competing methods grow rapidly with the data scale, whereas \method{} exhibits a substantially more moderate increase in running time. This favorable scaling behavior is consistent with the design of \method{}, which avoids computationally expensive operations whose costs increase sharply with the number of samples. These results demonstrate that \method{} achieves not only strong clustering performance but also favorable scalability, making it particularly suitable for large-scale ensemble clustering.

\section{Conclusion}
We studied the multiplicity failure in decision-only ensemble clustering and formalized the desired robustness as replication invariance. To address this problem, we proposed \method{}, which combines granularity-comparable consensus fidelity with a geometry of decision redundancy. We proved exact RI through a quotient formulation and further established a redundancy-adjusted effective ensemble size and near-replication stability independent of replication multiplicity. Experiments on twelve datasets demonstrate strong clustering performance and consistent robustness to exact and near replication. \method{} also scales linearly with the number of samples for fixed ensemble and consensus sizes, supporting large-scale ensemble clustering.

\clearpage
\section*{AI Disclosure Statement}
Generative AI tools were employed solely to improve the manuscript’s language and formatting. All resulting edits were subsequently reviewed by the authors.

\bibliography{references}
\bibliographystyle{icml2027}

\clearpage
\appendix
\onecolumn

\textbf{Summary:} This appendix provides the experimental details and supplementary analyses used in the paper. Appendix~\ref{app:optimization_complexity} gives the optimization procedure and complexity analysis, Appendix~\ref{app:theory} develops additional theoretical results, Appendices~\ref{app:derivations}--\ref{app:observable_perturbation} provide derivations and proofs, 
and Appendix~\ref{app:additional_experiments} presents additional experimental results.
\section{Experimental Details}
\label{app:experimental_details}
\subsection{Datasets}
\label{app:datasets}
We conduct experiments on twelve datasets covering handwritten recognition, gesture analysis, object recognition, categorical decision making, sensor classification, human activity recognition, and network intrusion detection. Detailed information about the datasets is provided in Table~\ref{tab:infor1}.

\textbf{Optdigits} contains handwritten digit images represented by 64 numerical features and 10 classes. \textbf{GesturePhase} is the processed Gesture Phase Segmentation dataset, with five gesture-phase classes. \textbf{ALOI100} is the 100-class ALOI subset used in our experiments, containing 10,000 samples represented by 128-dimensional features. \textbf{Pendigits} contains handwritten digit trajectories represented by 16 numerical features and 10 digit classes. \textbf{Nursery} is a categorical decision-making dataset with 5 output classes. \textbf{DryBean} contains geometric measurements of dry-bean samples from 7 classes. \textbf{JungleChess2pcs} contains two-piece Jungle Chess states grouped into three outcome classes. \textbf{SensIT} is the 3-class sensor dataset used in our experiments, with 98,528 samples and 50 features. \textbf{EMNIST} denotes the processed 10-class digit data used in our experiments, containing 280,000 samples with 784 input dimensions. \textbf{MHEALTH} contains wearable-sensor measurements from 12 activity classes after the preprocessing used in our experiments. \textbf{NF-ToN-IoT} is a NetFlow-based intrusion dataset containing benign traffic and nine attack categories. \textbf{KDDCup99} is a large-scale network-intrusion dataset; our processed version contains 4,898,431 samples, 41 features, and 23 classes.
\subsection{Optimization Procedure}
\label{app:optimization_procedure}

The optimization procedure of \method{} is summarized in Algorithm~\ref{alg:LINE}. It first constructs the decision representation and redundancy matrix, then alternately updates the model variables until convergence, after which the final consensus labels are obtained from the optimized posterior assignments.
\begin{algorithm}[H]
\caption{\method}
\label{alg:LINE}
\begin{algorithmic}[1]
\STATE \textbf{Input}: Base partitions $\Pi=\{\pi^{(v)}\}_{v=1}^{M}$, number of consensus clusters $K$, parameters $\tau$ and $\lambda$.
\STATE \textbf{Output}: Consensus clustering labels $\widehat{\bm z}$.
\STATE Construct the decision matrix $\Y$ and compute the marginal entropy $H(Y^{(v)})$ for each base partition.
\STATE Construct the redundancy matrix $\R$ from the normalized centered co-assignment representations by Eq.~\eqref{eq:phi}.
\STATE Initialize the soft consensus $\Q$, $\bm\pi$, $\{\bm\Theta^{(v)}\}_{v=1}^{M}$, and $\bm w$.
\WHILE{not converged}
\STATE Update the consensus posterior $\Q$ by Eq.~\eqref{eq:q_update}.
\STATE Update the consensus prior $\bm\pi$ by Eq.~\eqref{eq:pi_update}.
\STATE Update the partition channels $\{\bm\Theta^{(v)}\}_{v=1}^{M}$ by Eq.~\eqref{eq:theta_update}.
\STATE Compute the normalized distortions $\bm d$.
\STATE Update the partition weights $\bm w$ by solving Eq.~\eqref{eq:w_update}.
\ENDWHILE
\STATE Obtain $\widehat z_i=\argmax_{c\in[K]}q_{ic}$ for each sample $i$.
\end{algorithmic}
\end{algorithm}
\subsection{Computing Environment and Implementation Details}
All experiments were conducted on the same workstation equipped with an AMD EPYC 7763 64-Core Processor at 2.45~GHz, two NVIDIA GeForce RTX 2080 Ti GPUs, and 128~GB of memory, running Windows 10 Professional. The algorithms were implemented in MATLAB R2024b, and all runtime comparisons were measured in this environment. The implementation used in the experiments is included in the supplementary material.
\subsection{Complexity and Scalability Analysis}
\begin{table}[!htb]
\centering
\caption{Complexity comparison of recent representative methods.}
\label{tab:complexity}
\setlength{\tabcolsep}{2.5pt}
\renewcommand{\arraystretch}{1.05}
\small
\resizebox{\linewidth}{!}{
\begin{tabular}{lcccc}
\toprule
Method
& Time Complexity
& Space Complexity
& Replication Invariance
& Scalability / Max. Reported ($n$) \\
\midrule

ECAR [\emph{TKDE}, 24]
& $\mathcal{O}(n^{2})$
& $\mathcal{O}(n^{2})$
& \xmark
& \xmark / 70,000 \\

GPEC [\emph{ICML}, 25]
& $\mathcal{O}(n^{3})$
& $\mathcal{O}(n^{2})$
& \xmark
& \xmark / 5,456 \\

LEADEC [\emph{TIP}, 25]
& $\mathcal{O}(n^{3})$
& $\mathcal{O}(n^{2})$
& \xmark
& \xmark / 7,797 \\

FCE [\emph{TPAMI}, 25]
& $\mathcal{O}(n^{2})$
& $\mathcal{O}(n)$
& \xmark
& \xmark / 10,299 \\

CEHM [\emph{AAAI}, 25]
& $\mathcal{O}(nc+c^2)$
& $\mathcal{O}(nc)$
& \xmark
& \cmark / 43,500 \\

YACHT [\emph{IJCAI}, 25]
& $\mathcal{O}(nc^{2}+c^{3})$
& $\mathcal{O}(nc+c^{2})$
& \xmark
& \cmark / 280,000 \\

CE-SoCo [\emph{TPAMI}, 26]
& $\mathcal{O}(c^{2}+n^{2}\log n)$
& $\mathcal{O}(\max\{c^{2},n^{2}\})$
& \xmark
& \cmark / 10,000 \\

DREAM [\emph{TKDE}, 26]
& $\mathcal{O}(nc^{2}+c^{3})$
& $\mathcal{O}(nc+c^{2})$
& \xmark
& \cmark / 1,000,000 \\

RANGE [\emph{CVPR}, 26]
& $\mathcal{O}(nc^{2}+c^{3})$
& $\mathcal{O}(nc+c^{2})$
& \xmark
& \cmark / 2,000,000 \\
\midrule

\method{} (Ours)
& $\mathcal{O}(n+c^2)$
& $\mathcal{O}(n)$
& \cmark
& \cmark / 4,898,431 \\

\bottomrule
\end{tabular}}
\end{table}
Table~\ref{tab:complexity} compares the computational and memory requirements of recent representative ensemble clustering methods. Several methods, including ECAR, GPEC, LEADEC, FCE, and CE-SoCo, exhibit quadratic or higher-order dependence on the number of samples $n$, which limits their applicability to large-scale datasets. Recent scalable methods alleviate this sample-wise computational burden, but their complexities remain coupled with the total number of base clusters $c$. Specifically, CEHM requires $\mathcal{O}(nc+c^2)$ time and $\mathcal{O}(nc)$ space, while YACHT, DREAM, and RANGE exhibit stronger dependence on $c$ through higher-order terms. In contrast, \method{} has a time complexity of $\mathcal{O}(n+c^2)$ and a space complexity of $\mathcal{O}(n)$, yielding linear sample-dependent computation without constructing sample-wise pairwise matrices. Moreover, \method{} is replication-invariant, ensuring that repeated equivalent partitions do not alter the consensus solely through their multiplicities. Together with its demonstrated scalability to millions of samples, these properties make \method{} well suited for large-scale ensemble clustering in the presence of redundant decisions.
\section{Optimization and Complexity}
\label{app:optimization_complexity}

\subsection{Optimization}
\label{sec:optimization}

The information-theoretic objective in Eq.~\eqref{eq:reduced_objective} admits an exact auxiliary-variable form.
Introduce a consensus prior $\bm\pi\in\simplex_K$ and the partition channels $\{\bm\Theta^{(v)}\}_{v=1}^{M}$.
The rate and fidelity terms satisfy
\begin{align}
I_{\Q}(I;Z)
&=
\min_{\bm\pi\in\simplex_K}
\frac1n\sum_{i=1}^{n}\KL(\bm q_i\|\bm\pi),
\\
d_v(\Q)
&=
\min_{\bm\Theta^{(v)}}D_v(\Q,\bm\Theta^{(v)}).
\end{align}
Their minimizers are the empirical consensus prior
\begin{equation}
\label{eq:pi_update}
\pi_c^\star
=
\frac1n\sum_{i=1}^{n}q_{ic}
\end{equation}
and the conditional assignment model
\begin{equation}
\label{eq:theta_update}
\theta_{r\mid c}^{(v)\star}
=
\frac{\sum_iq_{ic}\ind[y_i^{(v)}=r]}{\sum_iq_{ic}}.
\end{equation}
Substituting these representations into Eq.~\eqref{eq:reduced_objective} yields the equivalent optimization problem
\begin{equation}
\label{eq:full_objective}
\begin{aligned}
\min_{\Q,\bm\pi,\{\bm\Theta^{(v)}\},\bm w}
\quad
\mathcal F
={}&
\frac{\tau}{n}\sum_{i=1}^{n}\KL(\bm q_i\|\bm\pi)
+
\sum_{v=1}^{M}w_vD_v(\Q,\bm\Theta^{(v)})
+
\lambda\bm w^\top\R\bm w
\\
\mathrm{s.t.}\quad
&\bm q_i\in\simplex_K,\quad
\bm\pi\in\simplex_K,\quad
\bm\theta_{\cdot\mid c}^{(v)}\in\simplex_{c_v},\quad
\bm w\in\simplex_M.
\end{aligned}
\end{equation}
The objective is not jointly convex, but each model block is tractable and the weight block is convex.
With $\bm\pi$, $\{\bm\Theta^{(v)}\}$, and $\bm w$ held fixed, the consensus posterior is updated by
\begin{equation}
\label{eq:q_update}
q_{ic}
=
\frac{
\pi_c
\exp\!\left[
\frac1\tau
\sum_{v=1}^{M}
\frac{w_v}{H(Y^{(v)})}
\log\theta_{y_i^{(v)}\mid c}^{(v)}
\right]
}{
\sum_{k=1}^{K}
\pi_k
\exp\!\left[
\frac1\tau
\sum_{v=1}^{M}
\frac{w_v}{H(Y^{(v)})}
\log\theta_{y_i^{(v)}\mid k}^{(v)}
\right]
}.
\end{equation}
The prior and channel parameters are then updated by Eqs.~\eqref{eq:pi_update} and \eqref{eq:theta_update}.
Using the resulting normalized distortions $\bm d=(d_1,\ldots,d_M)^\top$, the partition weights solve
\begin{equation}
\label{eq:w_update}
\min_{\bm w\in\simplex_M}
\quad
\bm d^\top\bm w
+
\lambda\bm w^\top\R\bm w.
\end{equation}
This subproblem is convex because $\R\succeq0$. We solve it by projected gradient descent with Euclidean simplex projection; its gradient Lipschitz constant is $2\lambda\lambda_{\max}(\R)$. The implementation uses a tight inner tolerance and accepts a numerical weight update only when it does not increase the weight-block objective.

The procedure starts from a soft consensus initialized by weighted $K$-modes over unique decision patterns.
It then alternates the posterior, model, and weight updates until the relative objective change falls below a tolerance.
The final partition is obtained by
\begin{equation}
\widehat z_i
=
\argmax_{c\in[K]}q_{ic}.
\end{equation}
The initialization and all subsequent updates allow $c_v\ne K$ for every base partition.

\begin{proposition}[Monotone exact-block optimization]
\label{prop:convergence}
Assume $\tau>0$, non-degenerate active partitions, positive initialization for the probability variables, and exact minimization of every block. Then the objective sequence is non-increasing and converges to a finite value, and every accumulation point is blockwise stationary.
\end{proposition}

Proposition~\ref{prop:convergence} characterizes the ideal exact-block scheme. In the implementation, the convex weight block is solved to numerical tolerance by projected gradient descent with a descent safeguard; we therefore use the proposition as the optimization target rather than claiming exact finite-precision block minimization. The detailed update derivations and proof are given in Appendices~\ref{app:derivations} and \ref{app:proofs}.

\subsection{Complexity Analysis}
\label{sec:complexity}
Let $\mathbf N^{uv}=\Hmat^{(u)\top}\Hmat^{(v)}$ and $\bm n^{(v)}=\Hmat^{(v)\top}\mathbf1$.
Then
\begin{align}
\Hmat^{(u)\top}\Pmat\Hmat^{(v)}
&=
\mathbf N^{uv}-\frac{\bm n^{(u)}\bm n^{(v)\top}}{n},
\label{eq:centered_contingency}\\
\langle\widetilde{\Kmat}^{(u)},\widetilde{\Kmat}^{(v)}\rangle_F
&=
\left\|\mathbf N^{uv}-\frac{\bm n^{(u)}\bm n^{(v)\top}}{n}\right\|_F^2.
\label{eq:contingency_cka}
\end{align}
Hence every entry of $\R$ is computed exactly from a partition contingency table.

Objects with identical rows in $\Y$ have identical posterior updates.
We therefore aggregate the $n$ objects into $p\le n$ unique decision patterns and retain their multiplicities; this compression changes neither the objective nor any sufficient statistic.
Let $C=\sum_{v=1}^{M}c_v$. Constructing all pairwise contingency tables and their centered alignment statistics costs
\begin{equation}
O\!\left(pM^2+C^2\right),
\end{equation}
where the $C^2$ term accounts for operations on the contingency matrices and is independent of $n$.
Weighted $K$-modes initialization costs $O(I_0pMK)$, where $I_0$ is its iteration count, and each main iteration costs
\begin{equation}
O(pMK+T_wM^2),
\end{equation}
where $T_w$ is the number of projected-gradient steps in Eq.~\eqref{eq:w_update}.
Thus, for fixed ensemble size, partition granularities, and consensus size, the sample-dependent computation is linear in $p$ and hence in $n$.

Including the compressed decision matrix, the working memory cost is
\begin{equation}
O\!\left(
pM+pK+M^2+KC
\right).
\end{equation}
Neither a sample co-association matrix nor a dense base-cluster graph is constructed.

\section{Additional Theoretical Analysis}
\label{app:theory}

Corollary~\ref{cor:replication} establishes exact invariance.
We next study two consequences of the same geometry: how much distinct decision support remains after accounting for dependence, and how the objective changes when copies are only approximately equivalent.

\subsection{Effective Decision Support}

Equation~\eqref{eq:kernel_mean} induces a redundancy-adjusted effective ensemble size.

\begin{definition}[Effective ensemble size]
\label{def:meff}
For $\bm w\in\simplex_M$, define
\begin{equation}
\label{eq:meff}
\meff(\bm w,\R)
=
\frac{1}{\bm w^\top\R\bm w}
=
\frac{1}{\|\bm\mu_{\bm w}\|_2^2}.
\end{equation}
\end{definition}

By Theorem~\ref{thm:quotient}, $\bm w^\top\R\bm w=\bm\alpha^\top\mathbf S\bm\alpha$, so the quantity is controlled by class masses and inter-class alignment rather than replica counts.

\begin{theorem}[Effective diversity over distinct decisions]
\label{thm:meff}
Let $G$ be the number of distinct decision classes.
Then:
\begin{enumerate}[leftmargin=1.5em,label=(\roman*)]
    \item $1\le\meff\le G\le M$;
    \item if the $G$ class embeddings are orthogonal, then
    \begin{equation}
    \label{eq:hill}
    \meff
    =
    \frac{1}{\sum_{g=1}^{G}\alpha_g^2}
    =
    \exp\!\left(H_2(\bm\alpha)\right),
    \end{equation}
    where $H_2(\bm\alpha)=-\log\sum_g\alpha_g^2$ is order-two R\'enyi entropy;
    \item if all distinct classes have common alignment $\rho\in[0,1]$, then
    \begin{equation}
    \label{eq:equi_group}
    \meff
    =
    \frac{1}{\rho+(1-\rho)\sum_g\alpha_g^2}.
    \end{equation}
    For uniform class mass, this becomes
    \begin{equation}
    \meff
    =
    \frac{G}{1+(G-1)\rho}.
    \end{equation}
\end{enumerate}
\end{theorem}

For orthogonal decision classes, Eq.~\eqref{eq:hill} reduces to the inverse Simpson concentration, equivalently the order-two Hill number. The common-alignment case makes the role of dependence explicit: even uniformly weighted classes provide less effective support as their alignment increases. For corresponding solutions linked by Theorem~\ref{thm:quotient}, arbitrary replication leaves $\meff$ unchanged.

\subsection{Stability under Near Replication}

Exact replication is the zero-perturbation case.
Let $\Pi'$ be obtained by replacing partition $j$ with $L$ near replicas indexed by $j_1,\ldots,j_L$.
For each feasible $\Q$, define
\begin{equation}
\epsilon_D(\Q)
=
\max_{\ell\in[L]}
\left|d_{j_\ell}'(\Q)-d_j(\Q)\right|,
\end{equation}
and suppose
\begin{equation}
\max_{\ell\in[L]}
\|\bm\phi_{j_\ell}'-\bm\phi_j\|_2
\le
\epsilon_\phi.
\end{equation}
To compare consensus posteriors without fixing arbitrary cluster indices, let $\mathfrak P_K$ be the set of $K\times K$ permutation matrices and define
\begin{equation}
\dist(\Q,\mathcal A)
=
\inf_{\overline{\Q}\in\mathcal A}
\min_{\mathbf P\in\mathfrak P_K}
\frac{1}{\sqrt n}
\|\Q-\overline{\Q}\mathbf P\|_F.
\end{equation}

\begin{theorem}[Near-replication stability]
\label{thm:near_replication}
For every feasible $\Q$,
\begin{equation}
\label{eq:pointwise_stability}
\left|\mathcal J_{\Pi'}(\Q)-\mathcal J_{\Pi}(\Q)\right|
\le
\epsilon_D(\Q)+2\lambda\epsilon_\phi.
\end{equation}
If $\sup_{\Q}\epsilon_D(\Q)\le\overline\epsilon_D$ and $\delta=\overline\epsilon_D+2\lambda\epsilon_\phi$, then
\begin{equation}
\label{eq:value_stability}
\left|
\min_{\Q}\mathcal J_{\Pi'}(\Q)
-
\min_{\Q}\mathcal J_{\Pi}(\Q)
\right|
\le
\delta.
\end{equation}
Moreover, suppose $\mathcal J_{\Pi}$ satisfies
\begin{equation}
\label{eq:growth}
\mathcal J_{\Pi}(\Q)
\ge
\mathcal J_{\Pi}^{\star}
+
\kappa\dist^2(\Q,\mathcal Q_{\Pi}^{\star})
\end{equation}
for some $\kappa>0$.
Then every $\Q_{\Pi'}^\star\in\mathcal Q_{\Pi'}^\star$ satisfies
\begin{equation}
\label{eq:solution_stability}
\dist(\Q_{\Pi'}^\star,\mathcal Q_{\Pi}^{\star})
\le
\sqrt{\frac{2\delta}{\kappa}}.
\end{equation}
\end{theorem}

The bound separates the effect of near replication into the change in normalized coding distortion and the displacement in decision geometry, and it is independent of the replication multiplicity $L$. When both perturbations vanish, Eq.~\eqref{eq:pointwise_stability} reduces to exact RI. The objective-value bound follows from uniform perturbation control, while the consensus-set bound additionally requires the quadratic-growth condition in Eq.~\eqref{eq:growth}. Appendix~\ref{app:near_proof} gives the proof, and Appendix~\ref{app:observable_perturbation} relates assignment edits to the two perturbation quantities.

\section{Derivations and Optimization Details}
\label{app:derivations}

\subsection{Consensus Prior}

The auxiliary representation of the consensus rate depends on $\bm\pi$ through
\begin{equation}
\frac{\tau}{n}
\sum_{i=1}^{n}
\sum_{c=1}^{K}
q_{ic}
\log\frac{q_{ic}}{\pi_c}.
\end{equation}
Discarding terms independent of $\bm\pi$ gives
\begin{equation}
\min_{\bm\pi\in\simplex_K}
\quad
-
\sum_{c=1}^{K}
\left(
\sum_{i=1}^{n}q_{ic}
\right)
\log\pi_c.
\end{equation}
The simplex-constrained maximum-likelihood solution is
\begin{equation}
\pi_c^\star
=
\frac{\sum_iq_{ic}}{\sum_{i,k}q_{ik}}
=
\frac1n\sum_iq_{ic},
\end{equation}
which is Eq.~\eqref{eq:pi_update}.

\subsection{Conditional Assignment Models}

For fixed $\Q$, partition $v$, and consensus state $c$, define the soft contingency counts
\begin{equation}
N_{vrc}
=
\sum_{i=1}^{n}
q_{ic}\ind[y_i^{(v)}=r].
\end{equation}
The conditional assignment block solves
\begin{equation}
\min_{\bm\theta_{\cdot\mid c}^{(v)}\in\simplex_{c_v}}
\quad
-
\sum_{r=1}^{c_v}
N_{vrc}
\log\theta_{r\mid c}^{(v)}.
\end{equation}
Its maximum-likelihood solution is
\begin{equation}
\theta_{r\mid c}^{(v)\star}
=
\frac{N_{vrc}}{\sum_{r'}N_{vr'c}}
=
\frac{
\sum_iq_{ic}\ind[y_i^{(v)}=r]
}{
\sum_iq_{ic}
},
\end{equation}
which gives Eq.~\eqref{eq:theta_update}.

\subsection{Reduced Information-Theoretic Objective}

Under
$p_{\Q}(I=i,Z=c)=q_{ic}/n$,
the marginal distribution of $Z$ is
\begin{equation}
p_{\Q}(Z=c)
=
\frac1n\sum_iq_{ic}
=
\pi_c^\star.
\end{equation}
Therefore
\begin{align}
\frac1n
\sum_i
\KL(\bm q_i\|\bm\pi^\star)
&=
\sum_{i,c}
\frac{q_{ic}}{n}
\log
\frac{q_{ic}/n}{
(1/n)\pi_c^\star
}
\nonumber\\
&=
I_{\Q}(I;Z).
\end{align}

At the optimum of the conditional assignment model,
\begin{align}
-
\frac1n
\sum_{i,c}
q_{ic}
\log
\theta_{y_i^{(v)}\mid c}^{(v)\star}
&=
-
\sum_{c,r}
p_{\Q}(Z=c,Y^{(v)}=r)
\log p_{\Q}(Y^{(v)}=r\mid Z=c)
\nonumber\\
&=
H_{\Q}(Y^{(v)}\mid Z).
\end{align}
These identities verify the two auxiliary representations used in Appendix~\ref{sec:optimization}.
Substituting their minimizers into Eq.~\eqref{eq:full_objective} recovers Eq.~\eqref{eq:reduced_objective}; minimizing over $\bm w$ then gives Eq.~\eqref{eq:J}.

\subsection{Consensus Posterior Update}

For one object $i$, terms depending on $\bm q_i$ are
\begin{equation}
\min_{\bm q_i\in\simplex_K}
\quad
\tau
\sum_{c=1}^{K}
q_{ic}\log\frac{q_{ic}}{\pi_c}
-
\sum_{c=1}^{K}
q_{ic}
\sum_{v=1}^{M}
\frac{w_v}{H(Y^{(v)})}
\log\theta_{y_i^{(v)}\mid c}^{(v)}.
\end{equation}
Adding a Lagrange multiplier $\eta_i$ for
$\sum_cq_{ic}=1$
and differentiating yields
\begin{equation}
\tau
\left(
\log q_{ic}-\log\pi_c+1
\right)
-
\sum_{v=1}^{M}
\frac{w_v}{H(Y^{(v)})}
\log\theta_{y_i^{(v)}\mid c}^{(v)}
+
\eta_i
=
0.
\end{equation}
Exponentiating and normalizing over $c$ gives Eq.~\eqref{eq:q_update}.

\subsection{Source-Weight Update}

For fixed consensus and partition-model blocks, the source-dependent part of the objective is
\begin{equation}
f(\bm w)
=
\bm d^\top\bm w
+
\lambda\bm w^\top\R\bm w,
\qquad
\bm w\in\simplex_M.
\end{equation}
Because $\R\succeq0$, this is convex and
\begin{equation}
\nabla f(\bm w)
=
\bm d+2\lambda\R\bm w.
\end{equation}
The gradient is Lipschitz with constant
\begin{equation}
L_w
=
2\lambda\lambda_{\max}(\R).
\end{equation}
Projected gradient descent therefore takes the form
\begin{equation}
\bm w^{(s+1)}
=
\operatorname{Proj}_{\simplex_M}
\left[
\bm w^{(s)}
-
\gamma
\left(
\bm d+2\lambda\R\bm w^{(s)}
\right)
\right].
\end{equation}
For $\lambda>0$, any fixed step size $0<\gamma<2/L_w$ is valid, or a backtracking step can be used to ensure sufficient decrease. When $\lambda=0$, the subproblem is linear over the simplex and is solved by a minimum-distortion vertex.

\section{Proofs}
\label{app:proofs}

\subsection{Proof of Proposition~\ref{prop:ri_tension}}

For fixed $\Q$, write $d_v=d_v(\Q)$. A linear function over the simplex attains its minimum at a simplex vertex, hence
\begin{equation}
\min_{\bm w\in\simplex_M}\bm d^\top\bm w
=
\min_v d_v.
\end{equation}
Replicating a source only repeats an existing coordinate value and therefore cannot change this minimum. If the minimum is unique at $v^\star$, the only optimal simplex point is $\bm e_{v^\star}$, proving part (i).

For part (ii), suppose one decision is represented by $L$ equivalent coordinates with nonnegative weights $w_1,\ldots,w_L$ summing to a fixed class mass $\alpha$. Their linear fidelity contribution is $\alpha d$ and does not depend on the split. By Cauchy--Schwarz,
\begin{equation}
\sum_{\ell=1}^{L}w_\ell^2
\ge
\frac{1}{L}
\left(\sum_{\ell=1}^{L}w_\ell\right)^2
=
\frac{\alpha^2}{L},
\end{equation}
with equality at $w_\ell=\alpha/L$. Thus the smallest isotropic quadratic cost attributable to that class is $\lambda\alpha^2/L$, which depends explicitly on its presentation multiplicity $L$. The corresponding reduced objective is therefore not replication invariant in general.

\subsection{Proof of Proposition~\ref{prop:R}}

By Eq.~\eqref{eq:phi},
$R_{uv}=\bm\phi_u^\top\bm\phi_v$.
Let
$\mathbf\Phi=[\bm\phi_1,\ldots,\bm\phi_M]$.
Then
\begin{equation}
\R
=
\mathbf\Phi^\top\mathbf\Phi
\succeq
0.
\end{equation}
Moreover,
\begin{equation}
\widetilde{\Kmat}^{(v)}
=
\Pmat\Hmat^{(v)}\Hmat^{(v)\top}\Pmat
\succeq
0.
\end{equation}
For positive-semidefinite matrices $\mathbf A$ and $\mathbf B$,
$\tr(\mathbf A\mathbf B)\ge0$.
Hence
\begin{equation}
\langle
\widetilde{\Kmat}^{(u)},
\widetilde{\Kmat}^{(v)}
\rangle_F
=
\tr(
\widetilde{\Kmat}^{(u)}
\widetilde{\Kmat}^{(v)}
)
\ge0.
\end{equation}
It follows that $R_{uv}\ge0$.
Cauchy--Schwarz yields
$R_{uv}\le1$,
and normalization gives
$R_{vv}=1$.

For completeness, cyclicity of trace gives
\begin{align}
\left\langle
\widetilde{\Kmat}^{(u)},
\widetilde{\Kmat}^{(v)}
\right\rangle_F
&=
\tr\!\left(
\Pmat\Hmat^{(u)}\Hmat^{(u)\top}\Pmat
\Hmat^{(v)}\Hmat^{(v)\top}\Pmat
\right)
\nonumber\\
&=
\left\|
\Hmat^{(u)\top}\Pmat\Hmat^{(v)}
\right\|_F^2,
\end{align}
which, together with Eq.~\eqref{eq:centered_contingency}, proves
Eq.~\eqref{eq:contingency_cka}.

\subsection{Proof of Theorem~\ref{thm:quotient}}

Fix $\Q$ and any
$\bm w\in\simplex_M$.
For class masses defined by Eq.~\eqref{eq:group_mass},
\begin{equation}
\sum_{v=1}^{M}
w_vd_v(\Q)
=
\sum_{g=1}^{G}
\sum_{v\in\mathcal C_g}
w_vd_g(\Q)
=
\sum_{g=1}^{G}
\alpha_gd_g(\Q).
\end{equation}
Similarly,
\begin{equation}
\sum_{v=1}^{M}
w_v\bm\phi_v
=
\sum_{g=1}^{G}
\alpha_g\bm\phi_g.
\end{equation}
Using Eq.~\eqref{eq:kernel_mean},
\begin{equation}
\bm w^\top\R\bm w
=
\left\|
\sum_g\alpha_g\bm\phi_g
\right\|_2^2
=
\bm\alpha^\top\mathbf S\bm\alpha.
\end{equation}
Thus every feasible $\bm w$ induces a feasible $\bm\alpha$ with the quotient objective value.

Conversely, let
$\bm\alpha\in\simplex_G$.
For each class, choose any nonnegative weights satisfying
\begin{equation}
\sum_{v\in\mathcal C_g}w_v
=
\alpha_g.
\end{equation}
The resulting $\bm w$ lies in $\simplex_M$ and gives the same linear and quadratic terms.
The original and quotient weight problems therefore have identical attainable objective sets and identical minima.
Adding the consensus-rate term proves Eq.~\eqref{eq:quotient}.

Replication changes the cardinality of one equivalence class but not the quotient variables
$d_g(\Q)$, $\bm\phi_g$, or $\mathbf S$.
Corollary~\ref{cor:replication} follows immediately.

\subsection{Proof of Theorem~\ref{thm:meff}}

Using the quotient representation,
\begin{equation}
\bm w^\top\R\bm w
=
\bm\alpha^\top\mathbf S\bm\alpha
=
\sum_g\alpha_g^2
+
\sum_{g\ne h}
\alpha_g\alpha_hS_{gh}.
\end{equation}
Proposition~\ref{prop:R} gives
$0\le S_{gh}\le1$.
Therefore
\begin{equation}
\bm\alpha^\top\mathbf S\bm\alpha
\ge
\sum_g\alpha_g^2
\ge
\frac1G.
\end{equation}
It also gives
\begin{equation}
\bm\alpha^\top\mathbf S\bm\alpha
\le
\sum_{g,h}\alpha_g\alpha_h
=
1.
\end{equation}
Taking reciprocals proves
$1\le\meff\le G\le M$.

If the class embeddings are orthogonal, then
$\mathbf S=\mathbf I$ and
\begin{equation}
\meff
=
\left(
\sum_g\alpha_g^2
\right)^{-1}
=
\exp(H_2(\bm\alpha)).
\end{equation}
If
$S_{gg}=1$
and
$S_{gh}=\rho$
for $g\ne h$, then
\begin{align}
\bm\alpha^\top\mathbf S\bm\alpha
&=
\sum_g\alpha_g^2
+
\rho
\sum_{g\ne h}\alpha_g\alpha_h
\nonumber\\
&=
\rho
+
(1-\rho)
\sum_g\alpha_g^2.
\end{align}
Taking the reciprocal proves Eq.~\eqref{eq:equi_group}.
For
$\alpha_g=1/G$,
the stated uniform formula follows.

\subsection{Proof of Theorem~\ref{thm:near_replication}}
\label{app:near_proof}

Fix $\Q$.
Consider any weight vector $\bm w'$ in the expanded ensemble $\Pi'$ and aggregate the near-replica weights into
\begin{equation}
\alpha_j
=
\sum_{\ell=1}^{L}
w'_{j_\ell}.
\end{equation}
All unmodified weights are copied directly to a feasible vector in the original ensemble.
The change in the linear coding term is bounded by
\begin{align}
\left|
\sum_{\ell=1}^{L}
w'_{j_\ell}d_{j_\ell}'(\Q)
-
\alpha_jd_j(\Q)
\right|
&\le
\sum_{\ell=1}^{L}
w'_{j_\ell}
\left|
d_{j_\ell}'(\Q)-d_j(\Q)
\right|
\nonumber\\
&\le
\alpha_j\epsilon_D(\Q)
\le
\epsilon_D(\Q).
\end{align}

Let $\bm\mu'$ and $\bm\mu$ be the corresponding expanded and aggregated kernel means.
Then
\begin{align}
\|\bm\mu'-\bm\mu\|_2
&=
\left\|
\sum_{\ell=1}^{L}
w'_{j_\ell}
(
\bm\phi_{j_\ell}'-\bm\phi_j
)
\right\|_2
\nonumber\\
&\le
\sum_{\ell=1}^{L}
w'_{j_\ell}
\|
\bm\phi_{j_\ell}'-\bm\phi_j
\|_2
\nonumber\\
&\le
\alpha_j\epsilon_\phi
\le
\epsilon_\phi.
\end{align}
Both kernel means are convex combinations of unit vectors, so
$\|\bm\mu'\|_2\le1$
and
$\|\bm\mu\|_2\le1$.
Consequently,
\begin{align}
\left|
\|\bm\mu'\|_2^2
-
\|\bm\mu\|_2^2
\right|
&\le
(
\|\bm\mu'\|_2
+
\|\bm\mu\|_2
)
\|
\bm\mu'-\bm\mu
\|_2
\nonumber\\
&\le
2\epsilon_\phi.
\end{align}

Thus every feasible expanded weight vector has an aggregated original vector whose objective differs by at most
\begin{equation}
\delta(\Q)
=
\epsilon_D(\Q)+2\lambda\epsilon_\phi.
\end{equation}
Conversely, every original weight vector can be lifted to the expanded ensemble by assigning its $j$-th mass to any one near replica, or by splitting that mass arbitrarily.
The same bound applies.
Taking minima in both directions proves Eq.~\eqref{eq:pointwise_stability}.

If
$\epsilon_D(\Q)\le\overline\epsilon_D$
uniformly, then
\begin{equation}
\sup_{\Q}
\left|
\mathcal J_{\Pi'}(\Q)-\mathcal J_{\Pi}(\Q)
\right|
\le
\delta.
\end{equation}
The elementary inequality
\begin{equation}
\left|
\min_x f(x)-\min_x g(x)
\right|
\le
\sup_x|f(x)-g(x)|
\end{equation}
gives Eq.~\eqref{eq:value_stability}.

Finally, let
$\Q_{\Pi'}^\star$
minimize
$\mathcal J_{\Pi'}$.
For any
$\Q_{\Pi}^{\star}\in\mathcal Q_{\Pi}^{\star}$,
\begin{align}
\mathcal J_{\Pi}(\Q_{\Pi'}^\star)
&\le
\mathcal J_{\Pi'}(\Q_{\Pi'}^\star)
+
\delta
\nonumber\\
&\le
\mathcal J_{\Pi'}(\Q_{\Pi}^{\star})
+
\delta
\nonumber\\
&\le
\mathcal J_{\Pi}(\Q_{\Pi}^{\star})
+
2\delta.
\end{align}
Combining this inequality with Eq.~\eqref{eq:growth} yields
\begin{equation}
\kappa
\dist^2(
\Q_{\Pi'}^\star,
\mathcal Q_{\Pi}^{\star}
)
\le
2\delta,
\end{equation}
which proves Eq.~\eqref{eq:solution_stability}.

\subsection{Proof of Proposition~\ref{prop:convergence}}

For fixed remaining blocks, the $\Q$-subproblem is a positive multiple of KL divergence plus a linear term and is minimized by Eq.~\eqref{eq:q_update}.
The consensus-prior and conditional-assignment updates are exact maximum-likelihood solutions.
The weight subproblem is convex because
$\R\succeq0$.
Exact cyclic block minimization therefore gives
\begin{equation}
\mathcal F^{(t+1)}
\le
\mathcal F^{(t)}.
\end{equation}
Every term in Eq.~\eqref{eq:full_objective} is nonnegative, so the objective sequence is bounded below and hence convergent. The simplex domains are compact, and the positivity assumptions keep the iterates in the region where all logarithmic block objectives are finite and continuous. Standard cyclic block-coordinate arguments then imply that every accumulation point of the exact-block sequence is blockwise stationary \citep{tseng2001convergence}.

\section{Observable Perturbation Bounds}
\label{app:observable_perturbation}

Theorem~\ref{thm:near_replication} is stated directly in terms of coding and embedding changes because these are the two quantities used by the objective.
They can also be controlled by changes to the cluster assignments.

\subsection{From Decision Edits to Kernel-Embedding Distance}

\begin{proposition}[Embedding perturbation under label edits]
\label{prop:edit_kernel}
Let partitions $\pi$ and $\pi'$ differ on at most $m$ of the $n$ objects.
Let
$\widetilde{\Kmat}=\Pmat\Kmat\Pmat$
and
$\widetilde{\Kmat}'=\Pmat\Kmat'\Pmat$,
and assume
\begin{equation}
\min\{
\|\widetilde{\Kmat}\|_F,
\|\widetilde{\Kmat}'\|_F
\}
\ge
s>0.
\end{equation}
Then their normalized embeddings satisfy
\begin{equation}
\label{eq:edit_kernel}
\|\bm\phi'-\bm\phi\|_2
\le
\frac{
2\sqrt{2mn}
}{s}.
\end{equation}
\end{proposition}

\paragraph{Proof.}
An entry of the co-assignment matrix can change only if at least one of its two endpoint objects has been edited.
There are at most
$2mn-m^2\le2mn$
such ordered pairs, and every entry changes by at most one.
Hence
\begin{equation}
\|\Kmat'-\Kmat\|_F
\le
\sqrt{2mn}.
\end{equation}
Centering is a contraction in Frobenius norm, so
\begin{equation}
\|
\widetilde{\Kmat}'-\widetilde{\Kmat}
\|_F
\le
\sqrt{2mn}.
\end{equation}
For any nonzero matrices $\mathbf A$ and $\mathbf B$,
\begin{equation}
\left\|
\frac{\mathbf A}{\|\mathbf A\|_F}
-
\frac{\mathbf B}{\|\mathbf B\|_F}
\right\|_F
\le
\frac{
2\|\mathbf A-\mathbf B\|_F
}{
\min\{\|\mathbf A\|_F,\|\mathbf B\|_F\}
}.
\end{equation}
Applying this inequality completes the proof.

\subsection{From Decision Edits to Normalized Coding Distance}

Fix $\Q$ and let $\pi'$ be obtained by changing the cluster assignments of at most
$m=\eta n$
objects in $\pi$, with the same label set of size $c$.
Assume
$0\le\eta\le1-1/c$.
Since active partitions have $c\ge2$, this condition covers the perturbation levels used in our experiments and is sufficient for the finite-alphabet continuity bounds applied to both the $cK$-state joint distribution and the $c$-state marginal.
The empirical joint distributions of $(Y,Z)$ and $(Y',Z)$ then differ in total variation by at most $\eta$.
Since their $Z$ marginal is identical, finite-alphabet entropy continuity gives
\begin{equation}
\left|
H_{\Q}(Y'\mid Z)-H_{\Q}(Y\mid Z)
\right|
\le
h_2(\eta)
+
\eta\log(cK-1),
\end{equation}
where
$h_2(\eta)=-\eta\log\eta-(1-\eta)\log(1-\eta)$.
Similarly,
\begin{equation}
\left|
H(Y')-H(Y)
\right|
\le
h_2(\eta)
+
\eta\log(c-1).
\end{equation}
If
$\min\{H(Y),H(Y')\}\ge h_{\min}>0$,
then
\begin{equation}
\label{eq:edit_distortion}
\left|
\frac{H_{\Q}(Y'\mid Z)}{H(Y')}
-
\frac{H_{\Q}(Y\mid Z)}{H(Y)}
\right|
\le
\frac{
2h_2(\eta)
+
\eta\log(cK-1)
+
\eta\log(c-1)
}{
h_{\min}
}.
\end{equation}
Equations~\eqref{eq:edit_kernel} and \eqref{eq:edit_distortion} connect an observable assignment-edit rate to the stability terms in Theorem~\ref{thm:near_replication}. Combining them gives an explicit edit-rate statement.

\begin{corollary}[Stability under an assignment-edit rate]
\label{cor:eta_stability}
Suppose every near replica of a partition with $c$ labels differs from it on at most $m=\eta n$ objects, where $0\le\eta\le1-1/c$. Assume the centered-kernel norms of the original and near replicas are at least $s>0$, and their marginal entropies are at least $h_{\min}>0$. Define
\begin{equation}
B_D(\eta)
=
\frac{2h_2(\eta)+\eta\log(cK-1)+\eta\log(c-1)}{h_{\min}}.
\end{equation}
Then, for every feasible $\Q$,
\begin{equation}
\label{eq:eta_stability}
\left|\mathcal J_{\Pi'}(\Q)-\mathcal J_{\Pi}(\Q)\right|
\le
B_D(\eta)
+
\frac{4\lambda n\sqrt{2\eta}}{s}.
\end{equation}
The bound is independent of the number $L$ of near replicas and converges to zero as $\eta\to0$ for fixed non-degenerate partitions.
\end{corollary}

\paragraph{Proof.}
Equation~\eqref{eq:edit_distortion} gives $\epsilon_D(\Q)\le B_D(\eta)$ uniformly in $\Q$. Substituting $m=\eta n$ into Eq.~\eqref{eq:edit_kernel} gives $\epsilon_\phi\le2n\sqrt{2\eta}/s$. The result follows directly from Eq.~\eqref{eq:pointwise_stability}.

\begin{figure*}[!t]
\centering
\begin{tabular}{@{}c@{\hspace{.03\linewidth}}c@{\hspace{.03\linewidth}}c@{\hspace{.03\linewidth}}c@{}}
\includegraphics[width=0.22\linewidth]{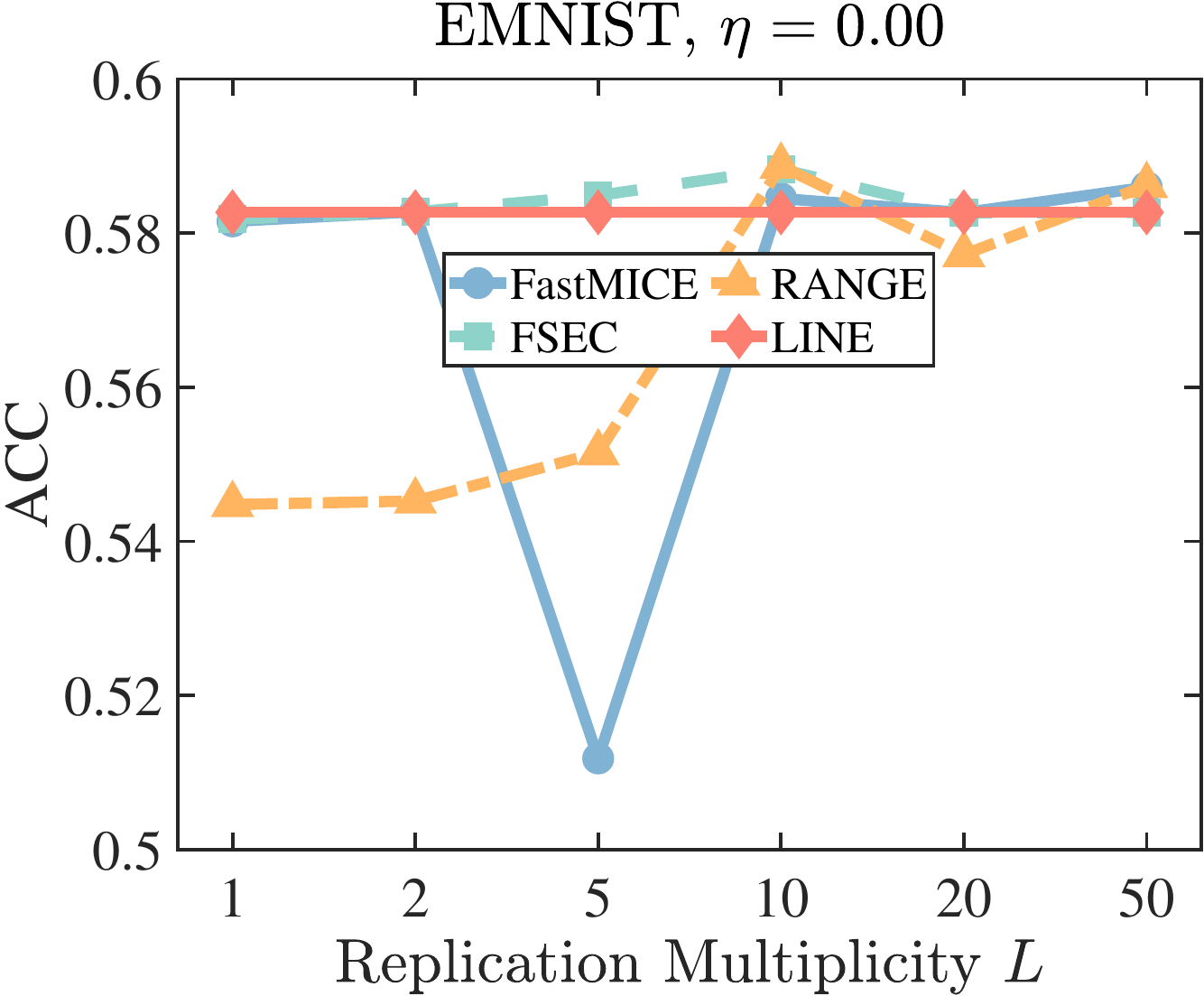}&
\includegraphics[width=0.22\linewidth]{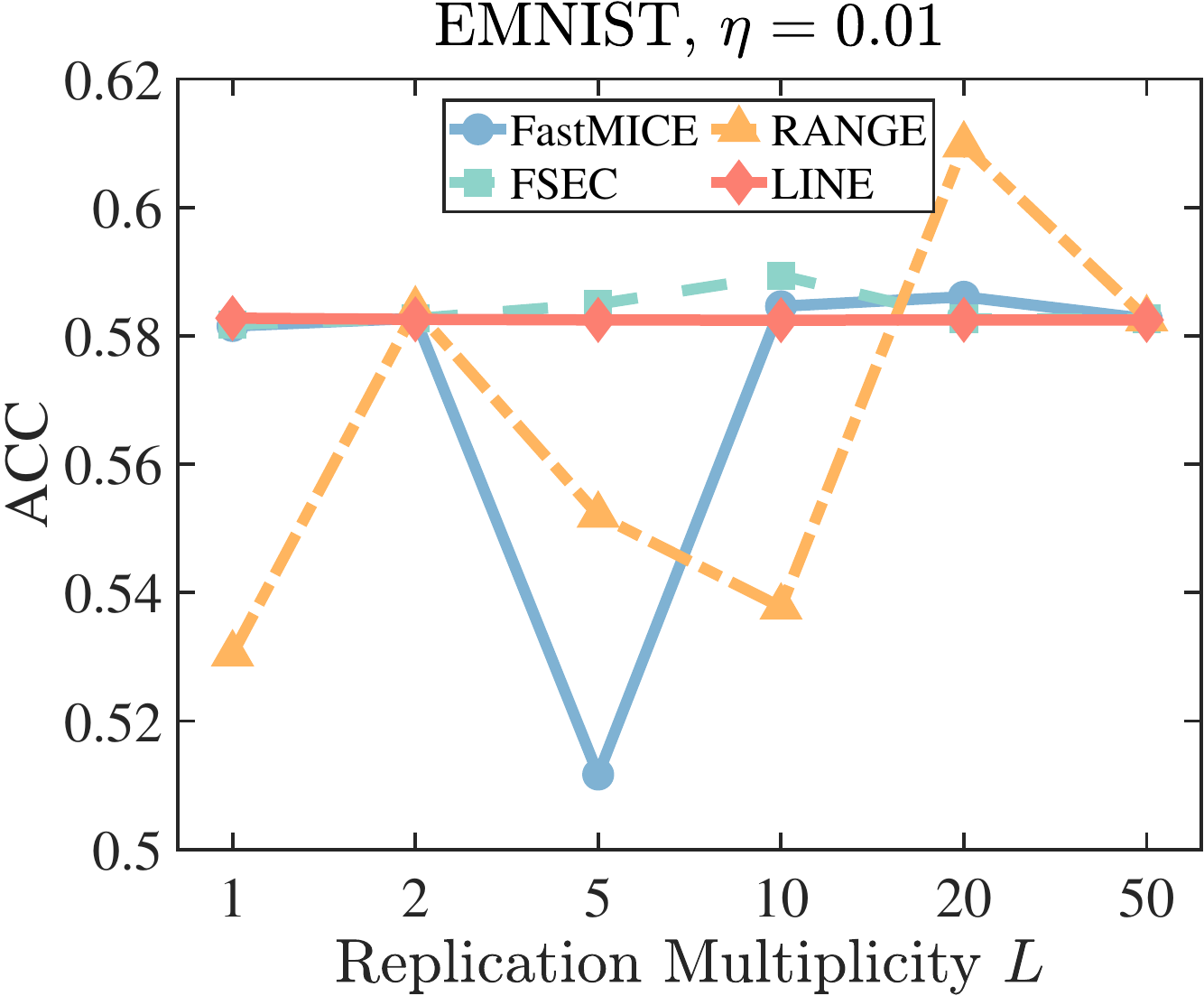}&
\includegraphics[width=0.22\linewidth]{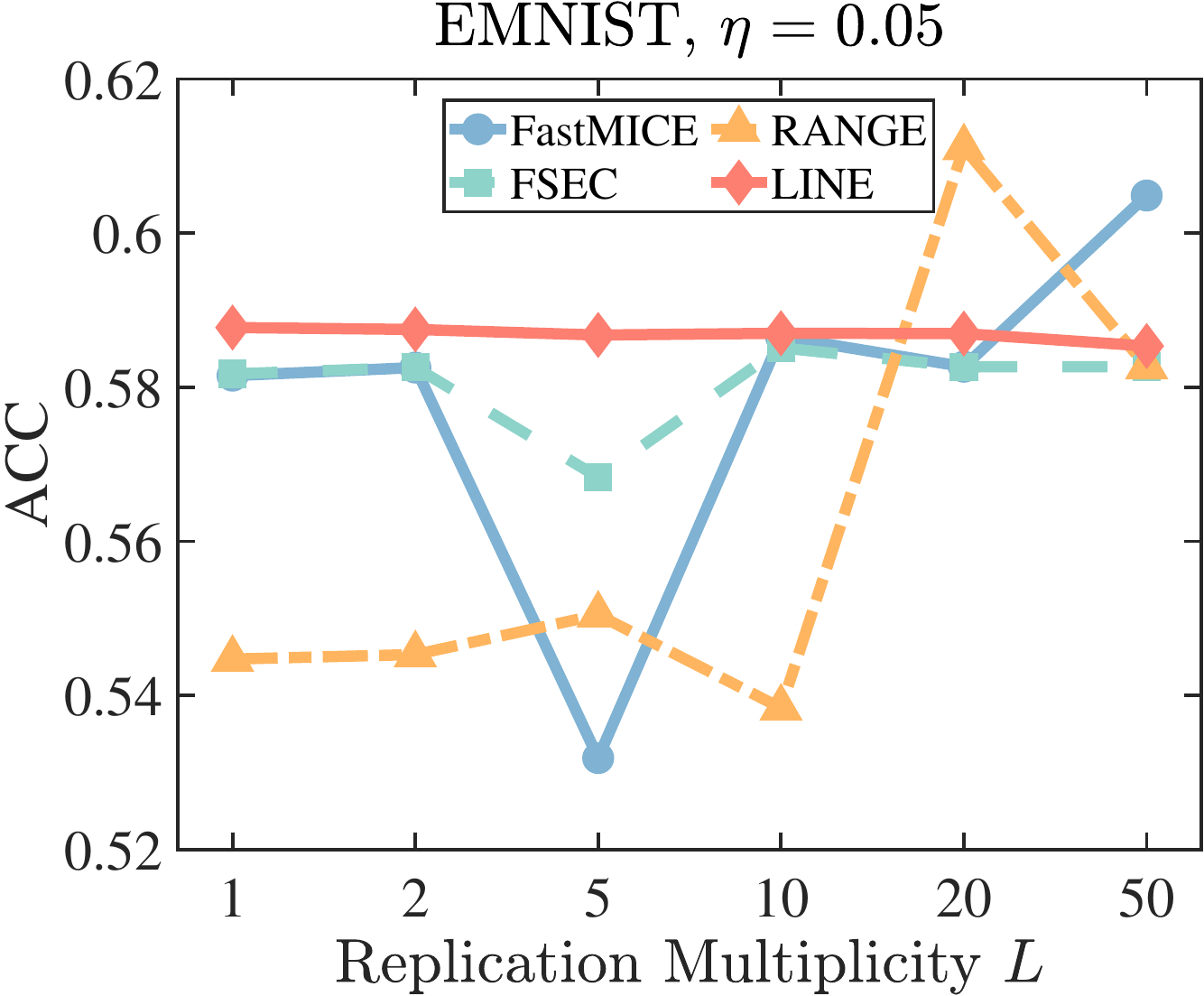}&
\includegraphics[width=0.22\linewidth]{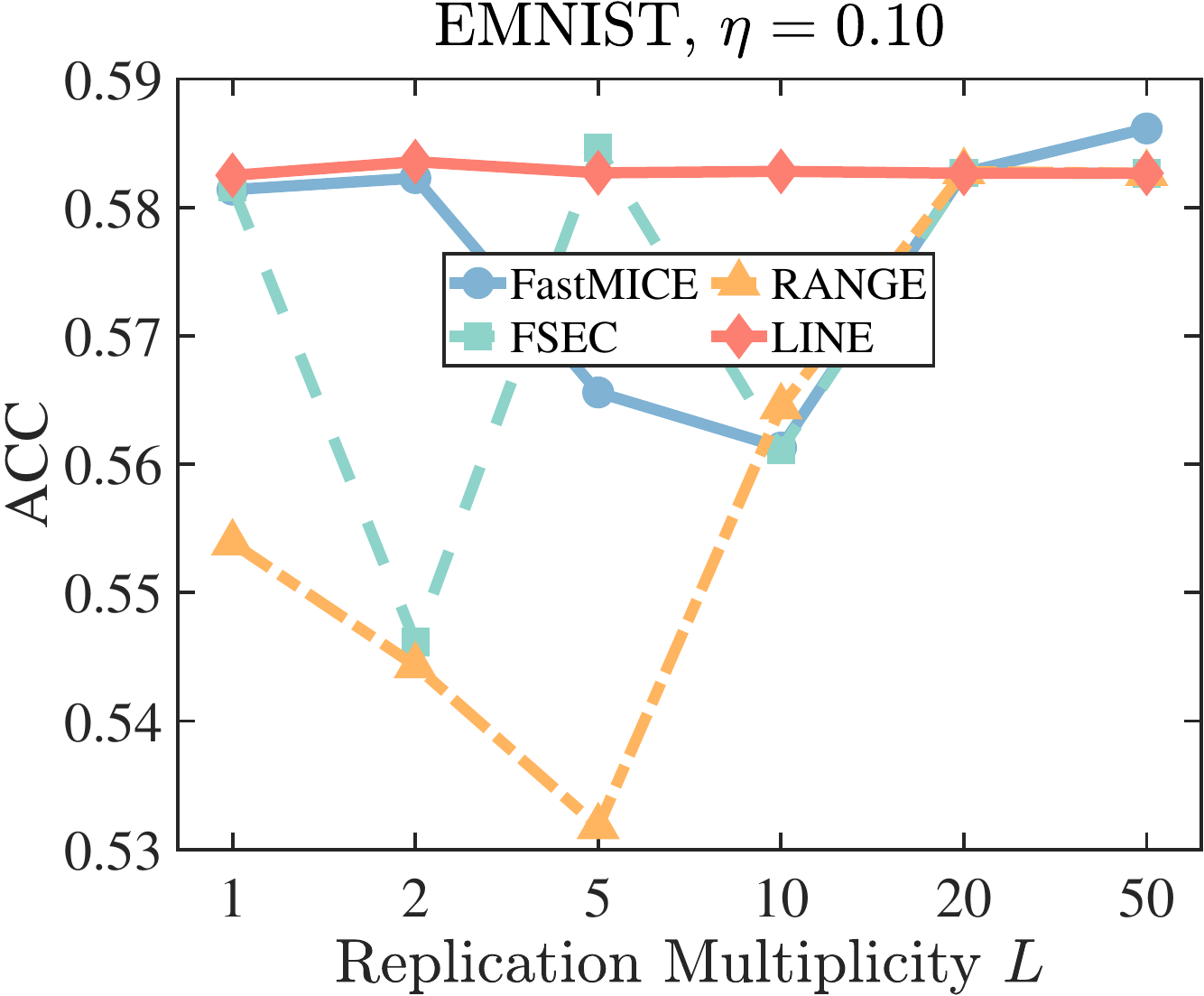}\\
(a) $\eta=0.00$ & (b) $\eta=0.01$ & (c) $\eta=0.05$ & (d) $\eta=0.10$
\end{tabular}

\begin{tabular}{@{}c@{\hspace{.03\linewidth}}c@{\hspace{.03\linewidth}}c@{\hspace{.03\linewidth}}c@{}}
\includegraphics[width=0.22\linewidth]{figure/NF-ToN-IoT_eta000}&
\includegraphics[width=0.22\linewidth]{figure/NF-ToN-IoT_eta001}&
\includegraphics[width=0.22\linewidth]{figure/NF-ToN-IoT_eta005}&
\includegraphics[width=0.22\linewidth]{figure/NF-ToN-IoT_eta010}\\
(e) $\eta=0.00$ & (f) $\eta=0.01$ & (g) $\eta=0.05$ & (h) $\eta=0.10$
\end{tabular}

\begin{tabular}{@{}c@{\hspace{.03\linewidth}}c@{\hspace{.03\linewidth}}c@{\hspace{.03\linewidth}}c@{}}
\includegraphics[width=0.22\linewidth]{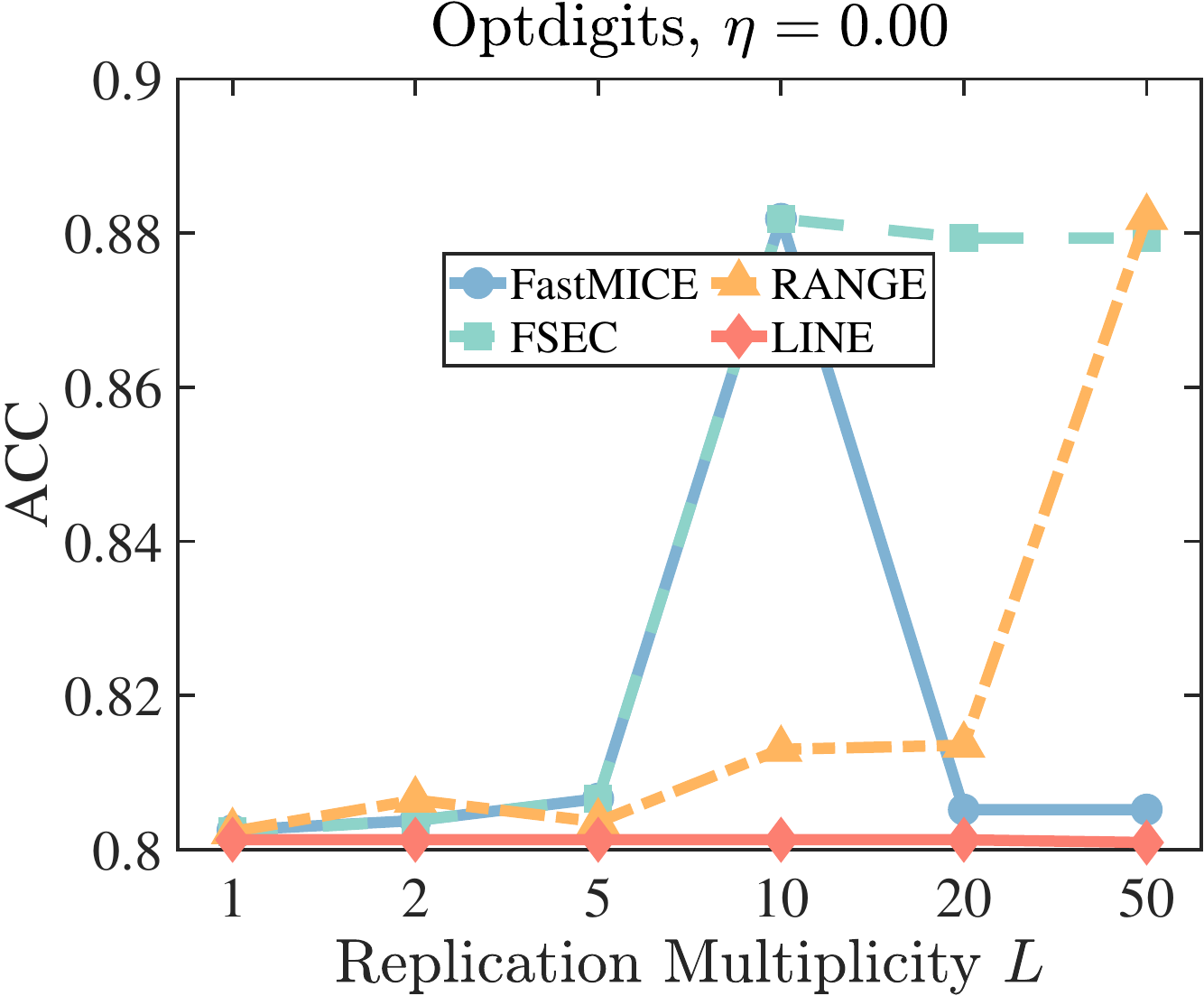}&
\includegraphics[width=0.22\linewidth]{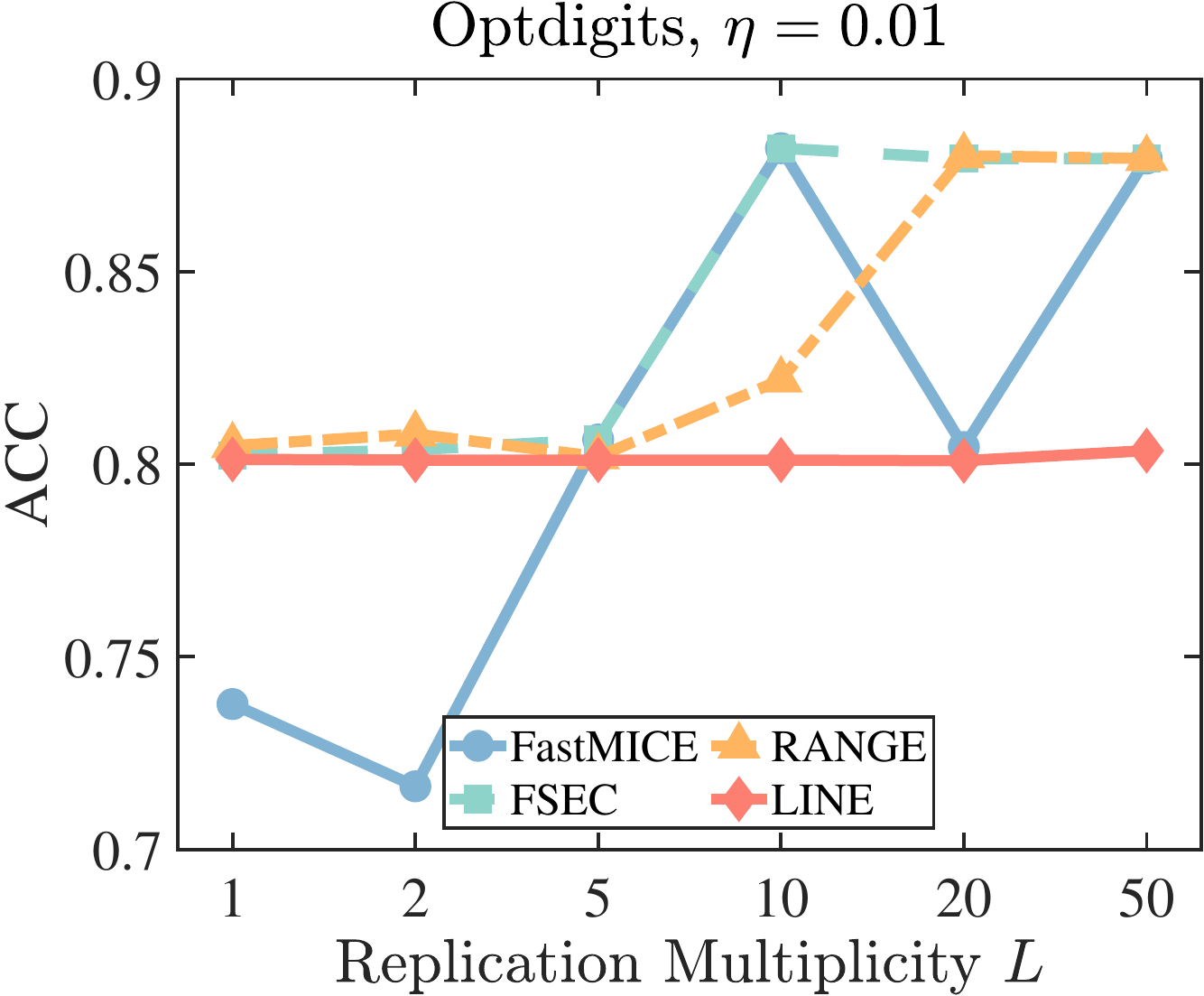}&
\includegraphics[width=0.22\linewidth]{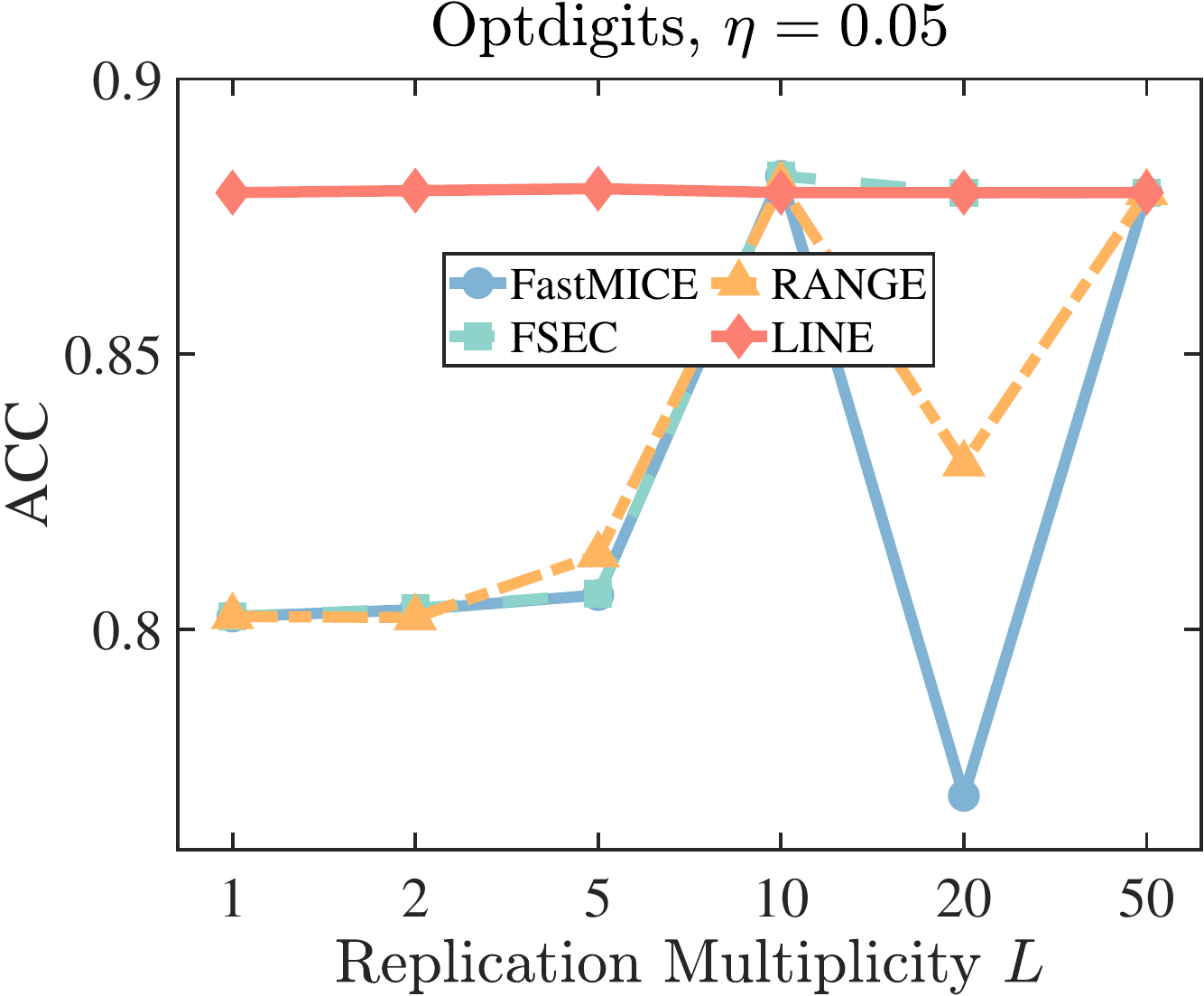}&
\includegraphics[width=0.22\linewidth]{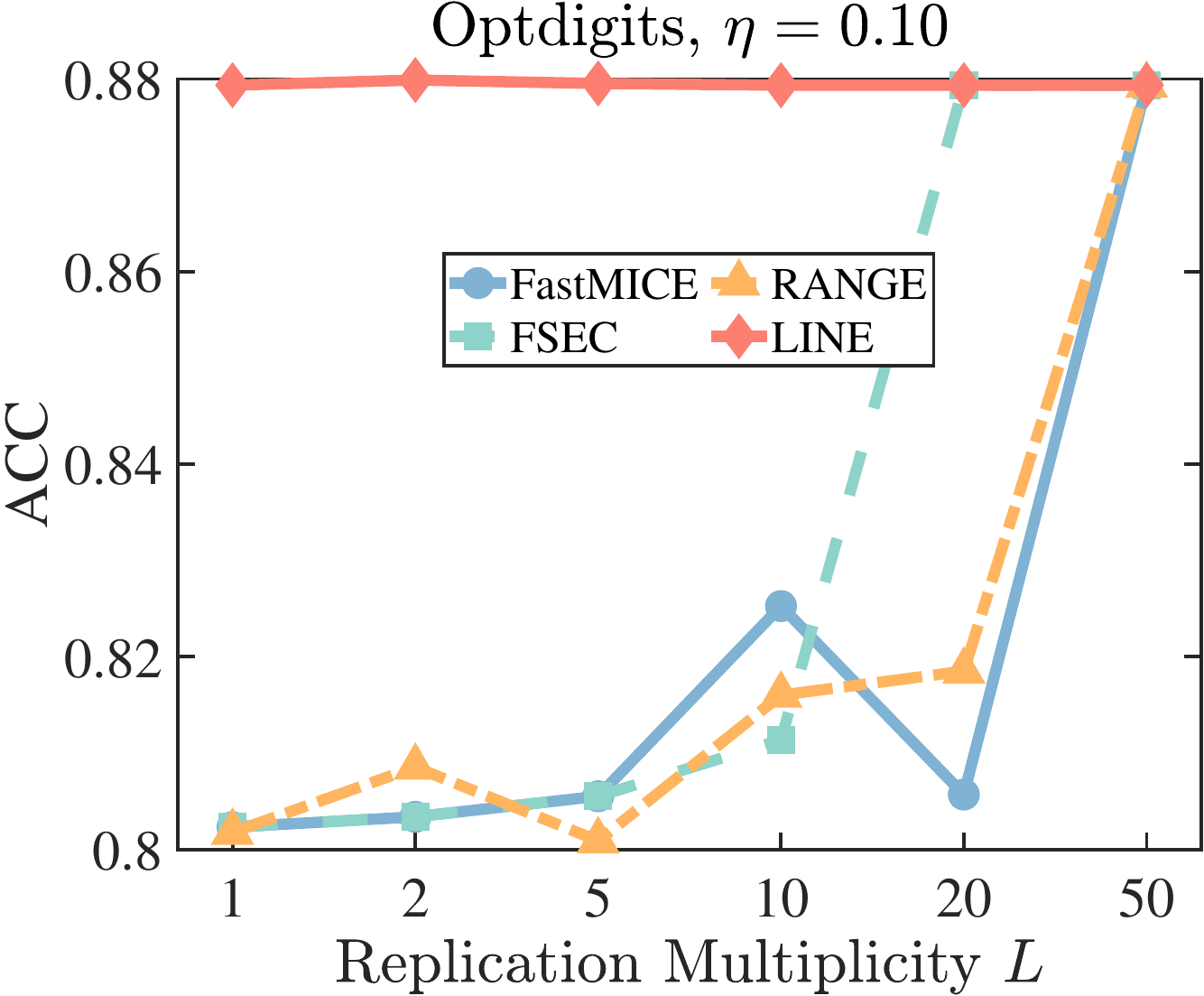}\\
(i) $\eta=0.00$ & (j) $\eta=0.01$ & (k) $\eta=0.05$ & (l) $\eta=0.10$
\end{tabular}

\caption{ACC under different replication multiplicities $L$ and assignment perturbation rates $\eta$ on EMNIST, NF-ToN-IoT, and Optdigits.}
\label{fig:replication_part1}
\end{figure*}
\begin{figure*}[!t]
\centering
\begin{tabular}{@{}c@{\hspace{.03\linewidth}}c@{\hspace{.03\linewidth}}c@{\hspace{.03\linewidth}}c@{}}
\includegraphics[width=0.22\linewidth]{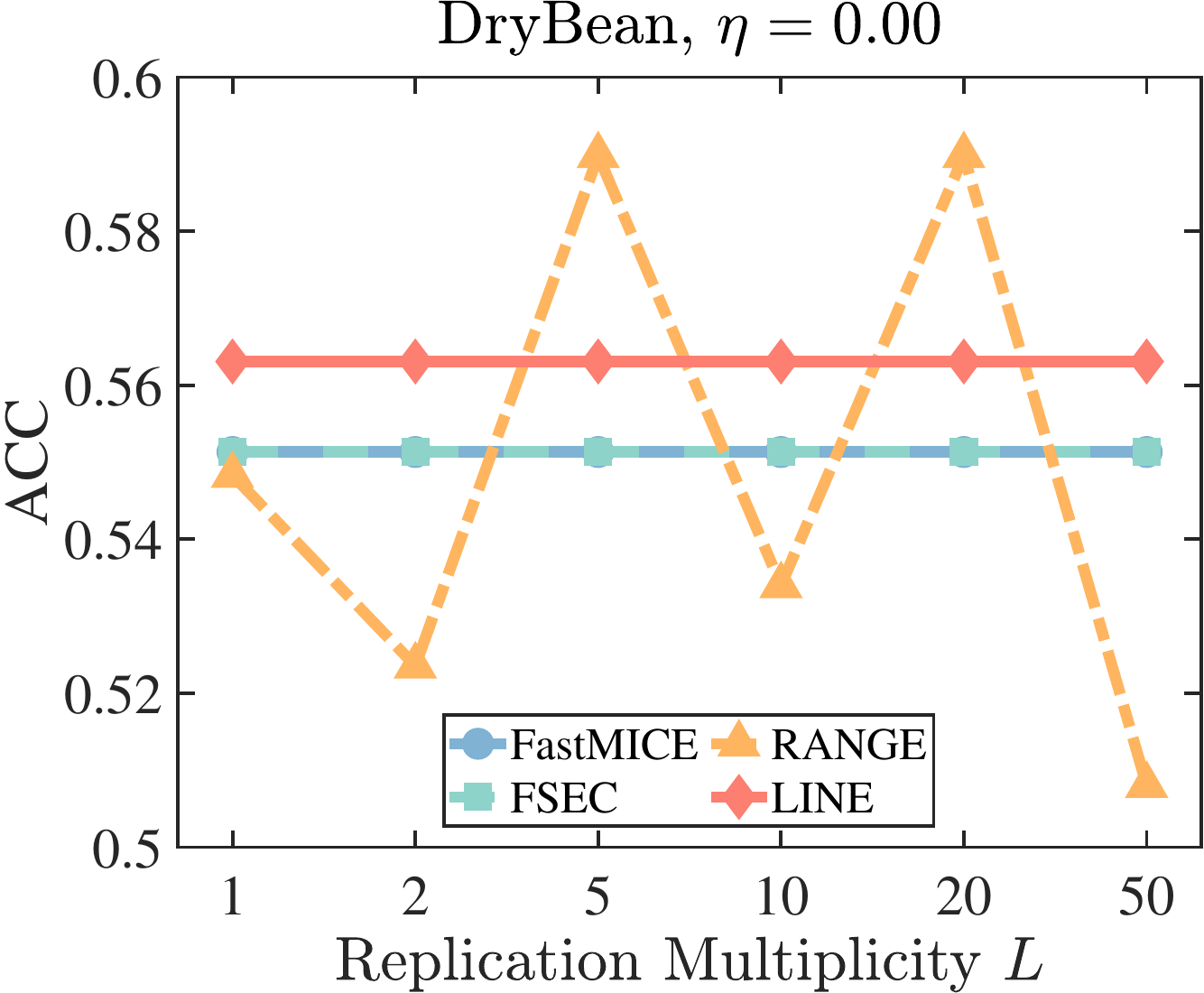}&
\includegraphics[width=0.22\linewidth]{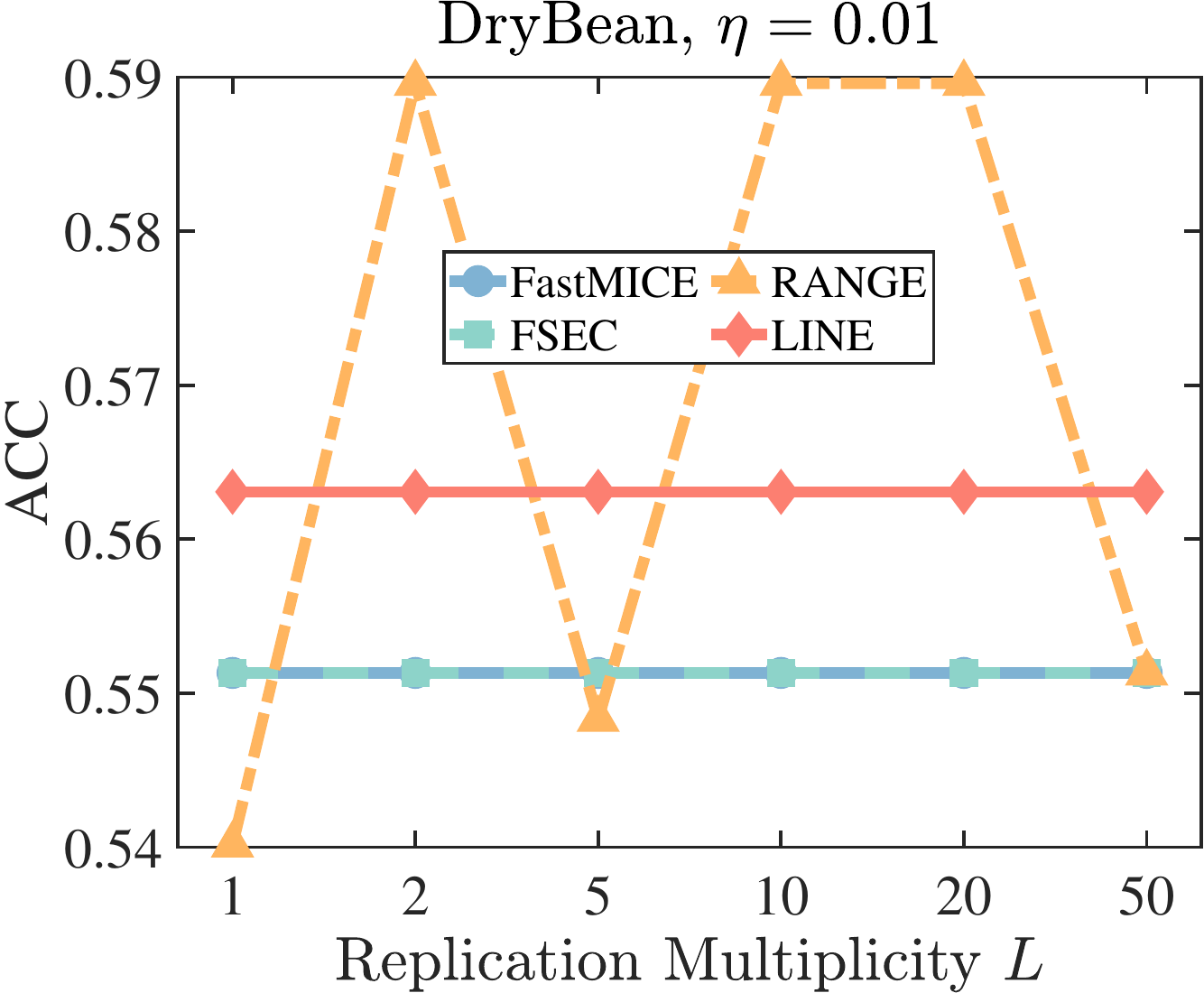}&
\includegraphics[width=0.22\linewidth]{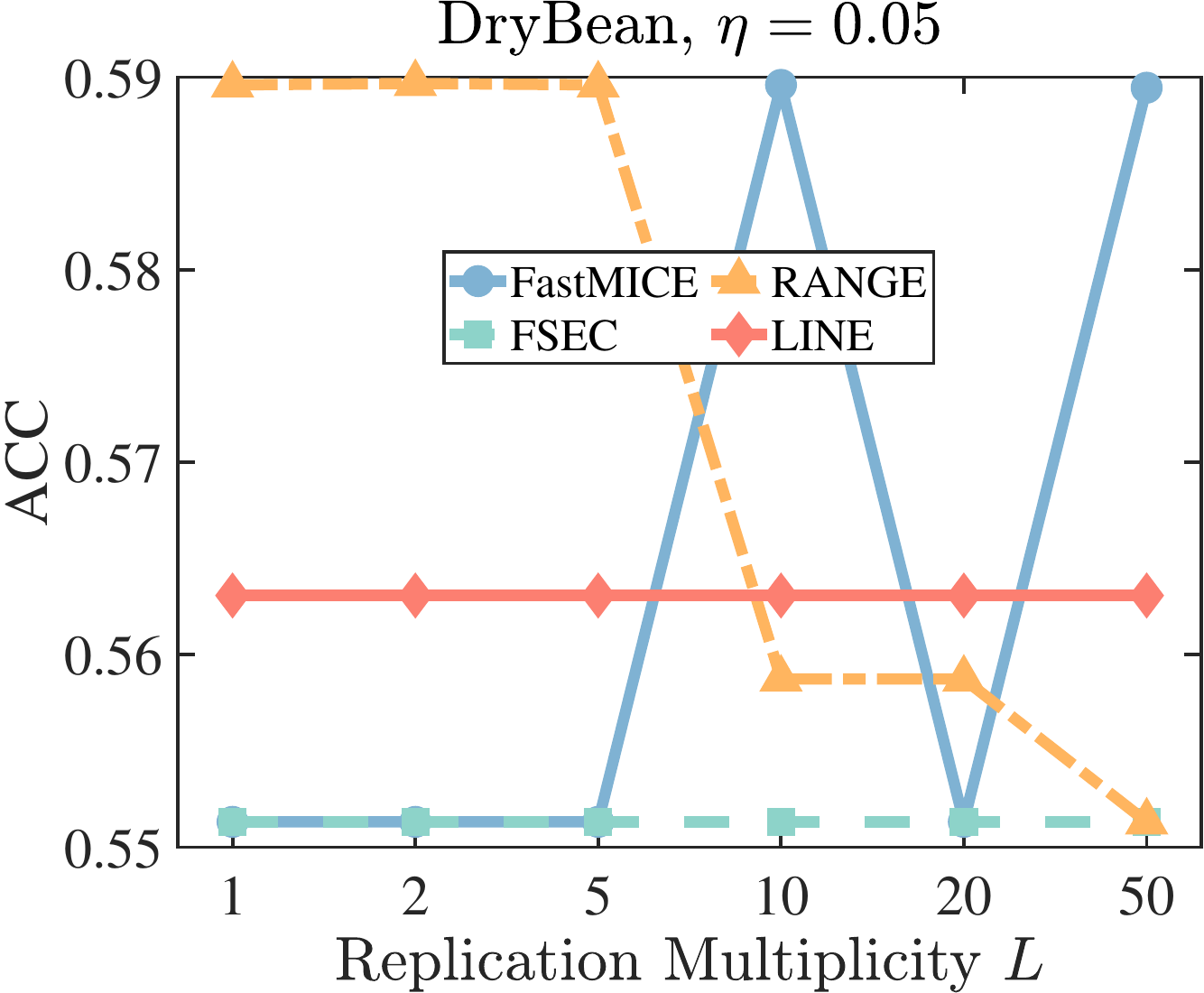}&
\includegraphics[width=0.22\linewidth]{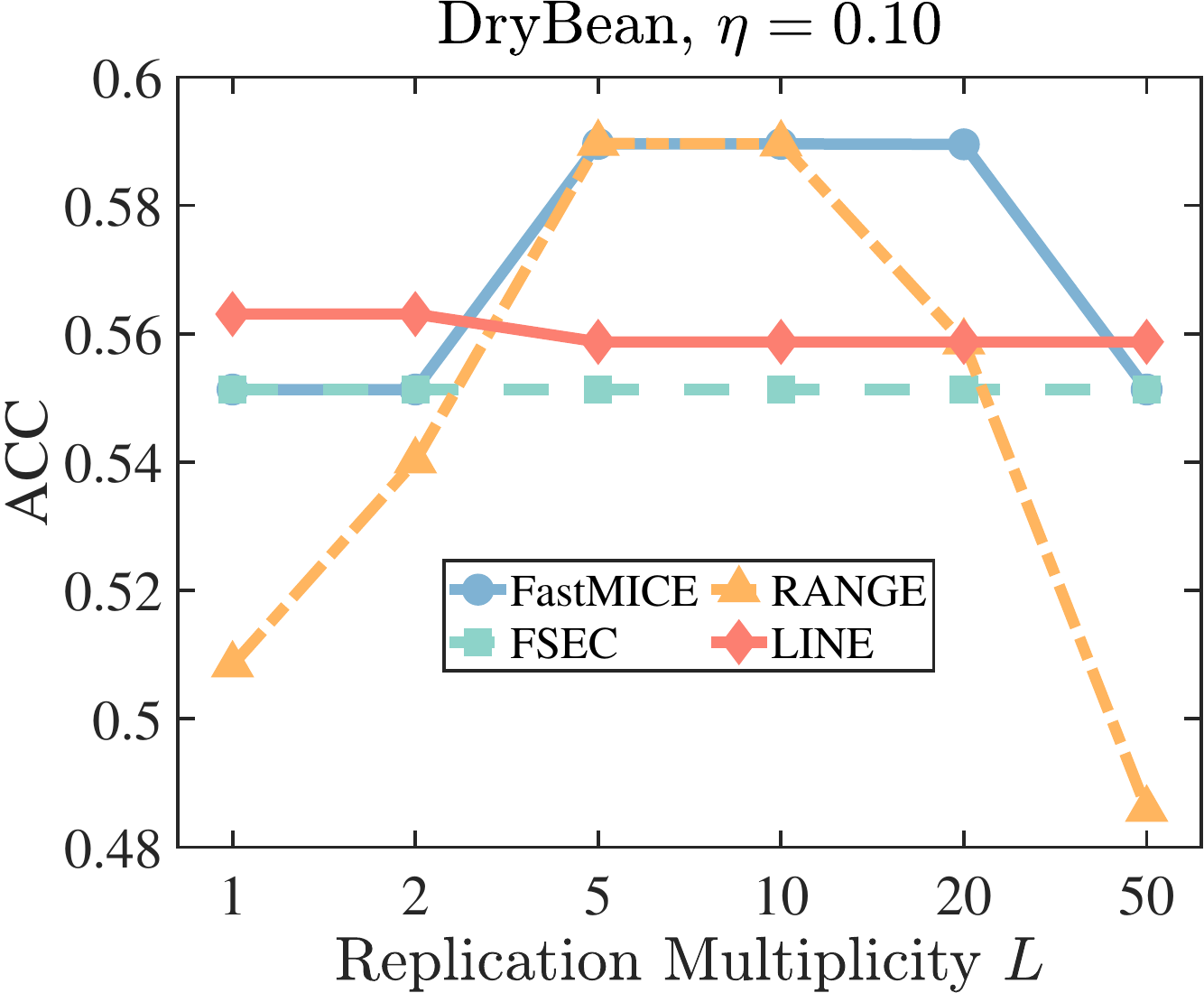}\\
(a) $\eta=0.00$ & (b) $\eta=0.01$ & (c) $\eta=0.05$ & (d) $\eta=0.10$
\end{tabular}
\begin{tabular}{@{}c@{\hspace{.03\linewidth}}c@{\hspace{.03\linewidth}}c@{\hspace{.03\linewidth}}c@{}}
\includegraphics[width=0.22\linewidth]{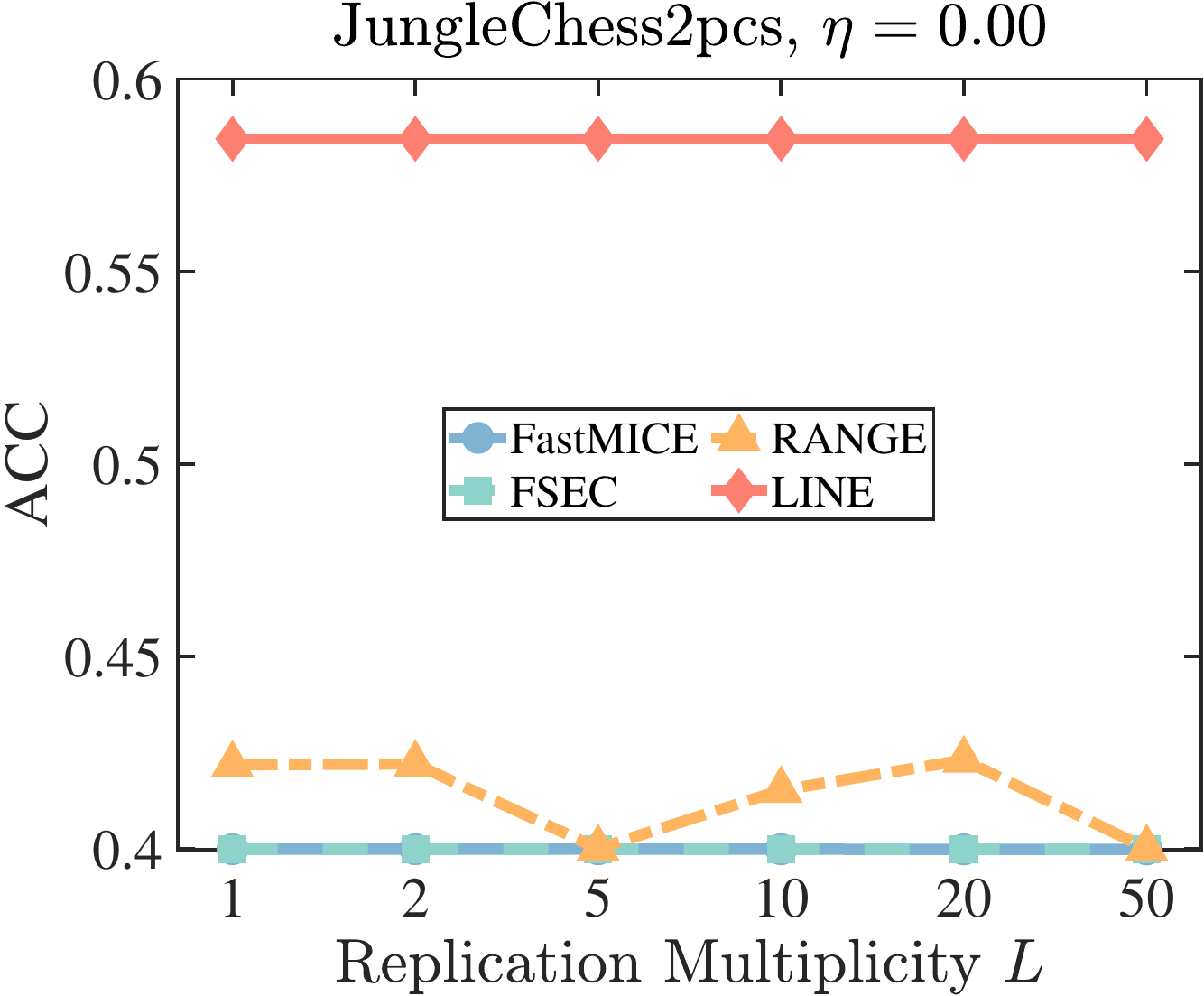}&
\includegraphics[width=0.22\linewidth]{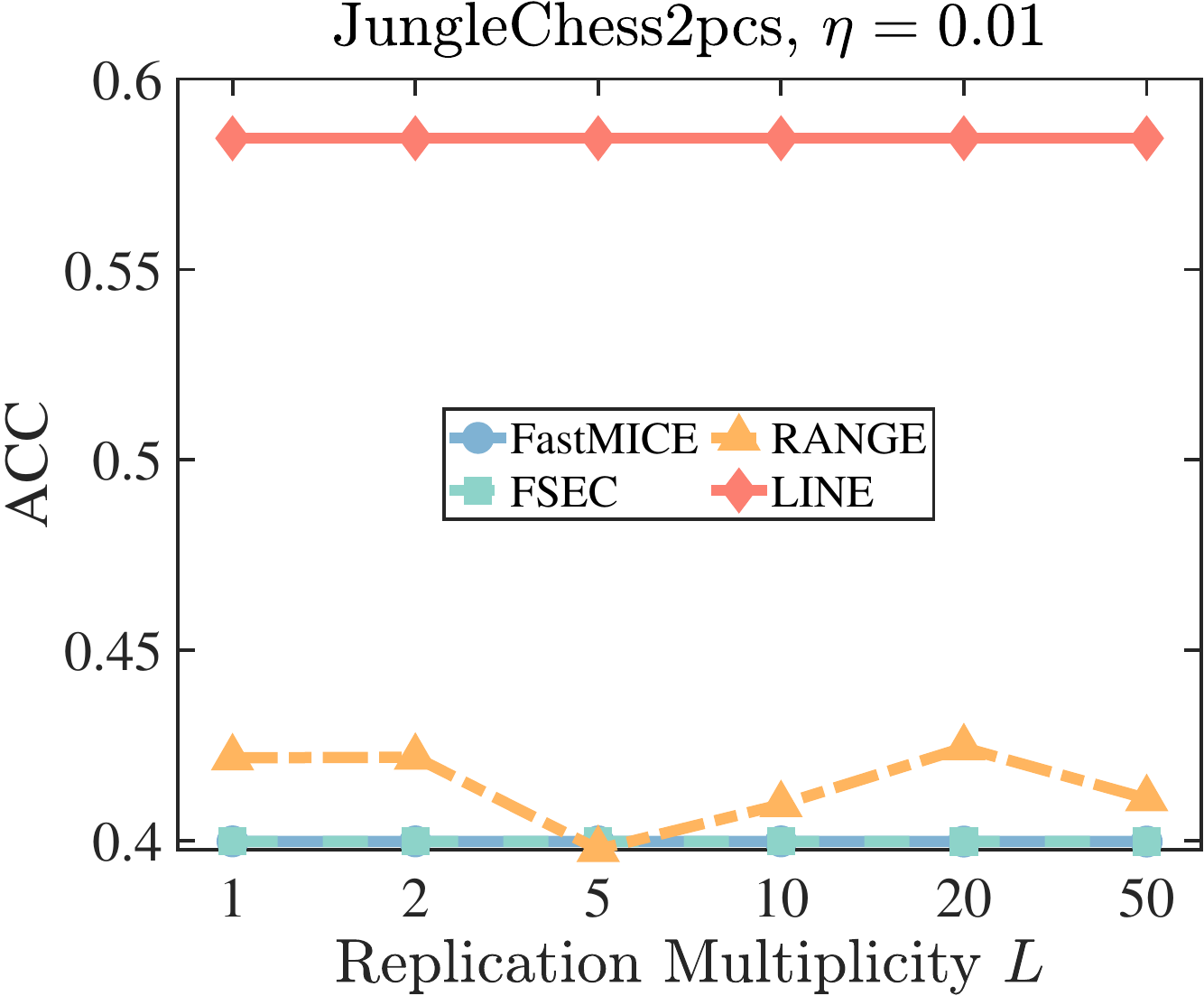}&
\includegraphics[width=0.22\linewidth]{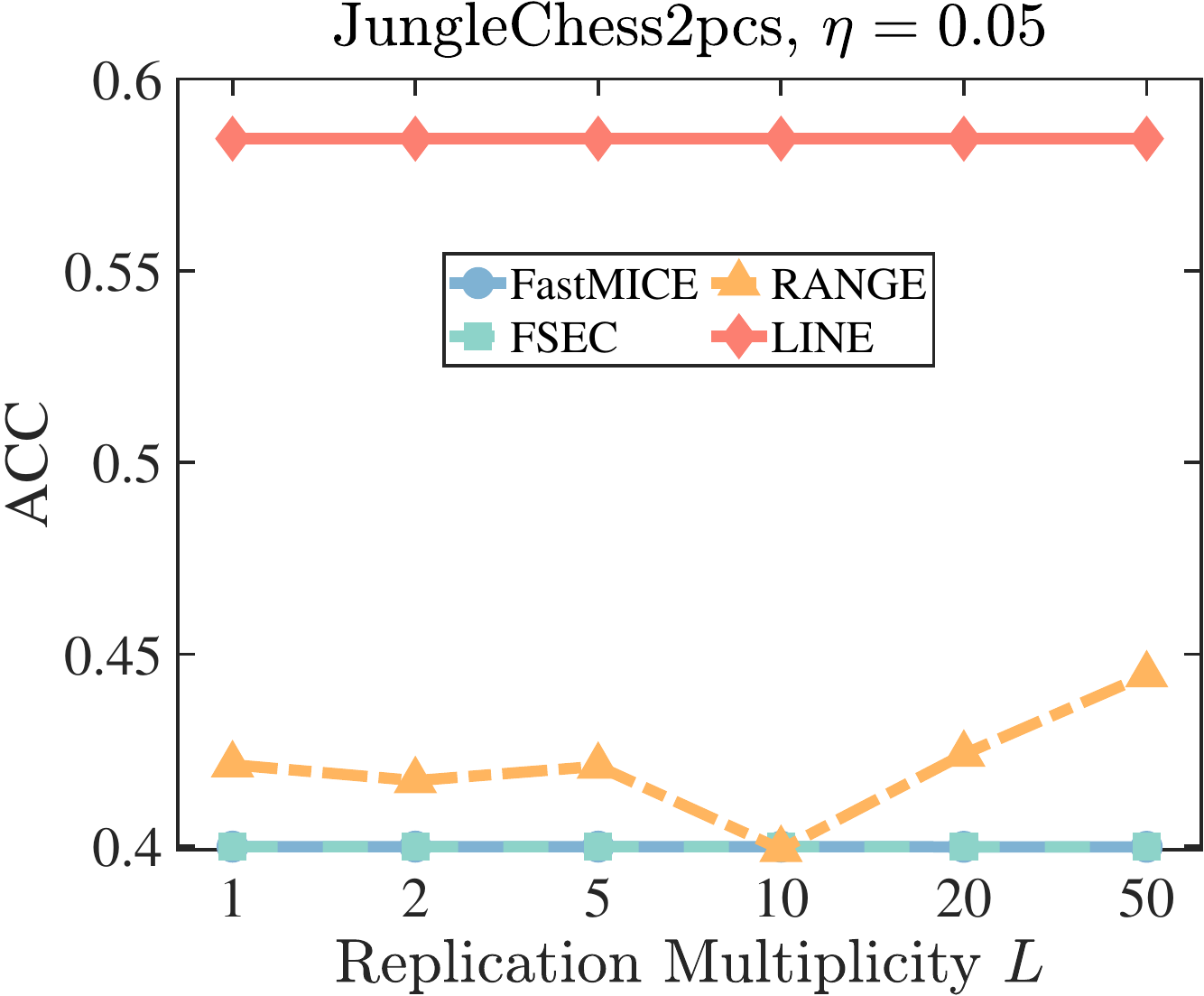}&
\includegraphics[width=0.22\linewidth]{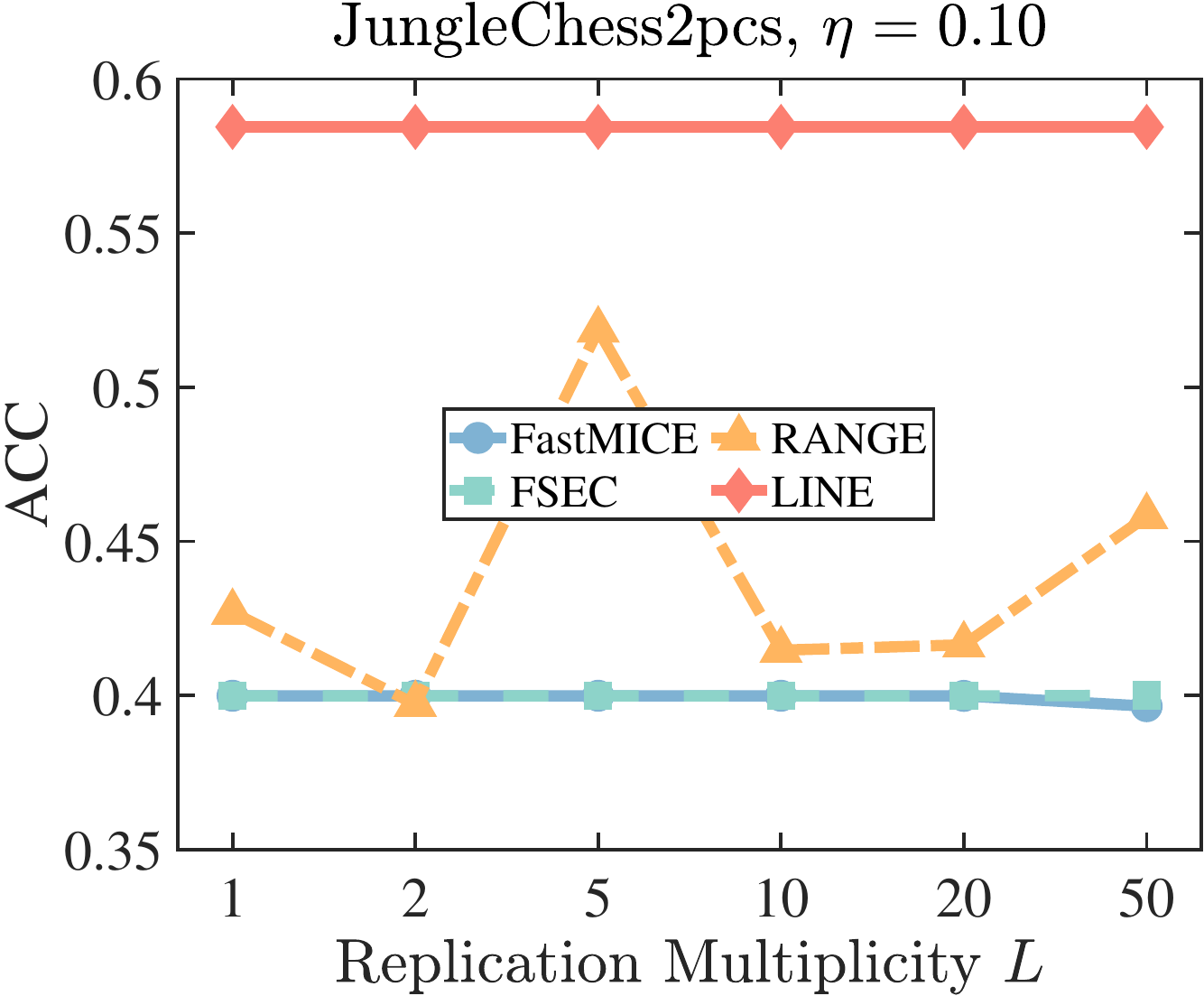}\\
(e) $\eta=0.00$ & (f) $\eta=0.01$ & (g) $\eta=0.05$ & (h) $\eta=0.10$
\end{tabular}
\begin{tabular}{@{}c@{\hspace{.03\linewidth}}c@{\hspace{.03\linewidth}}c@{\hspace{.03\linewidth}}c@{}}
\includegraphics[width=0.22\linewidth]{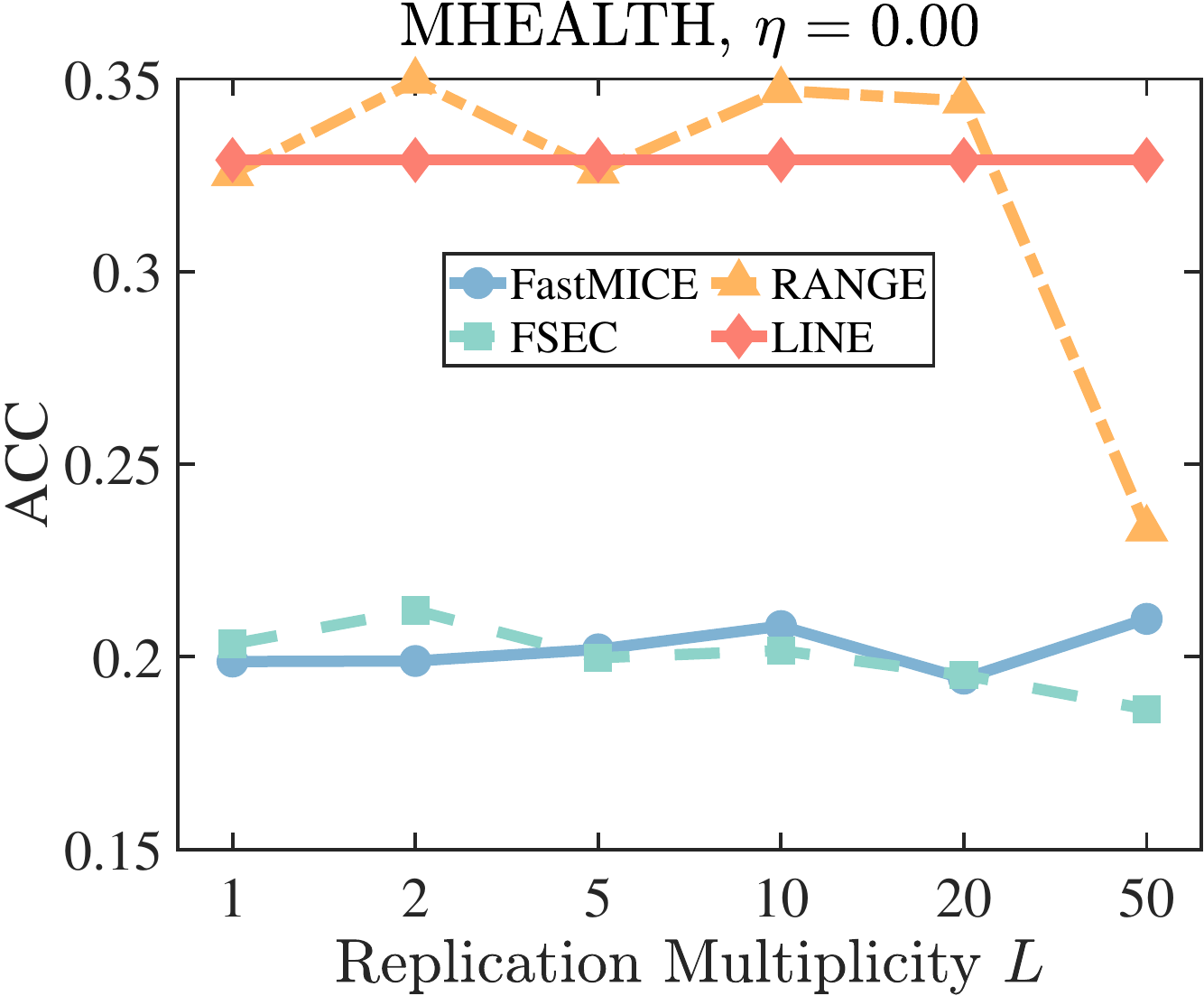}&
\includegraphics[width=0.22\linewidth]{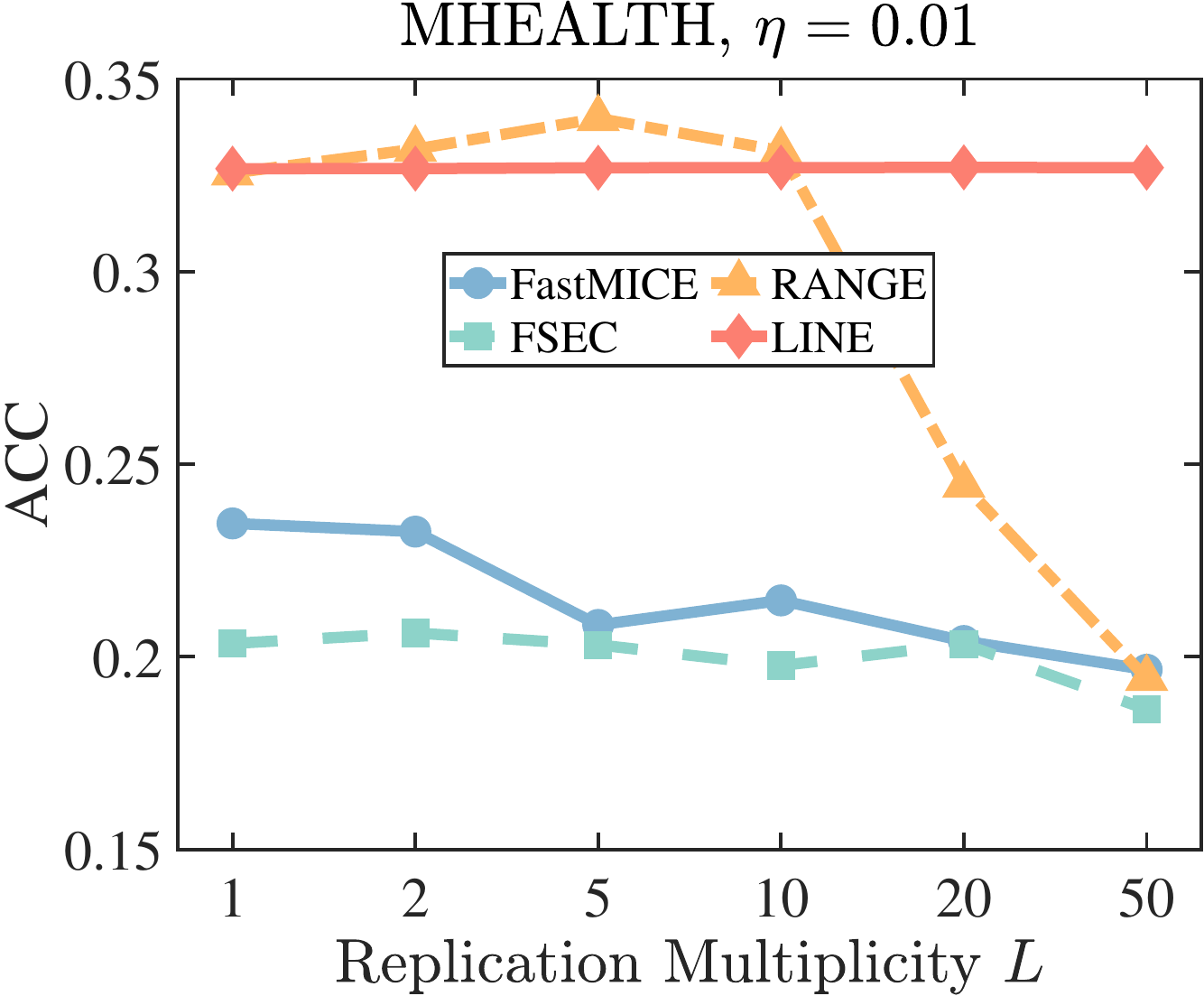}&
\includegraphics[width=0.22\linewidth]{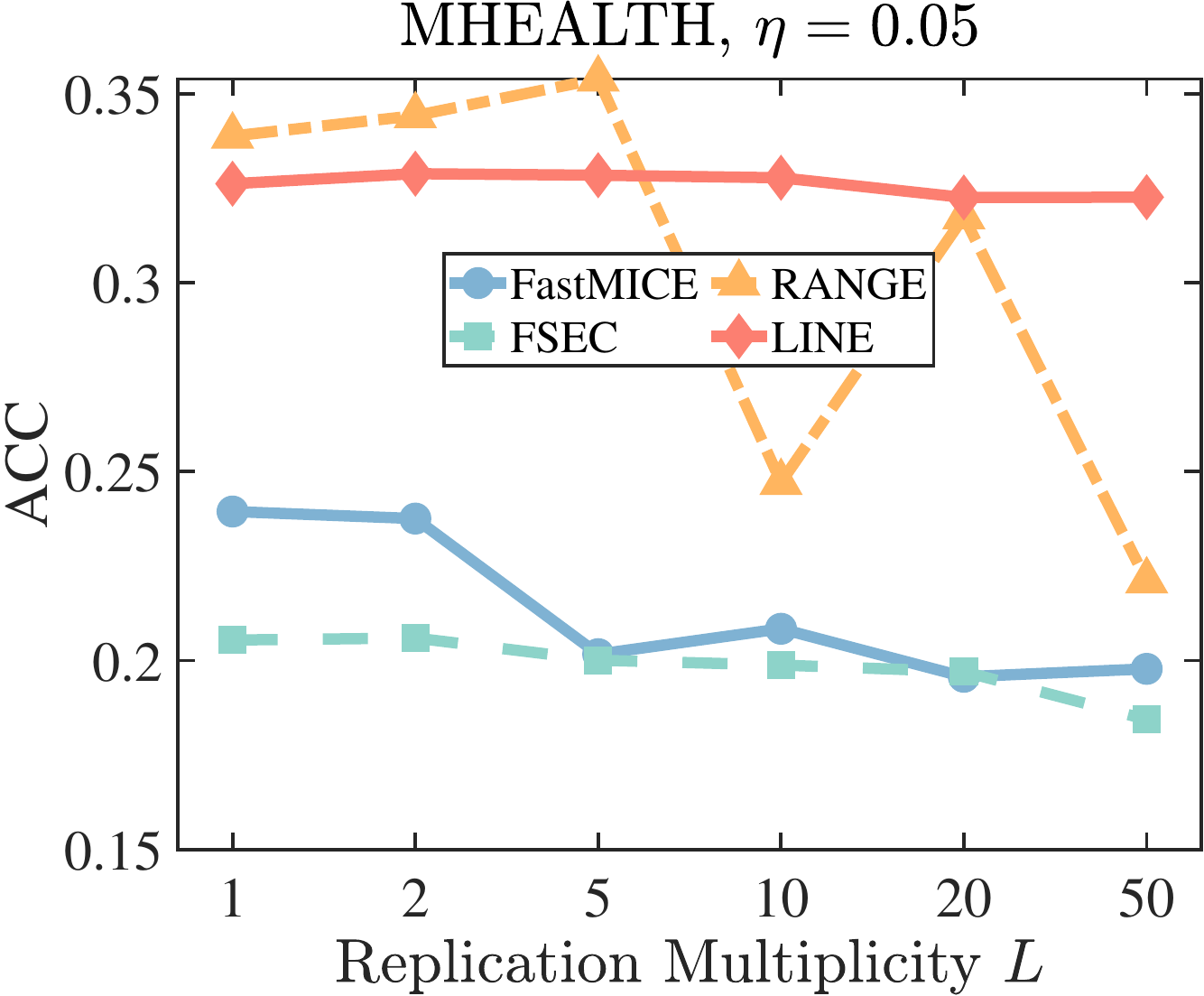}&
\includegraphics[width=0.22\linewidth]{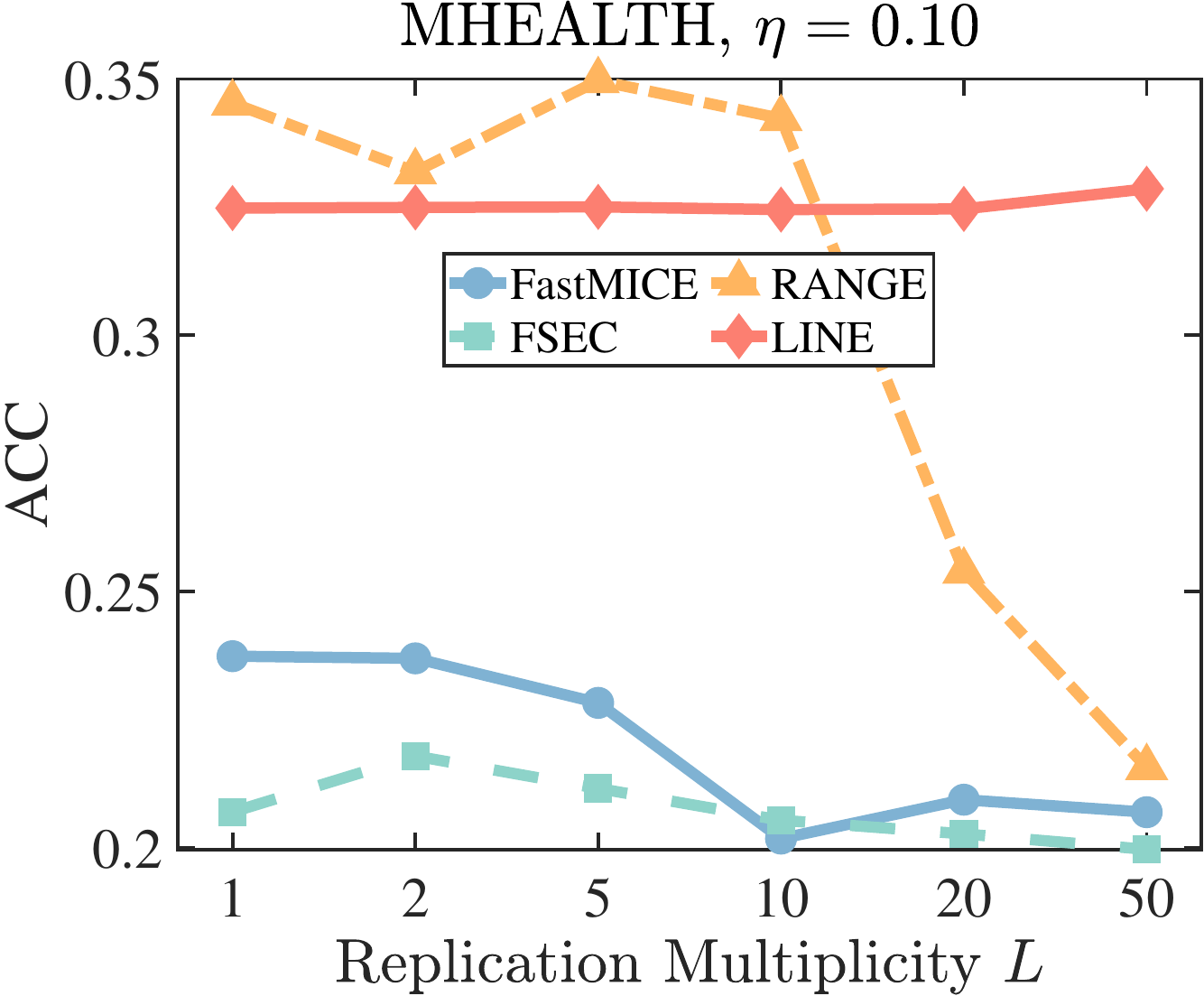}\\
(i) $\eta=0.00$ & (j) $\eta=0.01$ & (k) $\eta=0.05$ & (l) $\eta=0.10$
\end{tabular}
\caption{ACC under different replication multiplicities $L$ and assignment perturbation rates $\eta$ on DryBean, JungleChess2pcs, and MHEALTH.}
\label{fig:replication_part2}
\end{figure*}
\begin{figure*}[!t]
\centering
\begin{tabular}{@{}c@{\hspace{.03\linewidth}}c@{\hspace{.03\linewidth}}c@{\hspace{.03\linewidth}}c@{}}
\includegraphics[width=0.22\linewidth]{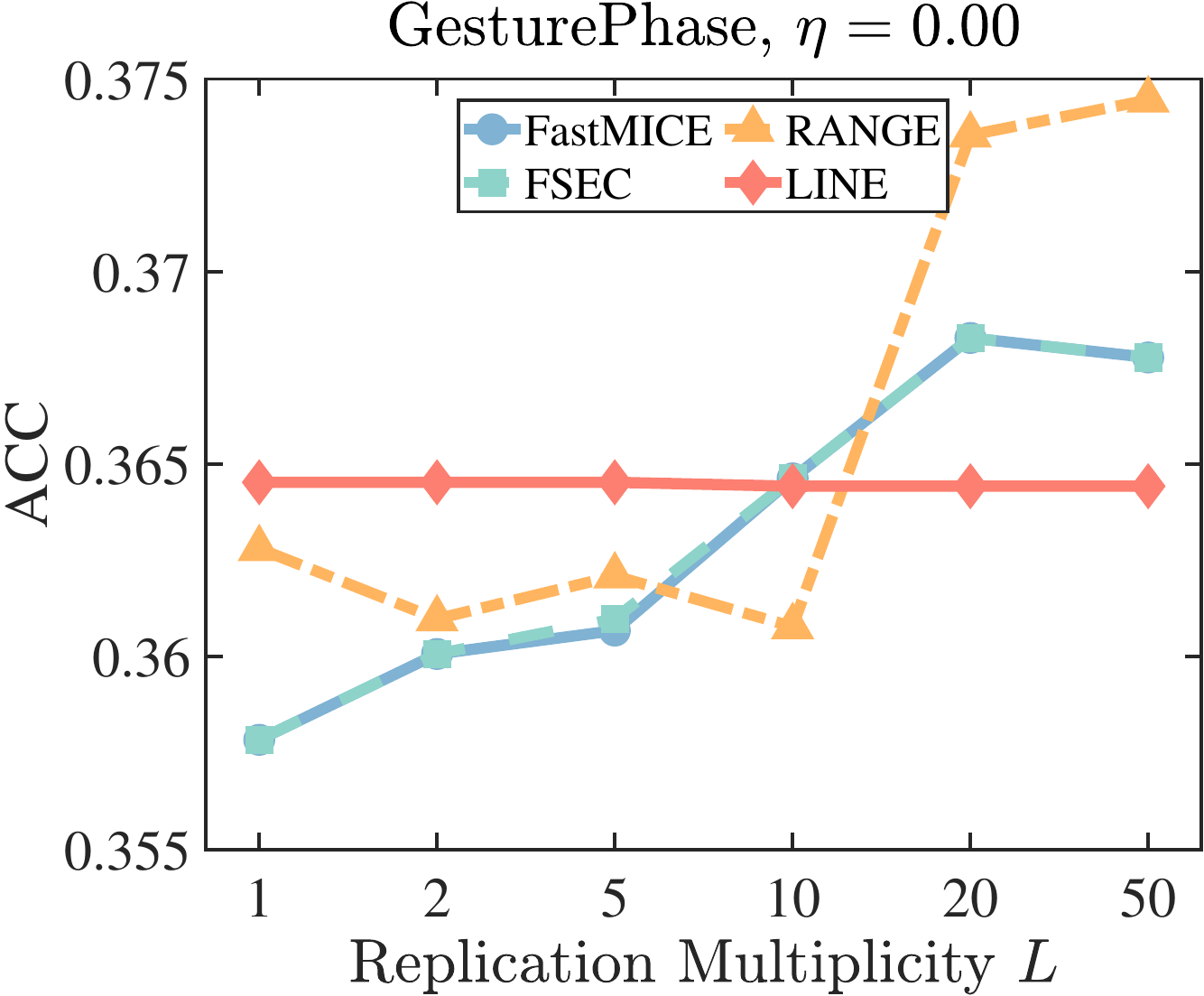}&
\includegraphics[width=0.22\linewidth]{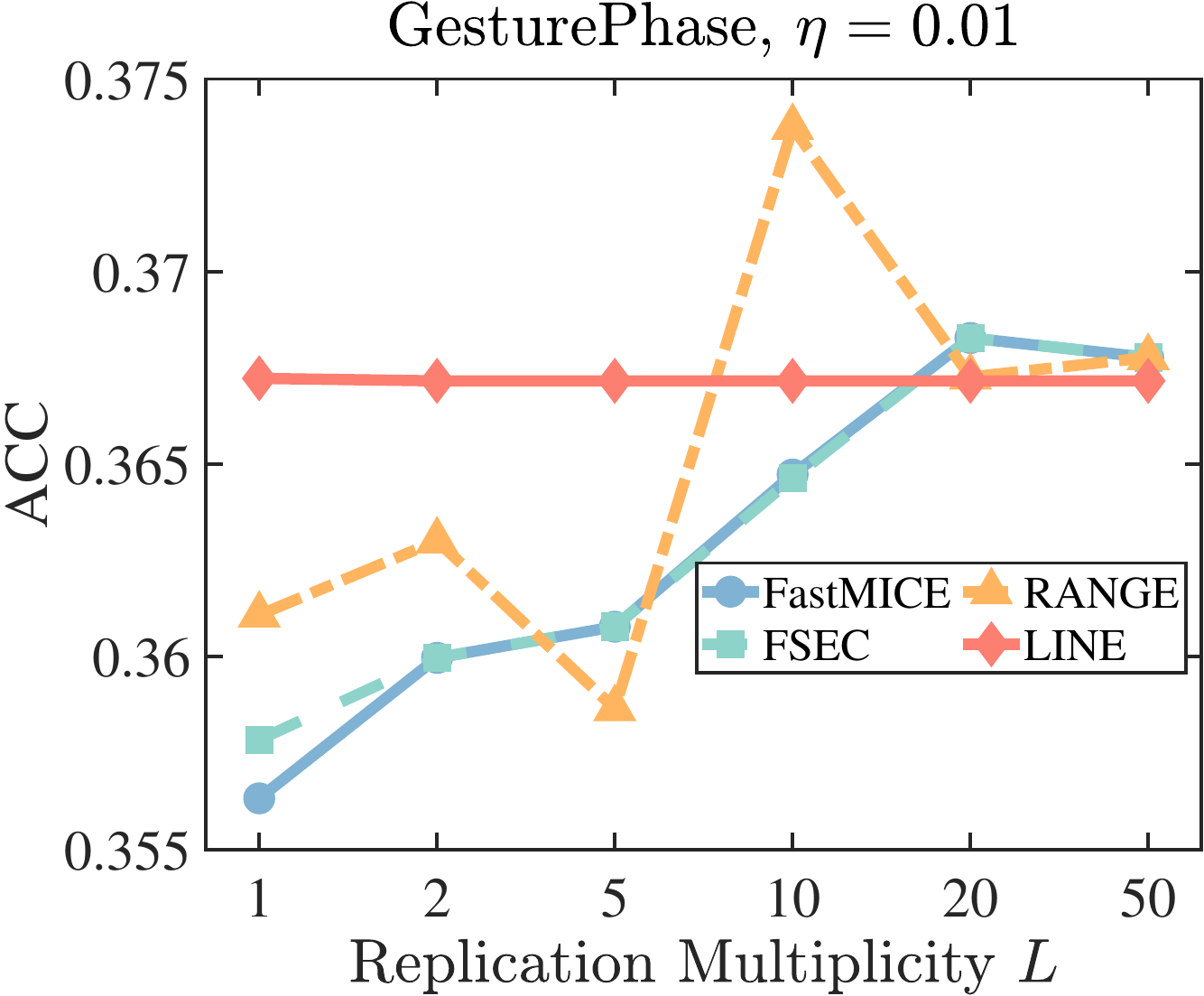}&
\includegraphics[width=0.22\linewidth]{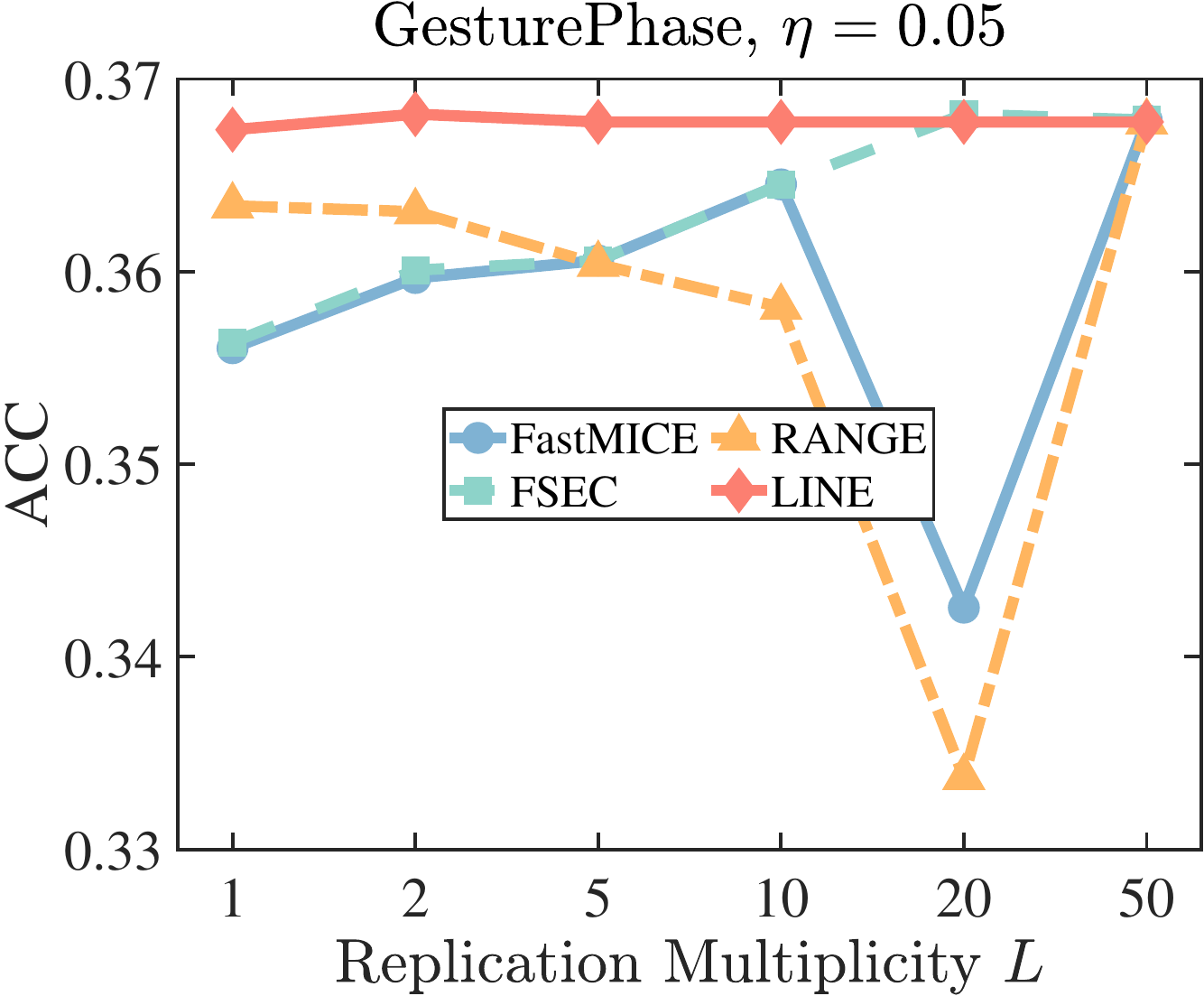}&
\includegraphics[width=0.22\linewidth]{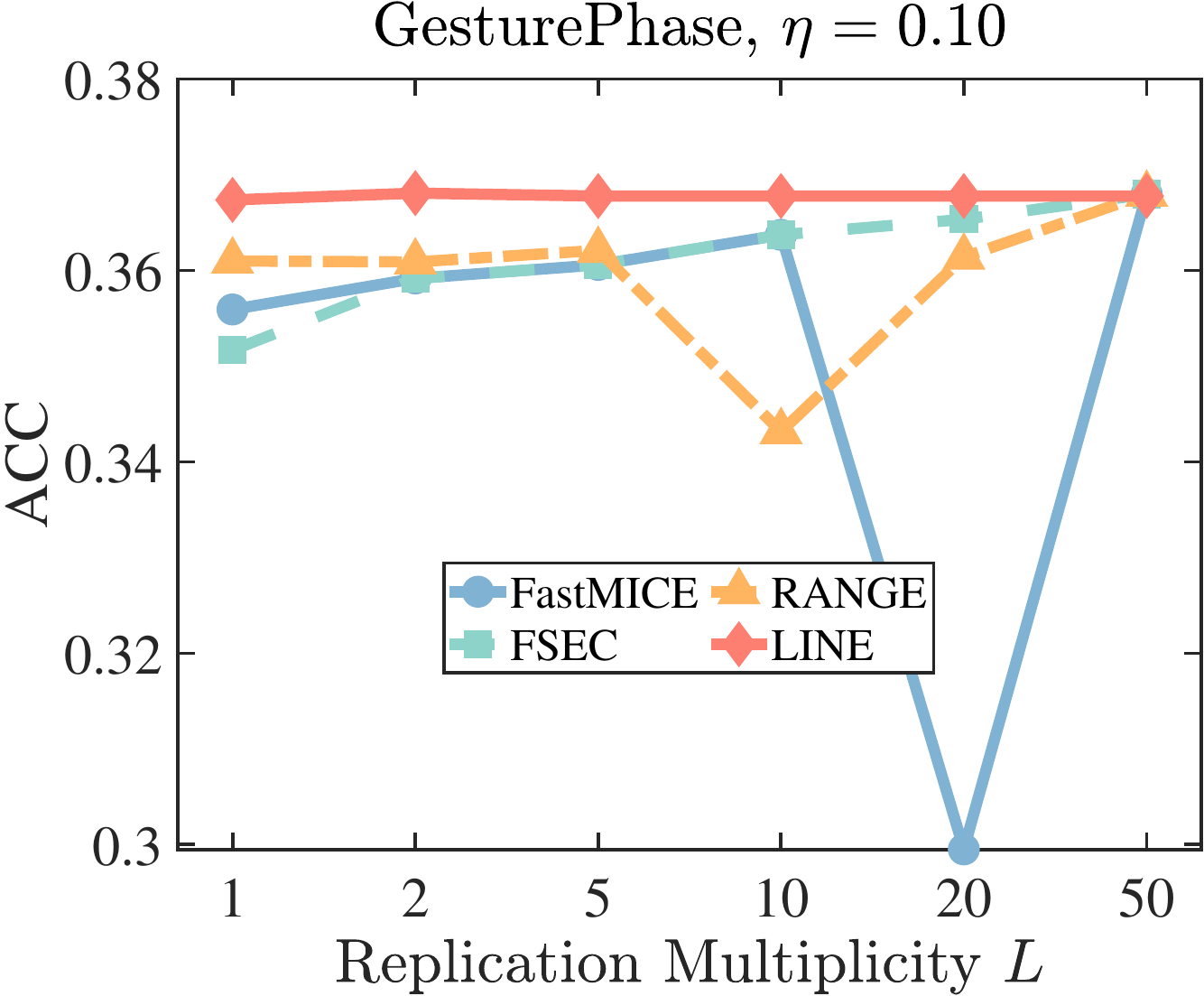}\\
(a) $\eta=0.00$ & (b) $\eta=0.01$ & (c) $\eta=0.05$ & (d) $\eta=0.10$
\end{tabular}

\begin{tabular}{@{}c@{\hspace{.03\linewidth}}c@{\hspace{.03\linewidth}}c@{\hspace{.03\linewidth}}c@{}}
\includegraphics[width=0.22\linewidth]{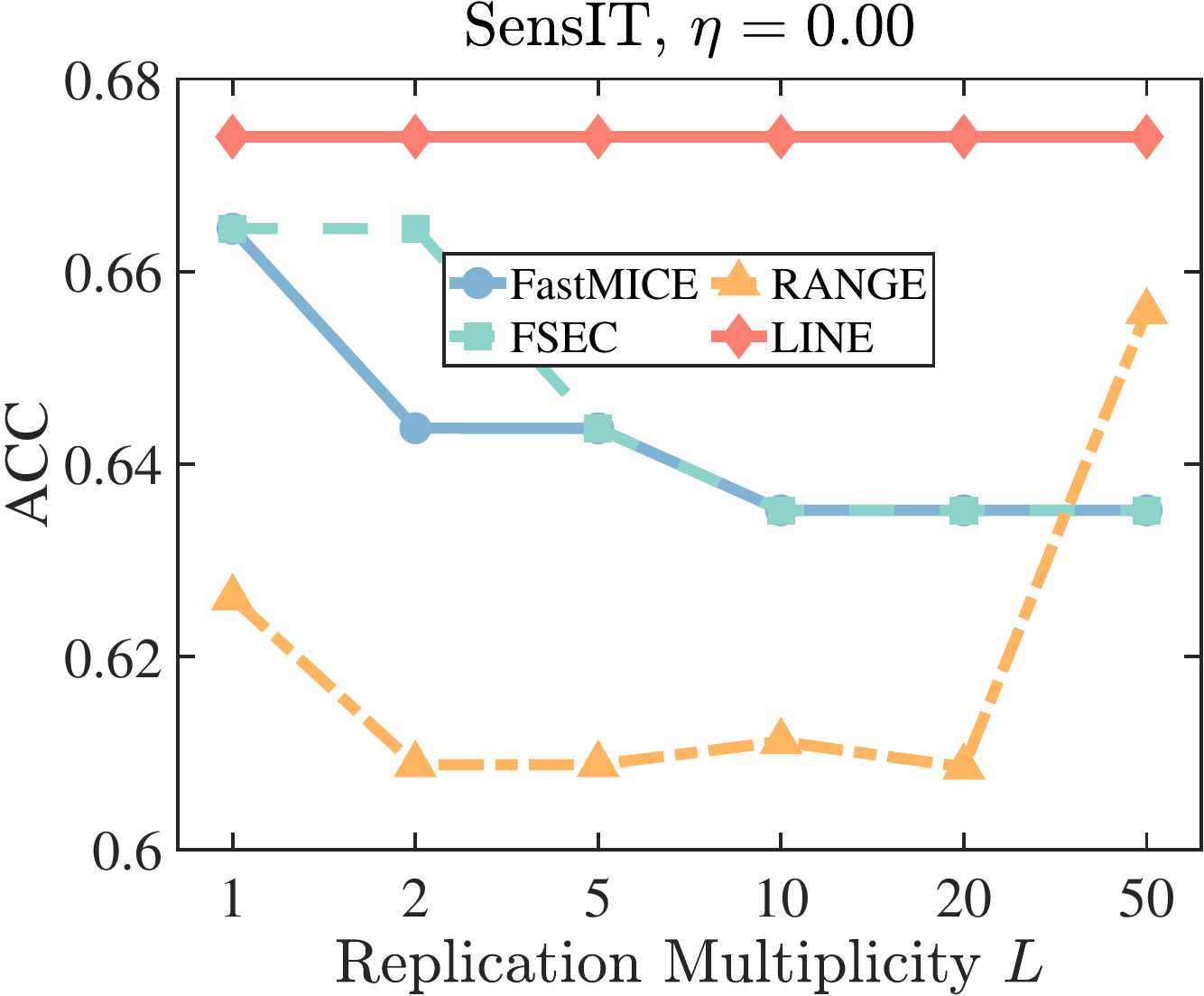}&
\includegraphics[width=0.22\linewidth]{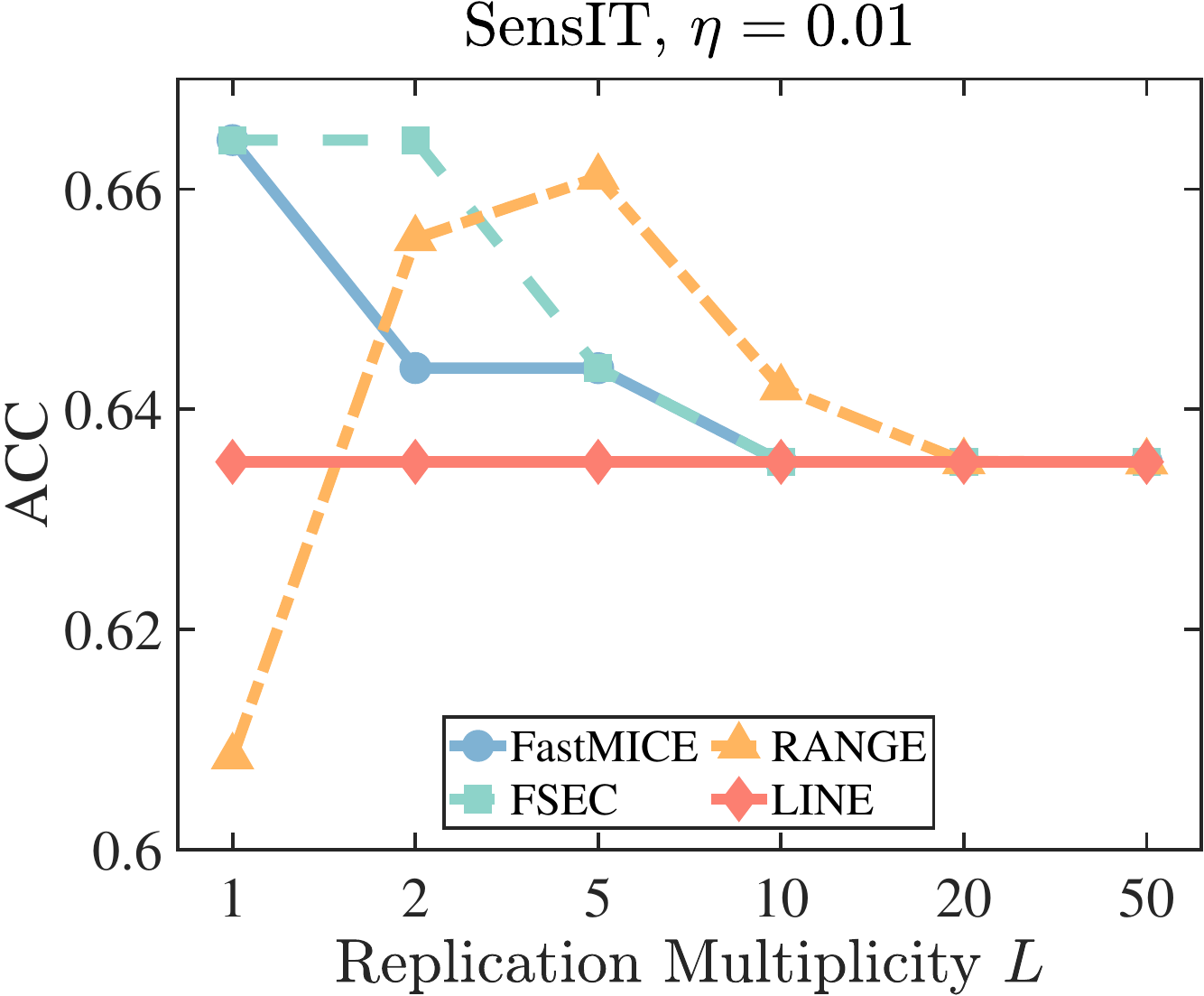}&
\includegraphics[width=0.22\linewidth]{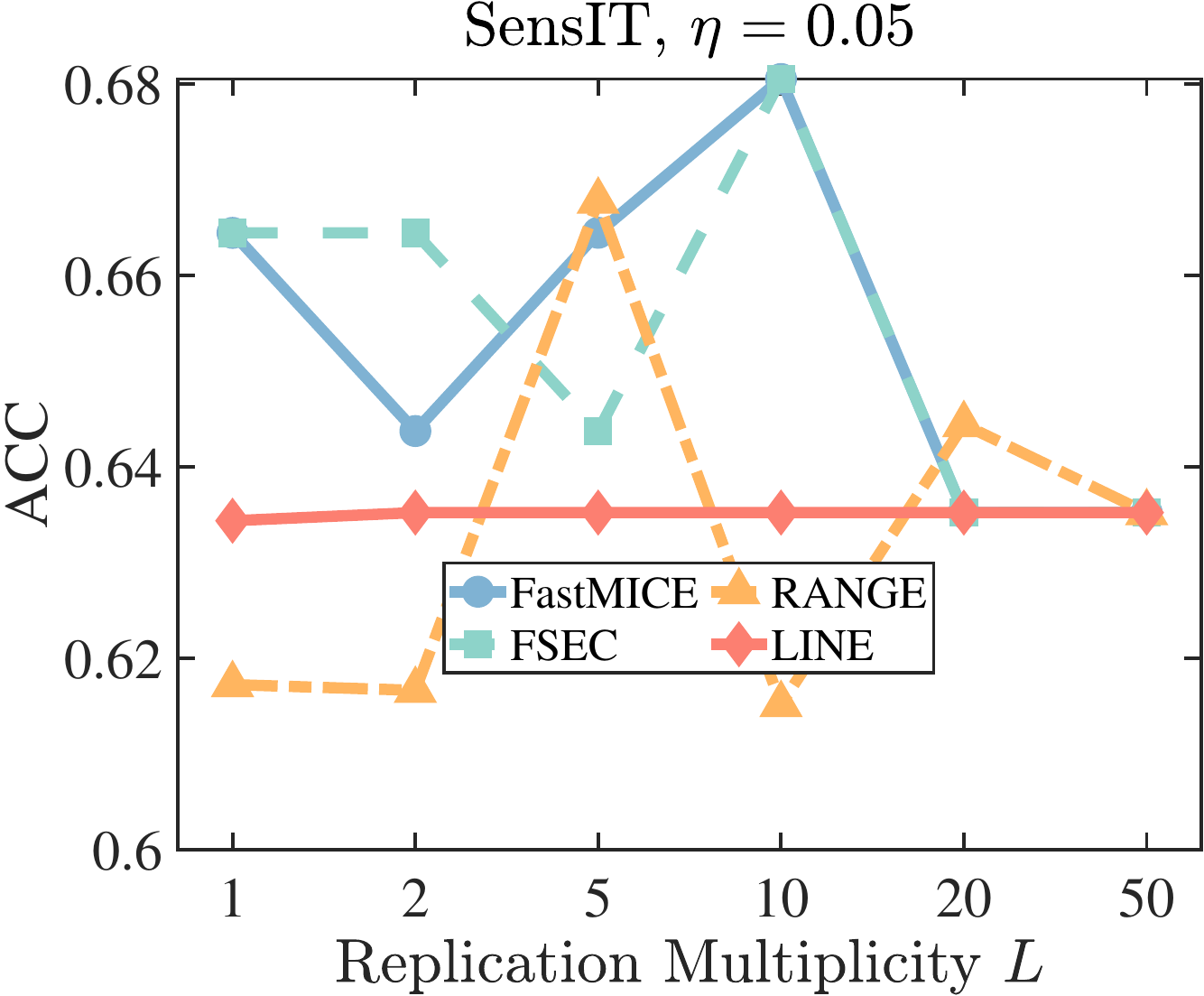}&
\includegraphics[width=0.22\linewidth]{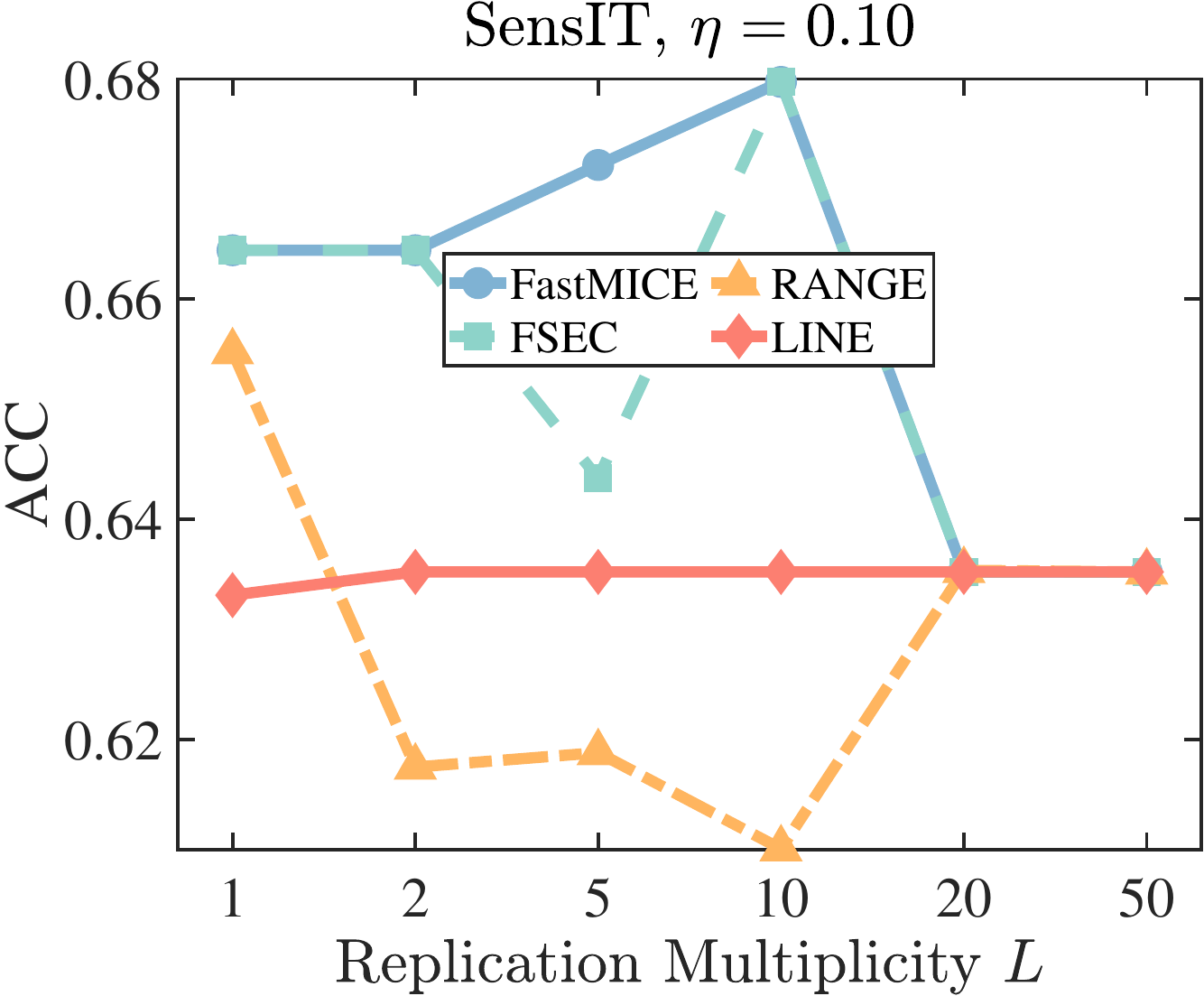}\\
(e) $\eta=0.00$ & (f) $\eta=0.01$ & (g) $\eta=0.05$ & (h) $\eta=0.10$
\end{tabular}

\begin{tabular}{@{}c@{\hspace{.03\linewidth}}c@{\hspace{.03\linewidth}}c@{\hspace{.03\linewidth}}c@{}}
\includegraphics[width=0.22\linewidth]{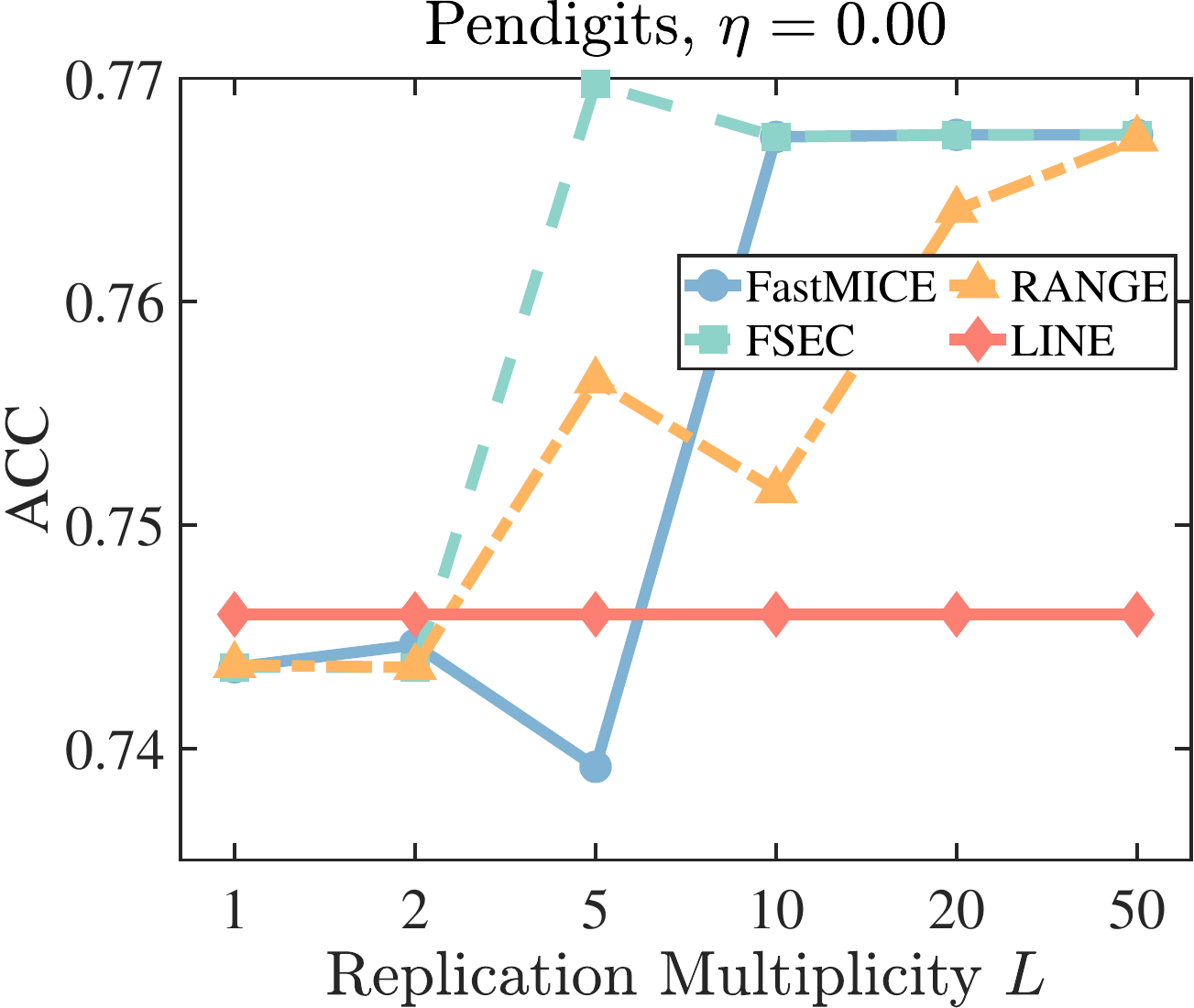}&
\includegraphics[width=0.22\linewidth]{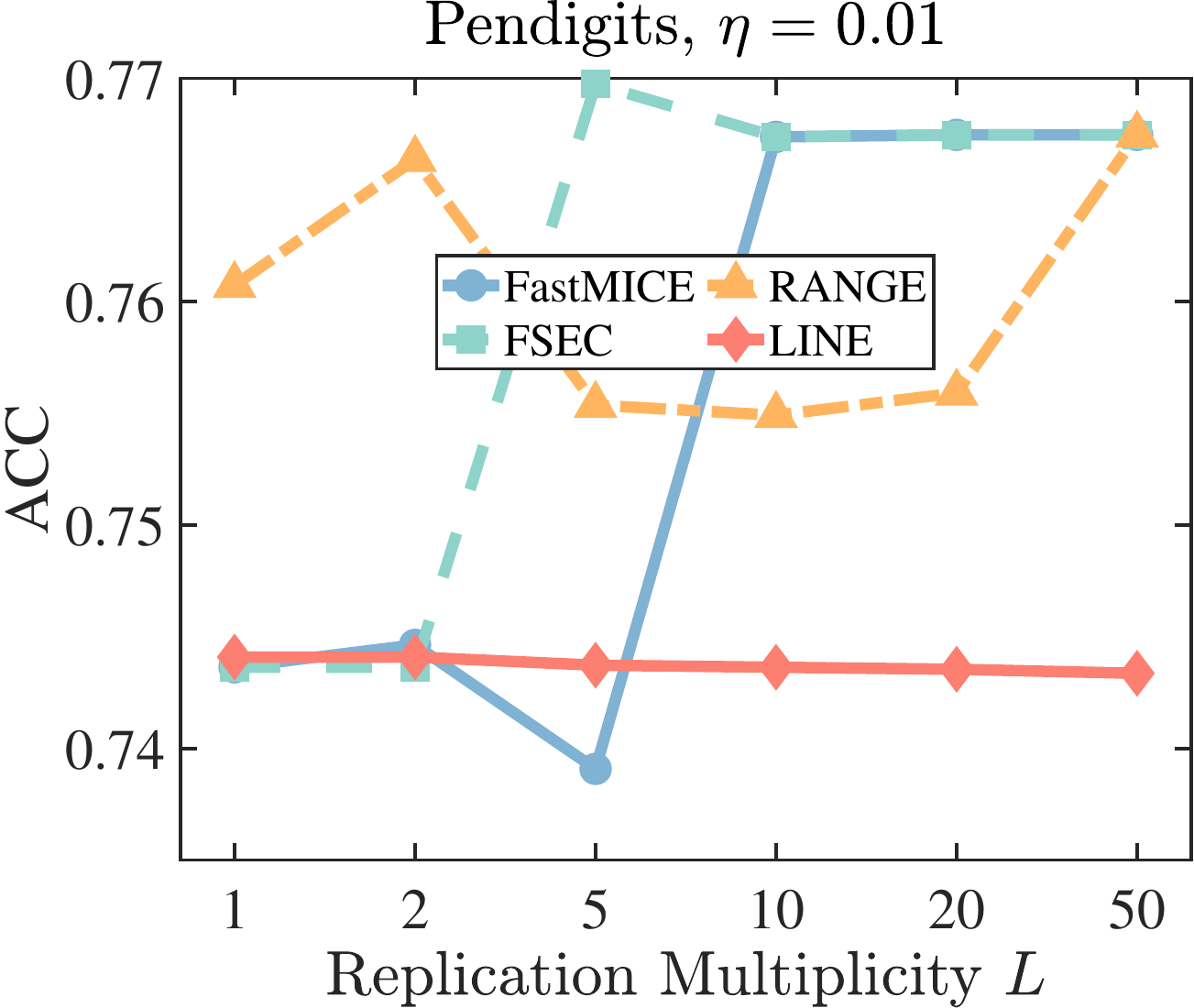}&
\includegraphics[width=0.22\linewidth]{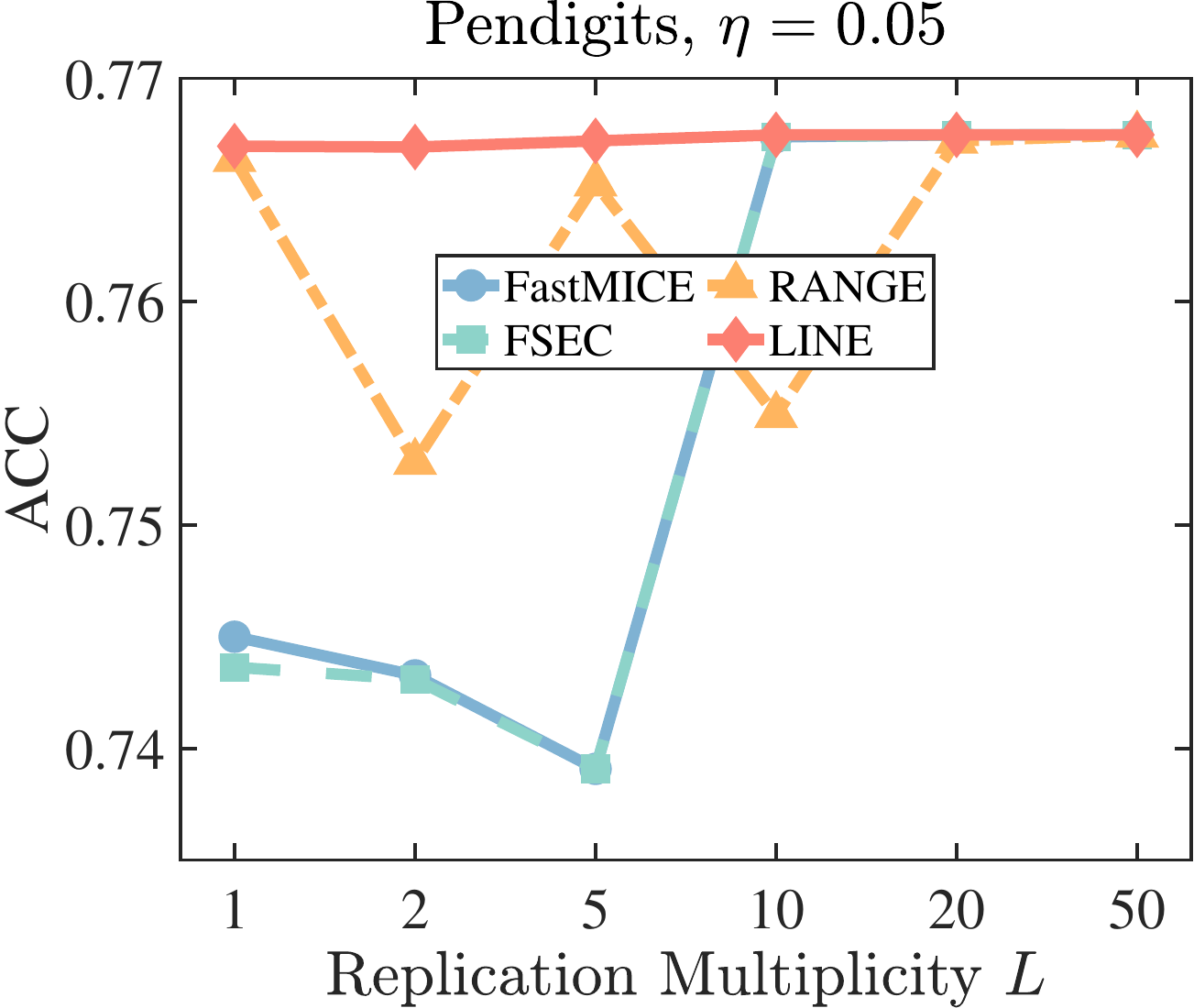}&
\includegraphics[width=0.22\linewidth]{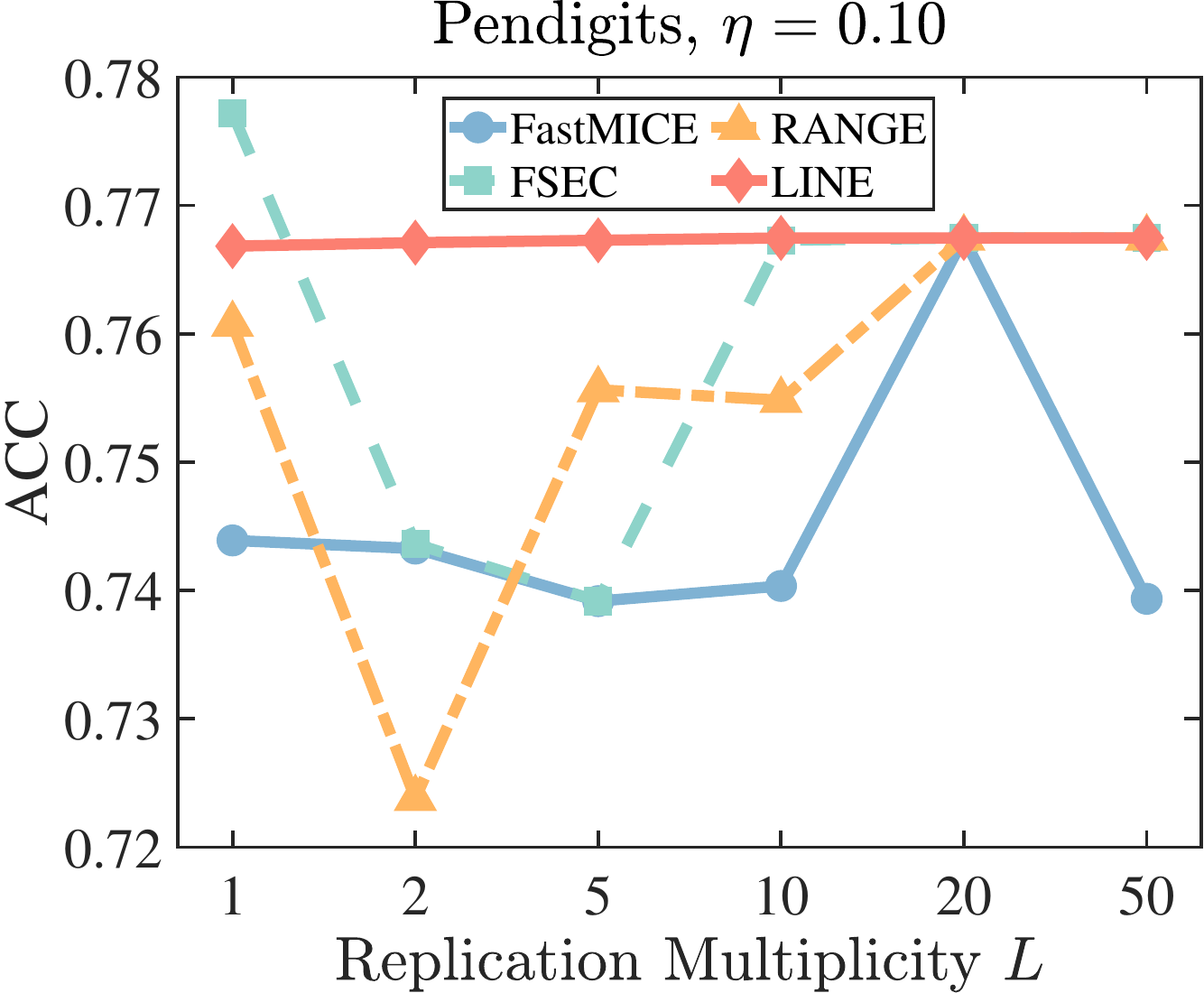}\\
(i) $\eta=0.00$ & (j) $\eta=0.01$ & (k) $\eta=0.05$ & (l) $\eta=0.10$
\end{tabular}

\caption{ACC under different replication multiplicities $L$ and assignment perturbation rates $\eta$ on GesturePhase, SensIT, and Pendigits.}
\label{fig:replication_part3}
\end{figure*}

\begin{figure*}[!t]
\centering
\begin{tabular}{@{}c@{\hspace{.03\linewidth}}c@{\hspace{.03\linewidth}}c@{\hspace{.03\linewidth}}c@{}}
\includegraphics[width=0.22\linewidth]{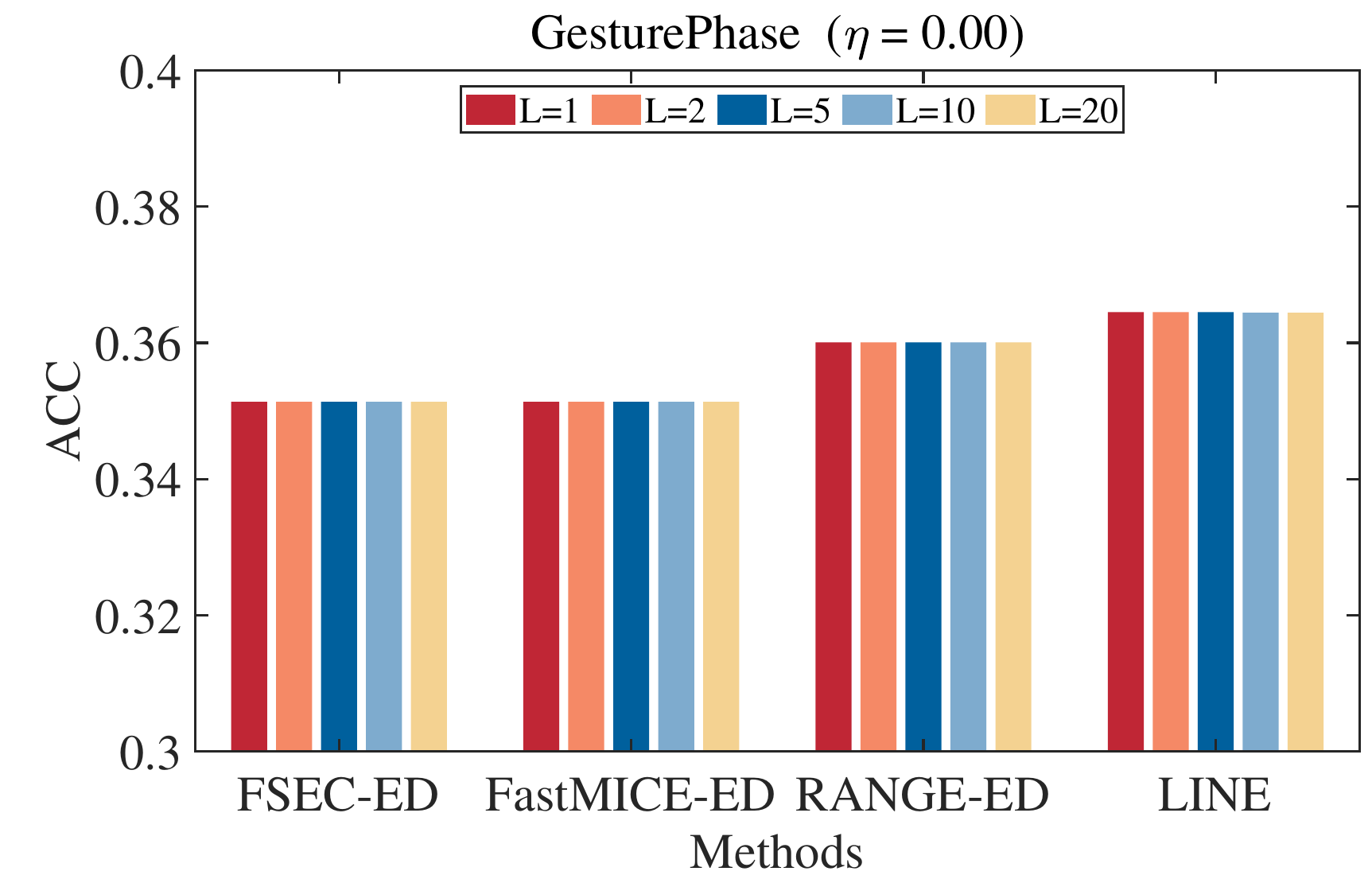}&
\includegraphics[width=0.22\linewidth]{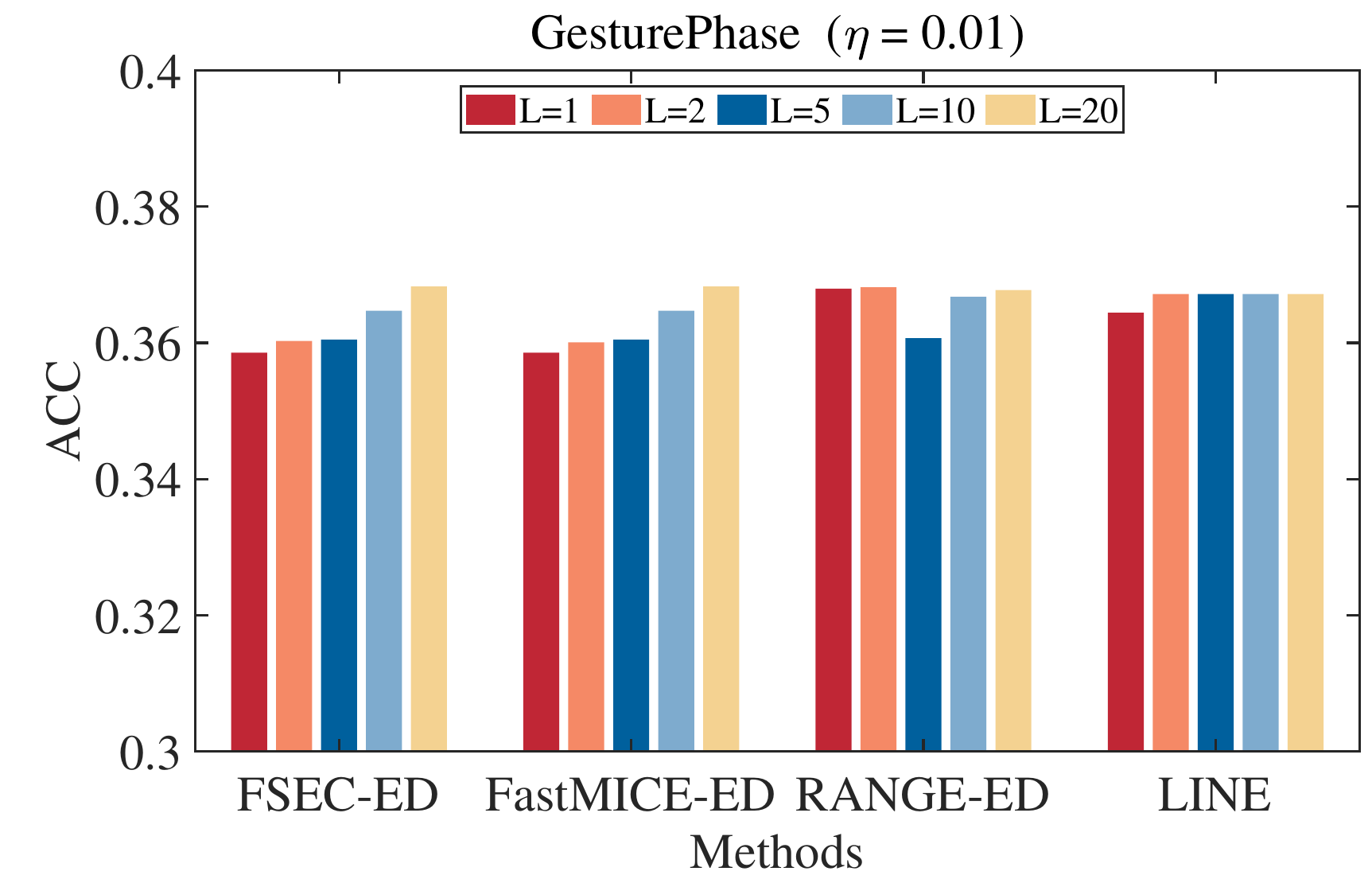}&
\includegraphics[width=0.22\linewidth]{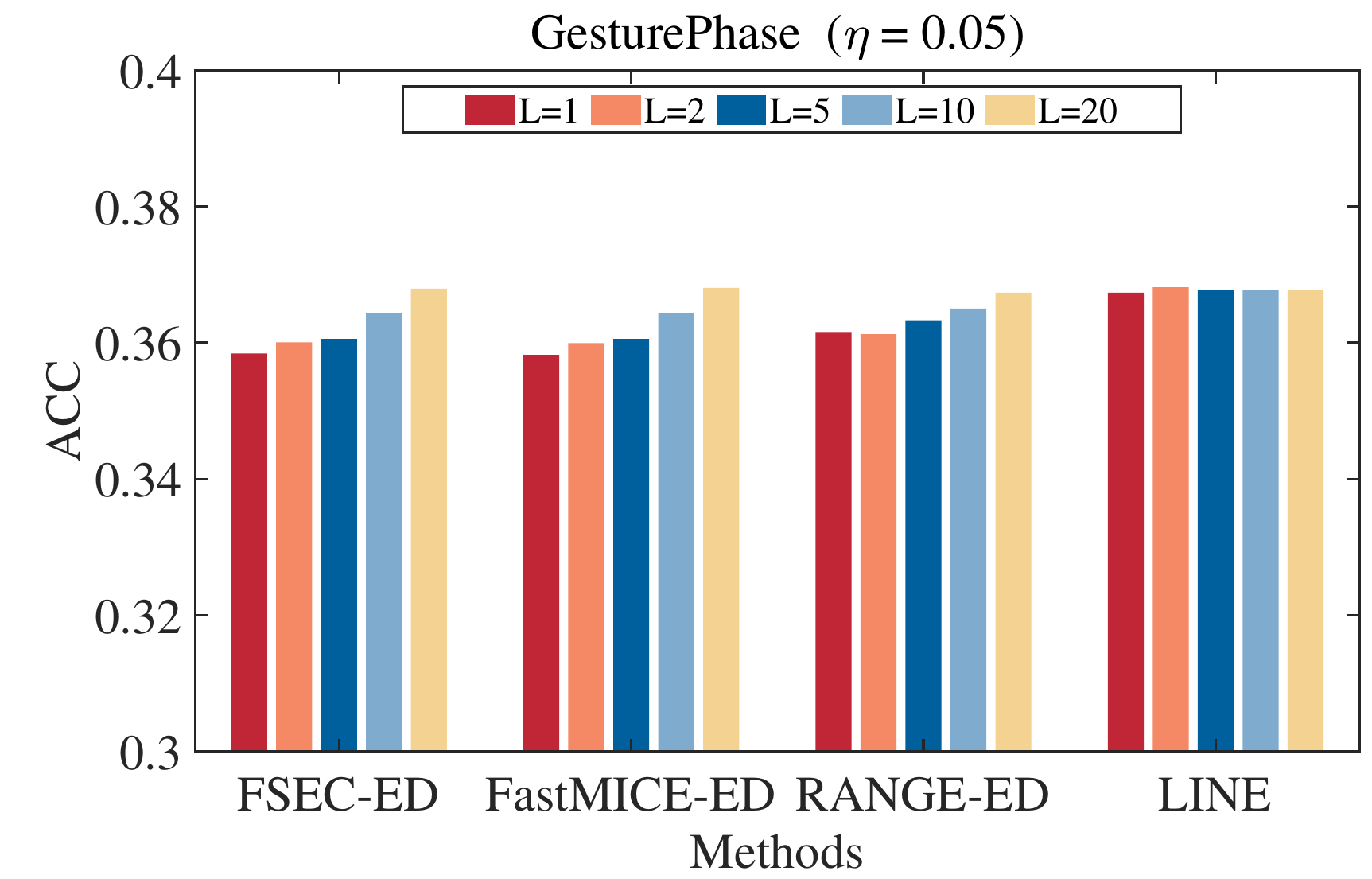}&
\includegraphics[width=0.22\linewidth]{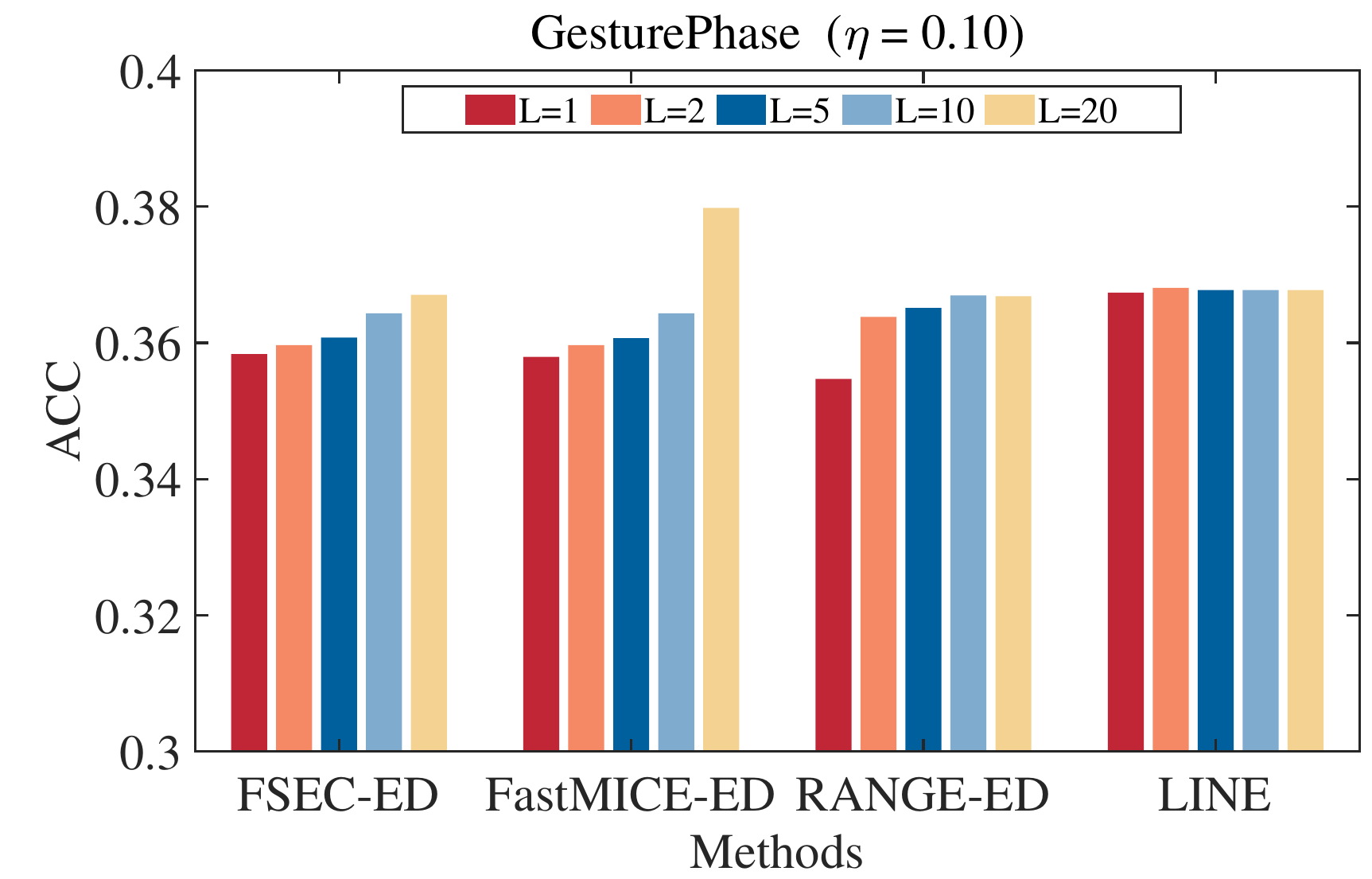}\\
(a) $\eta=0.00$ & (b) $\eta=0.01$ & (c) $\eta=0.05$ & (d) $\eta=0.10$
\end{tabular}

\begin{tabular}{@{}c@{\hspace{.03\linewidth}}c@{\hspace{.03\linewidth}}c@{\hspace{.03\linewidth}}c@{}}
\includegraphics[width=0.22\linewidth]{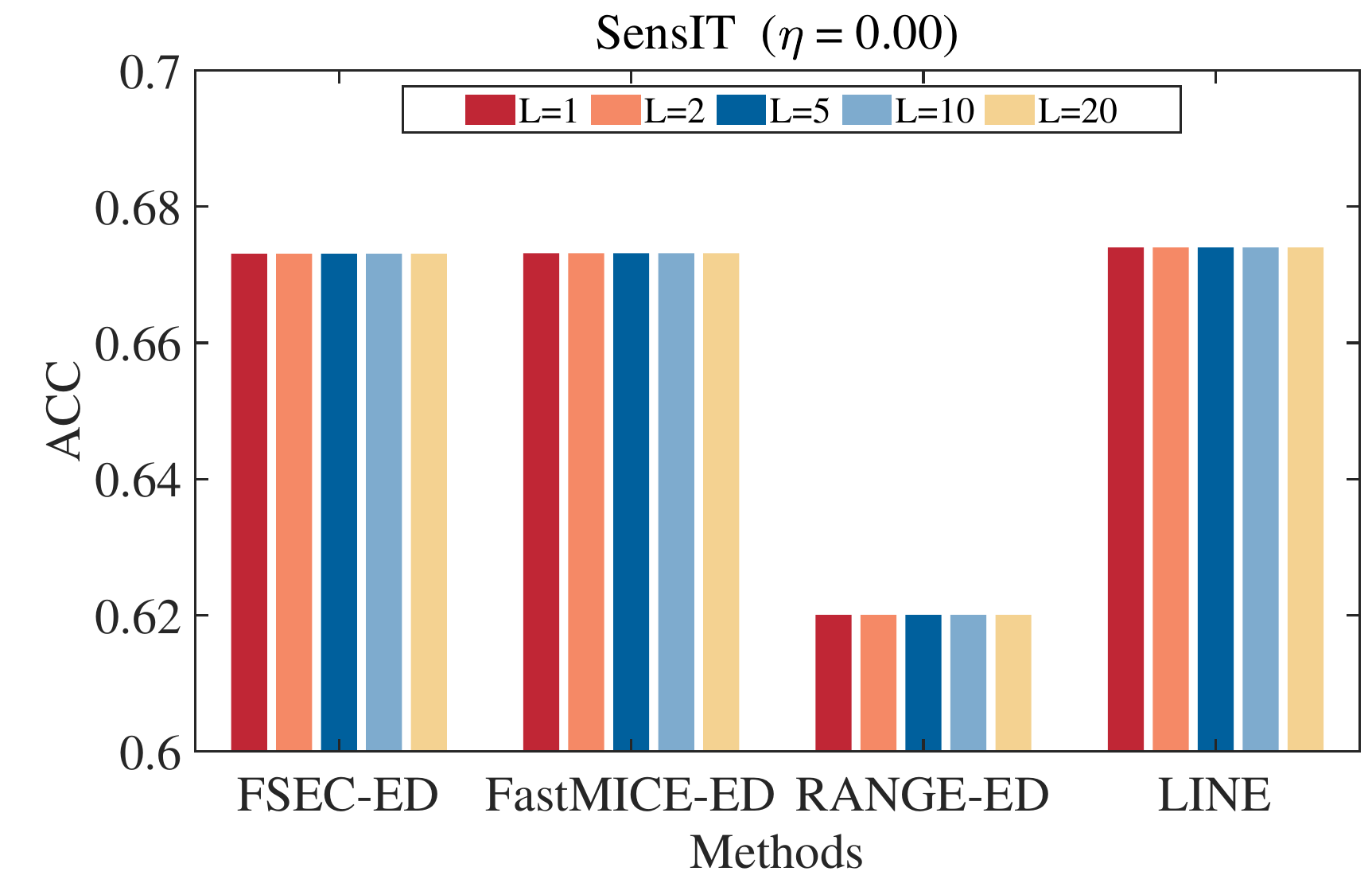}&
\includegraphics[width=0.22\linewidth]{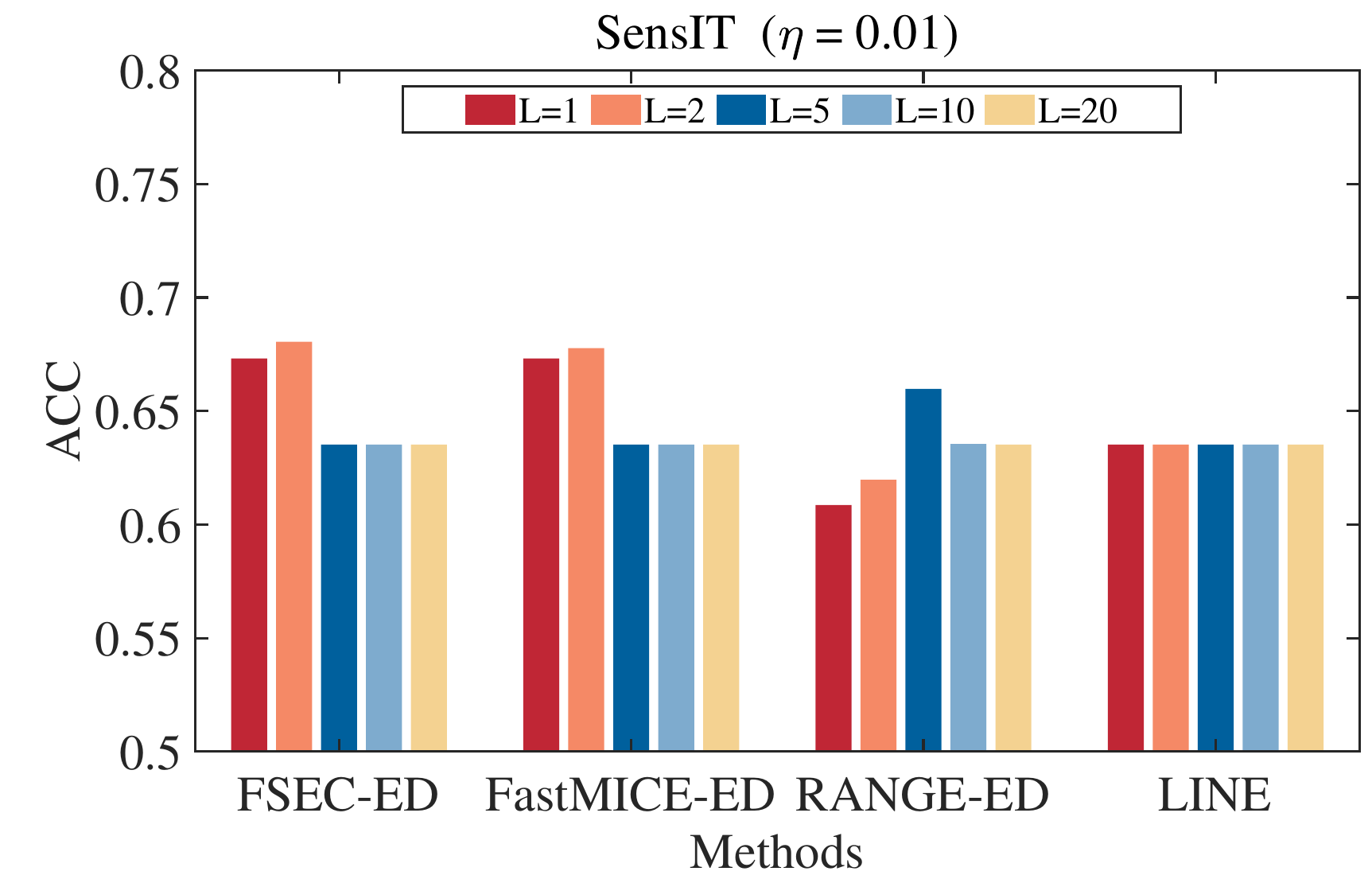}&
\includegraphics[width=0.22\linewidth]{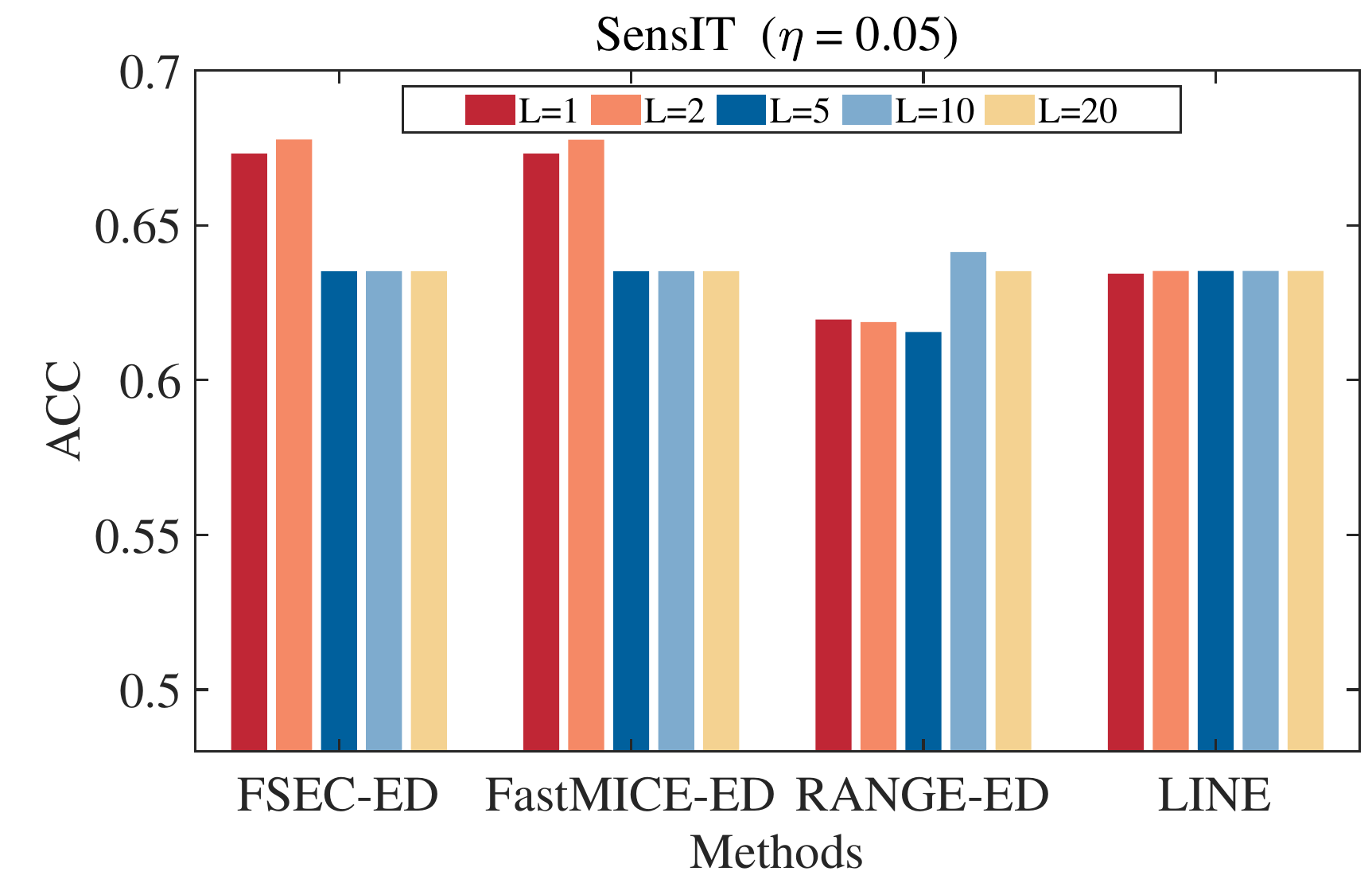}&
\includegraphics[width=0.22\linewidth]{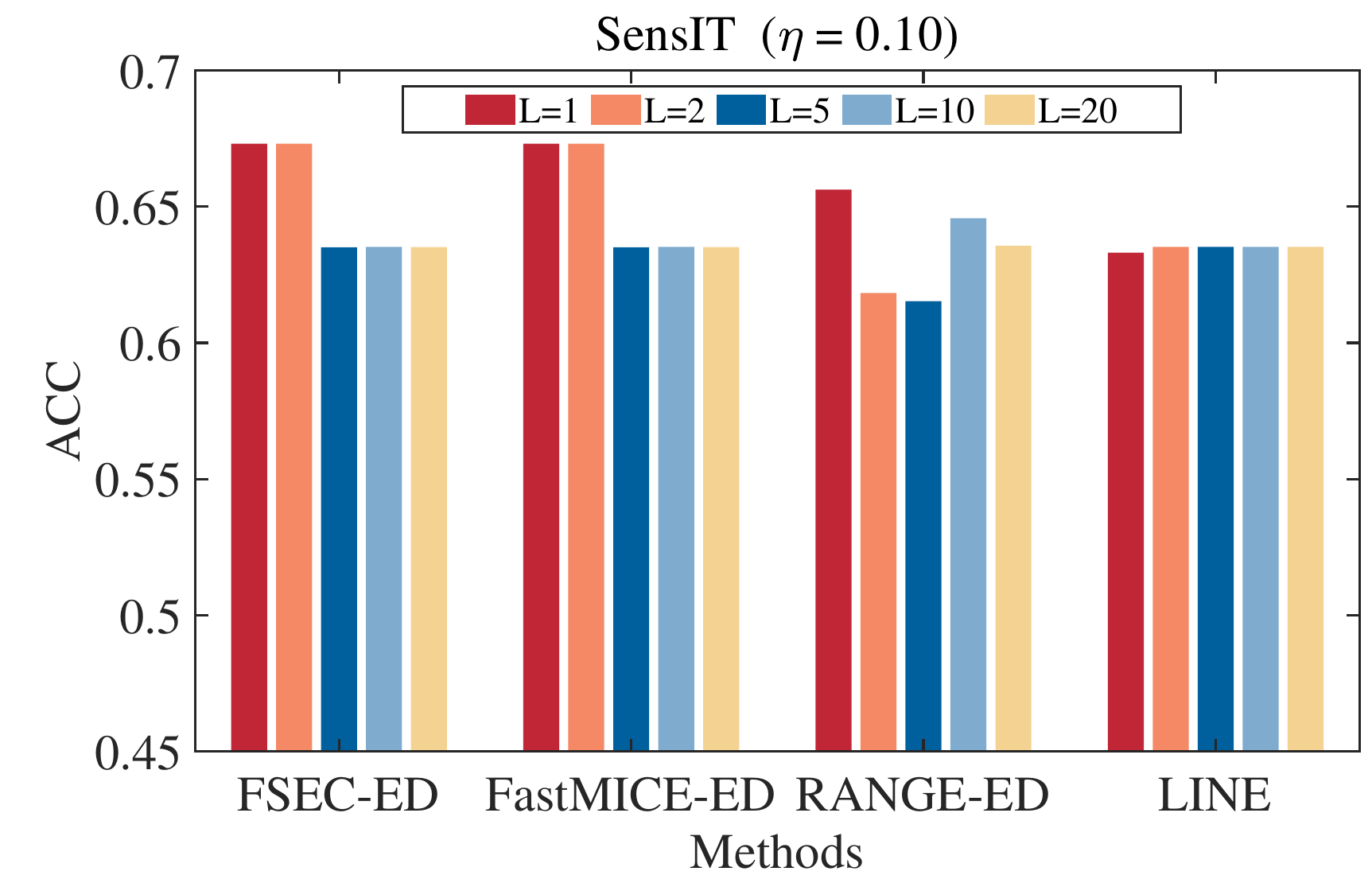}\\
(e) $\eta=0.00$ & (f) $\eta=0.01$ & (g) $\eta=0.05$ & (h) $\eta=0.10$
\end{tabular}

\caption{ACC under different replication multiplicities $L$ after exact deduplication on GesturePhase and SensIT. ED removes decision-equivalent base partitions before consensus clustering. FSEC+ED, FastMICE+ED, and RANGE+ED are compared with \method{}, which does not require explicit duplicate removal.}
\label{fig:exact_dedup}
\end{figure*}
\begin{figure*}[!t]
\centering
\begin{tabular}{@{}c@{\hspace{.015\linewidth}}c@{\hspace{.015\linewidth}}c@{}}
\includegraphics[width=0.32\linewidth]{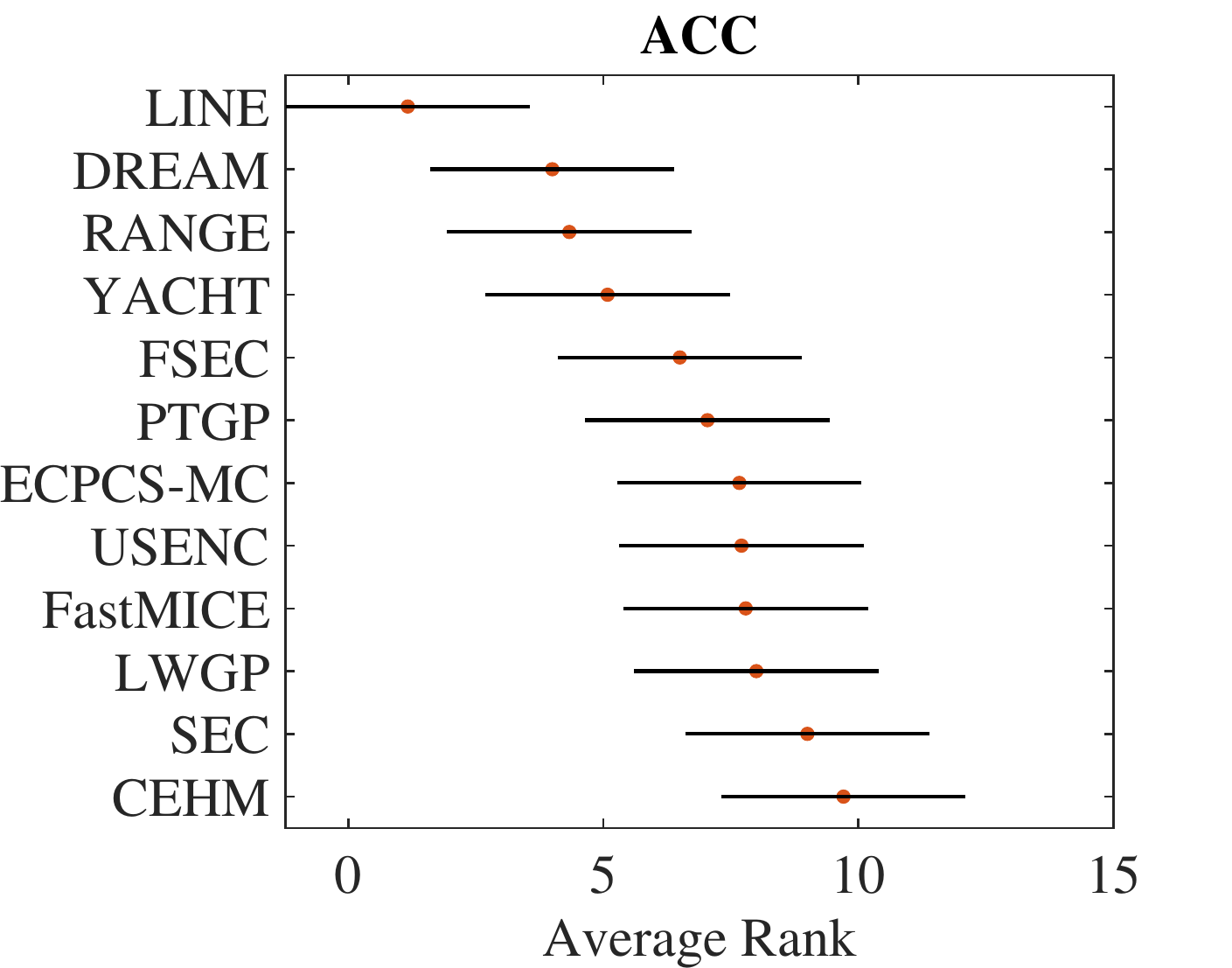}&
\includegraphics[width=0.32\linewidth]{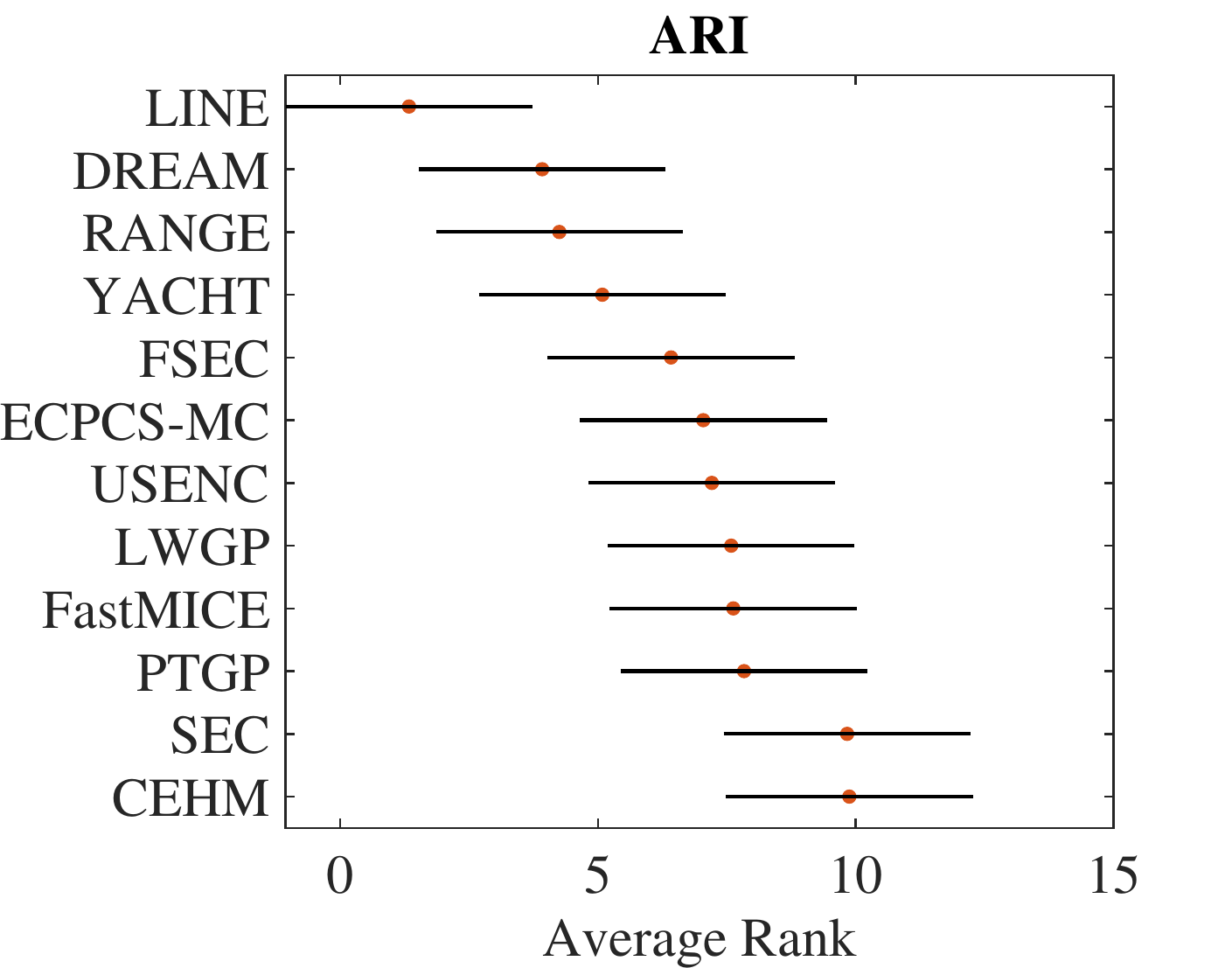}&
\includegraphics[width=0.32\linewidth]{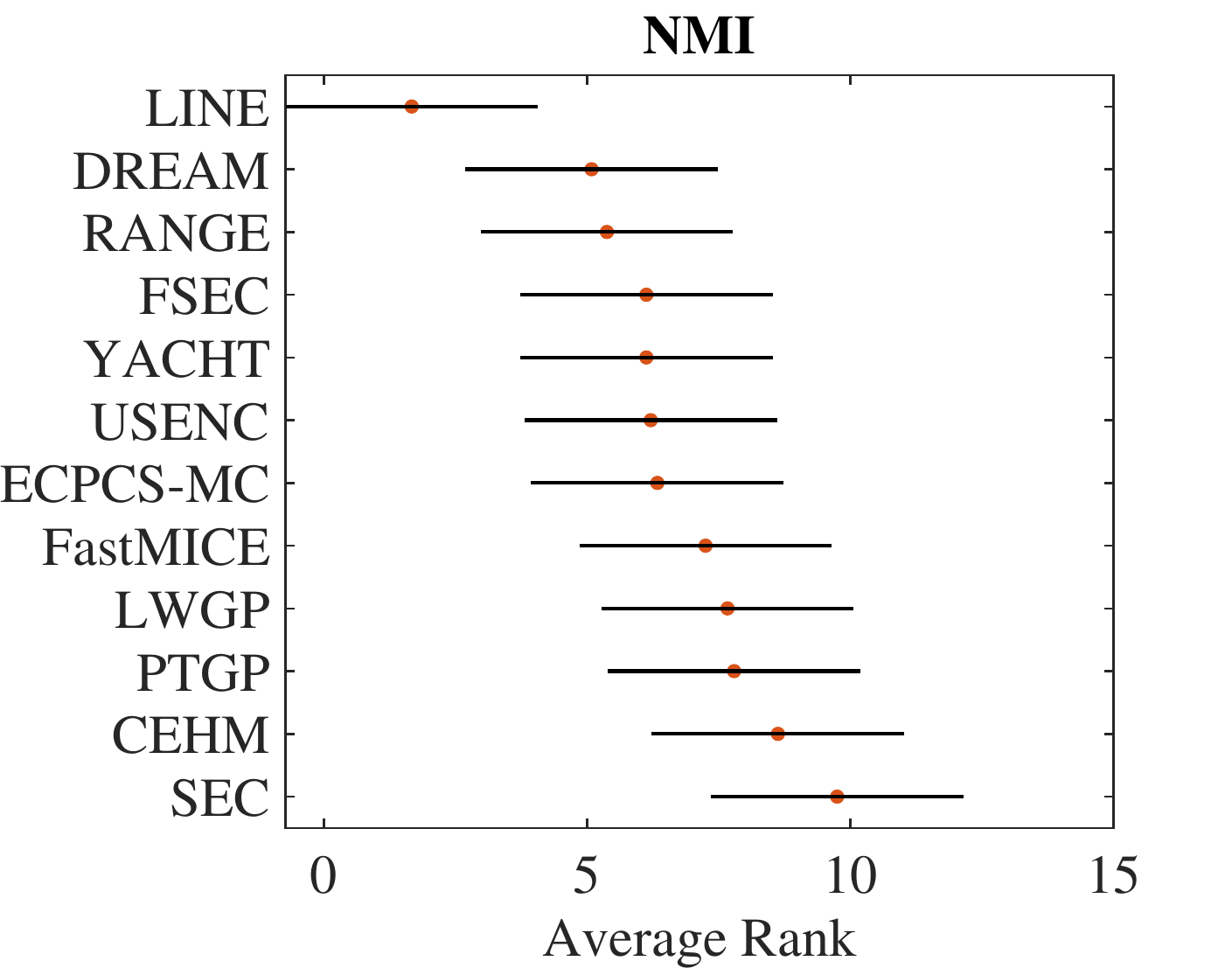}\\
(a) ACC & (b) ARI & (c) NMI
\end{tabular}
\caption{Friedman test with Nemenyi post-hoc comparison. The orange dots denote the average ranks of the compared methods, and the horizontal segments indicate the corresponding critical-distance intervals. Non-overlapping intervals indicate statistically significant differences. Lower ranks indicate better performance.}
\label{fig:friedman}
\end{figure*}
\begin{figure*}[!t]
\centering
\begin{tabular}{@{}c@{\hspace{.03\linewidth}}c@{\hspace{.03\linewidth}}c@{\hspace{.03\linewidth}}c@{}}
\includegraphics[width=0.22\linewidth]{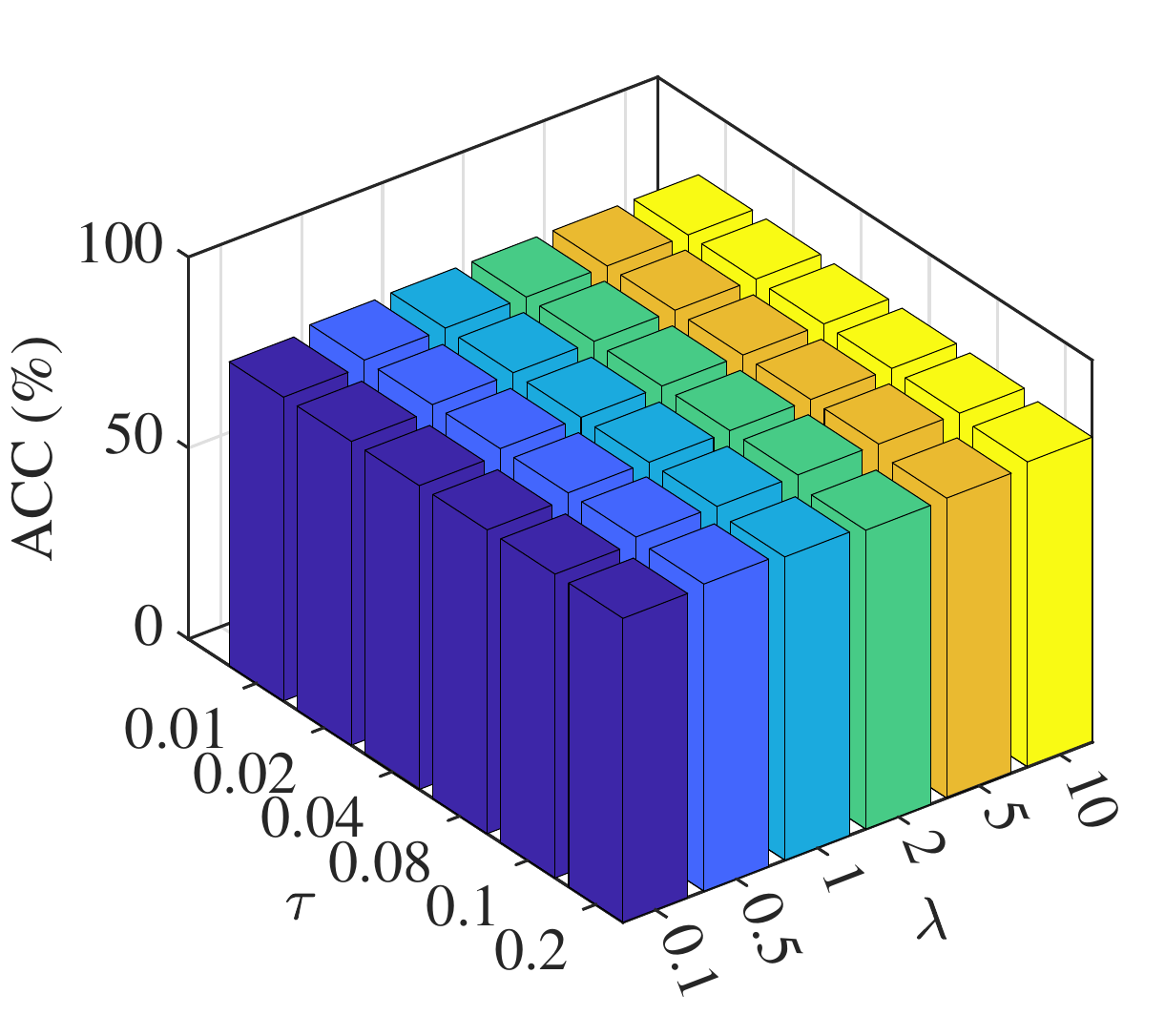}&
\includegraphics[width=0.22\linewidth]{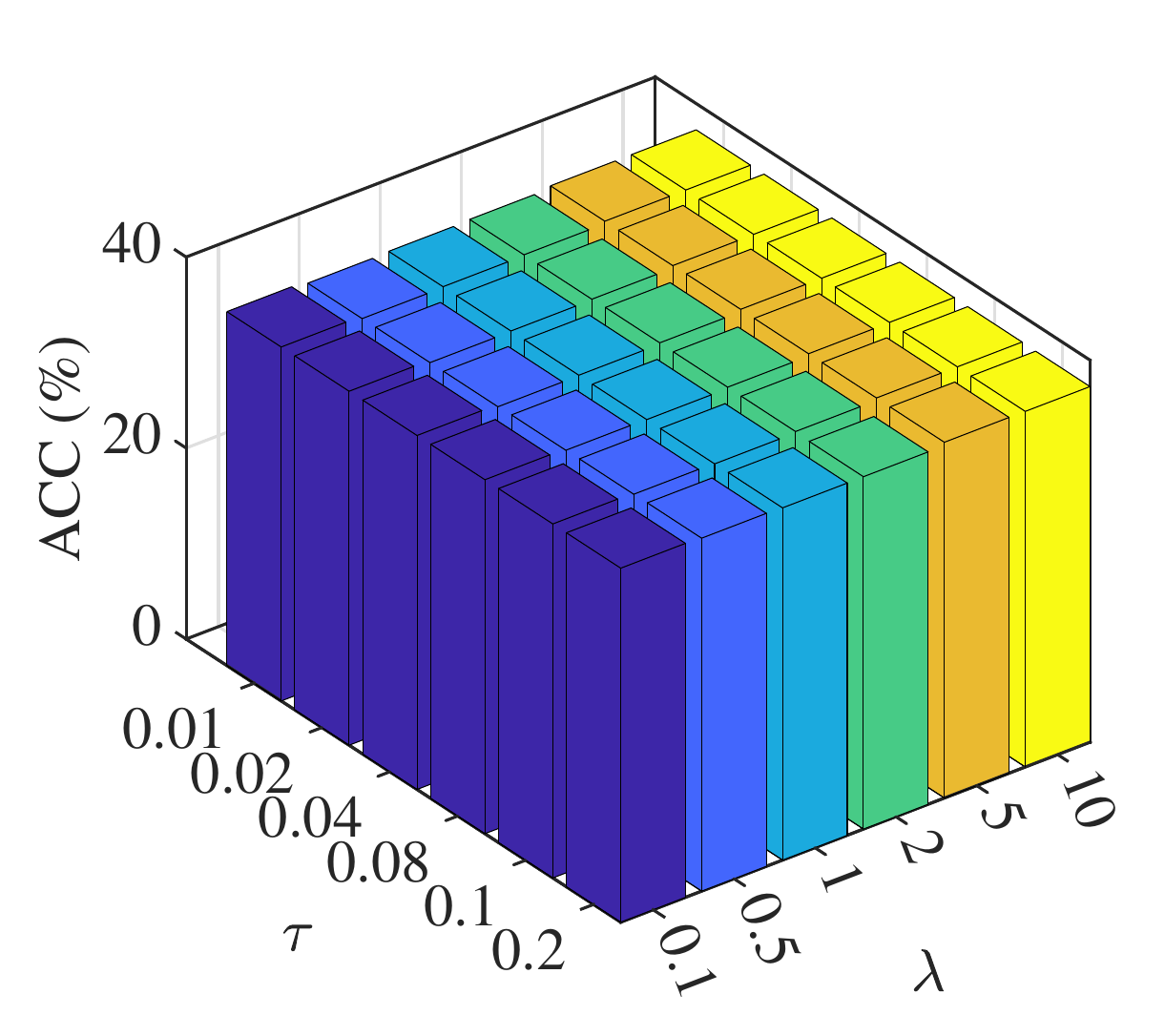}&
\includegraphics[width=0.22\linewidth]{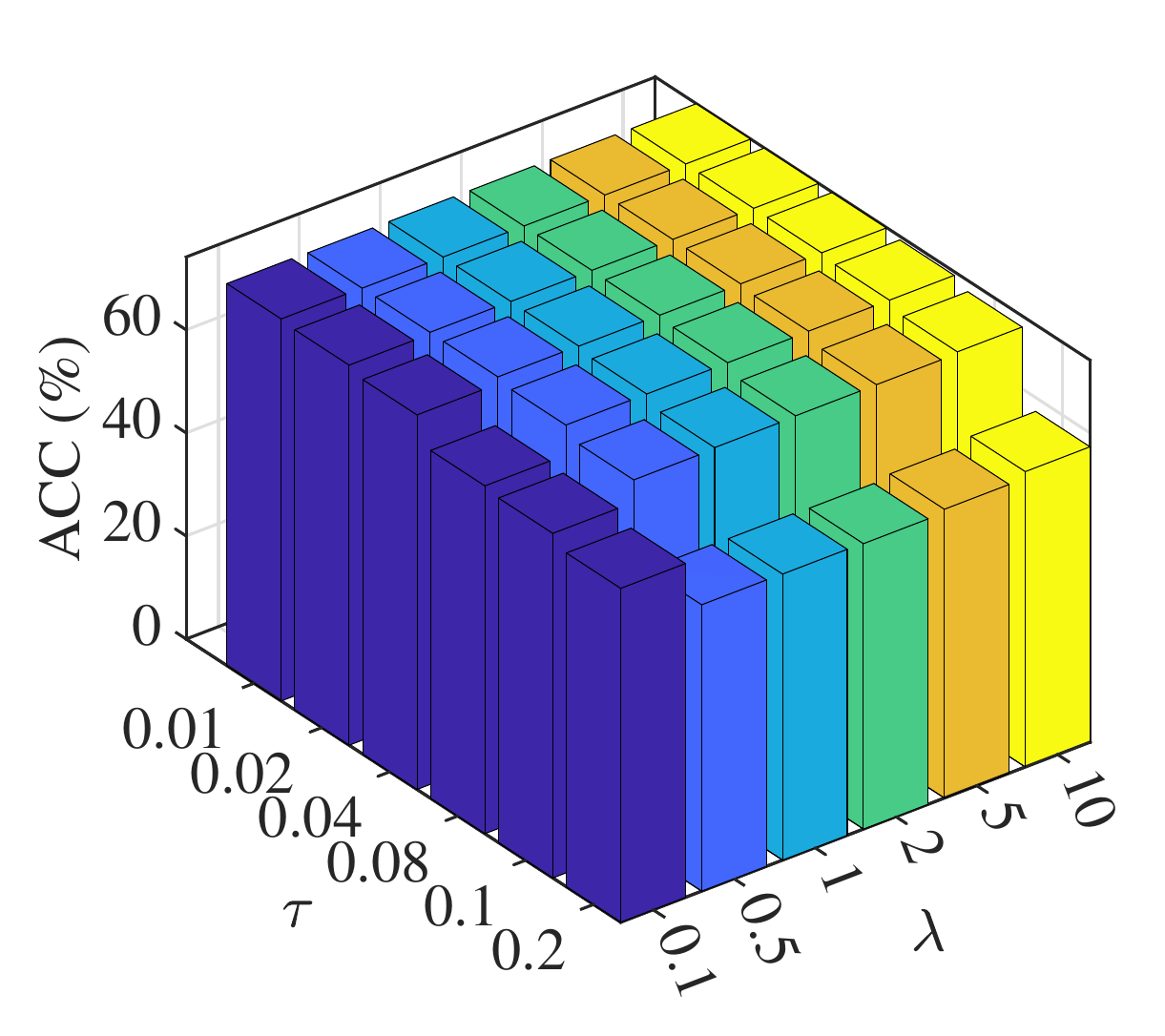}&
\includegraphics[width=0.22\linewidth]{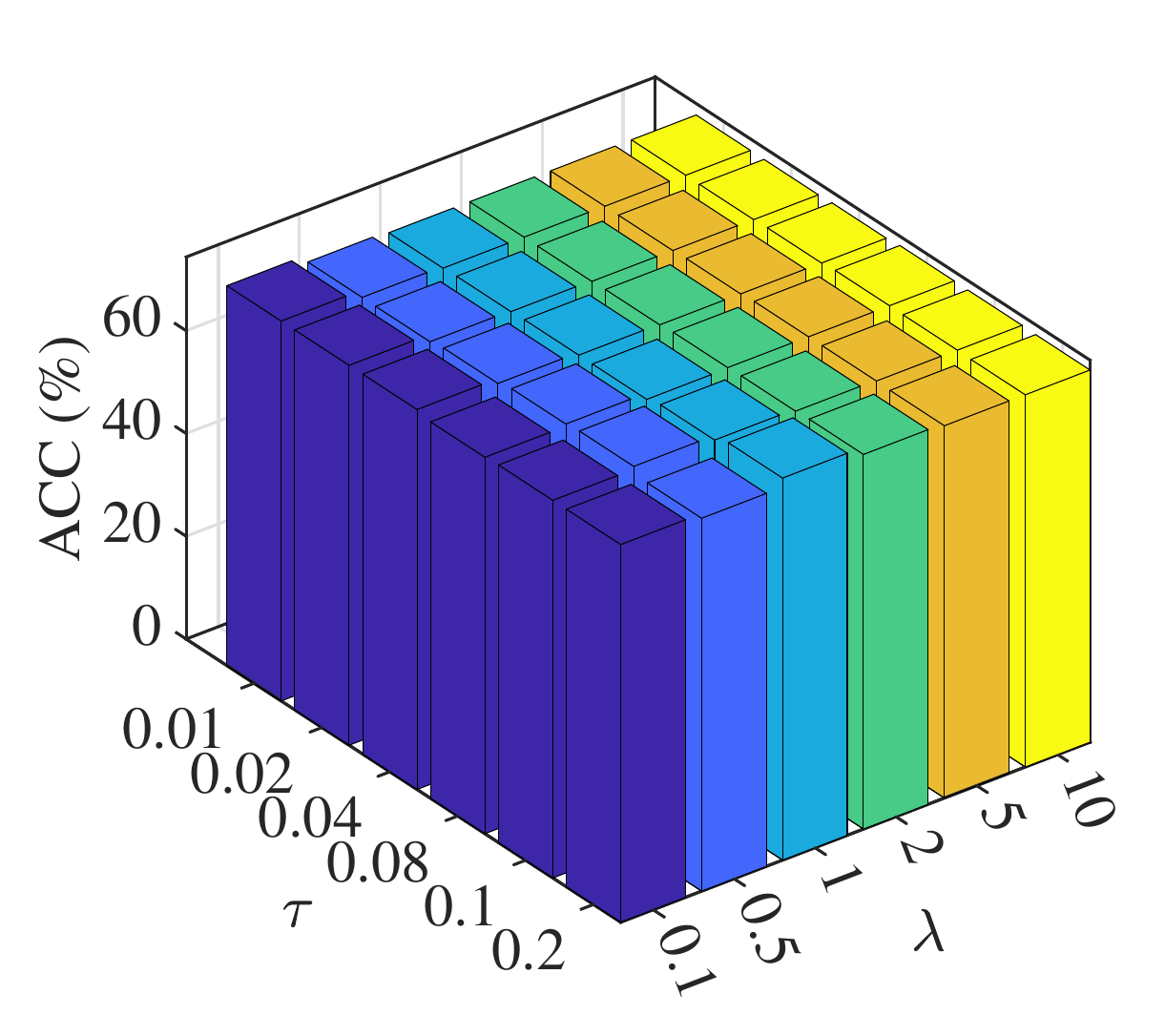}\\
(a) Optdigits & (b) GesturePhase & (c) ALOI100 & (d) Pendigits
\end{tabular}
\begin{tabular}{@{}c@{\hspace{.03\linewidth}}c@{\hspace{.03\linewidth}}c@{\hspace{.03\linewidth}}c@{}}
\includegraphics[width=0.22\linewidth]{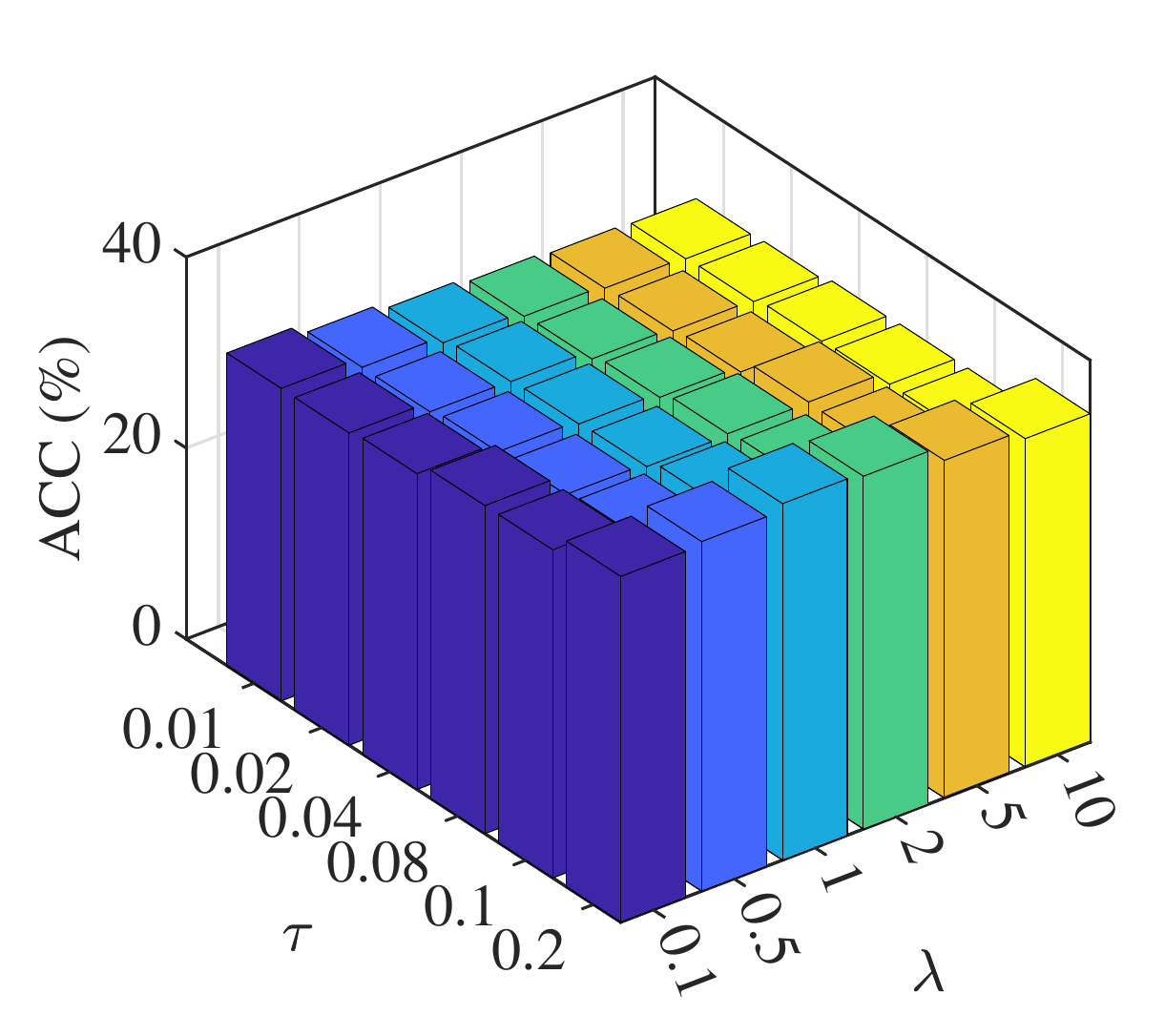}&
\includegraphics[width=0.22\linewidth]{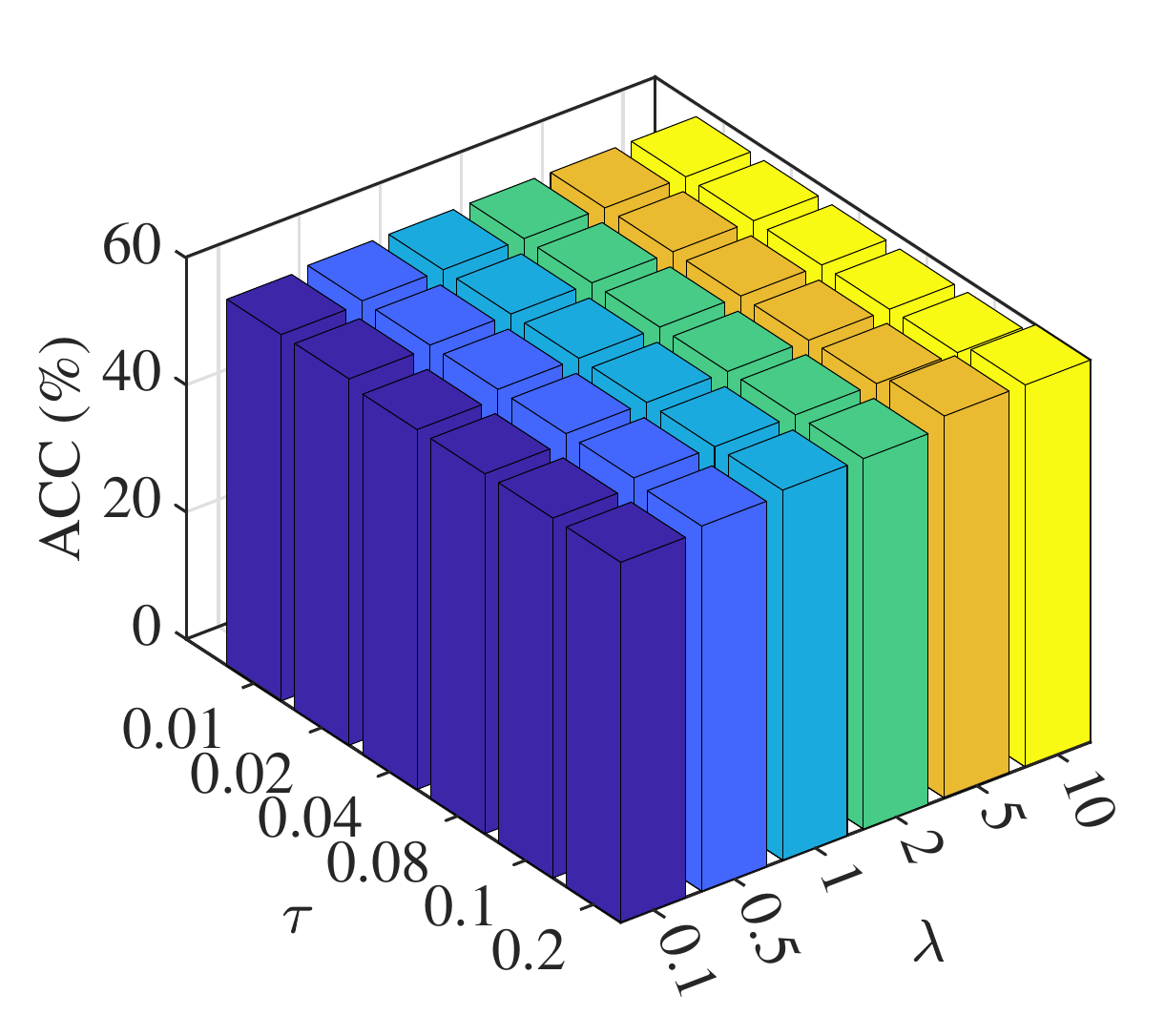}&
\includegraphics[width=0.22\linewidth]{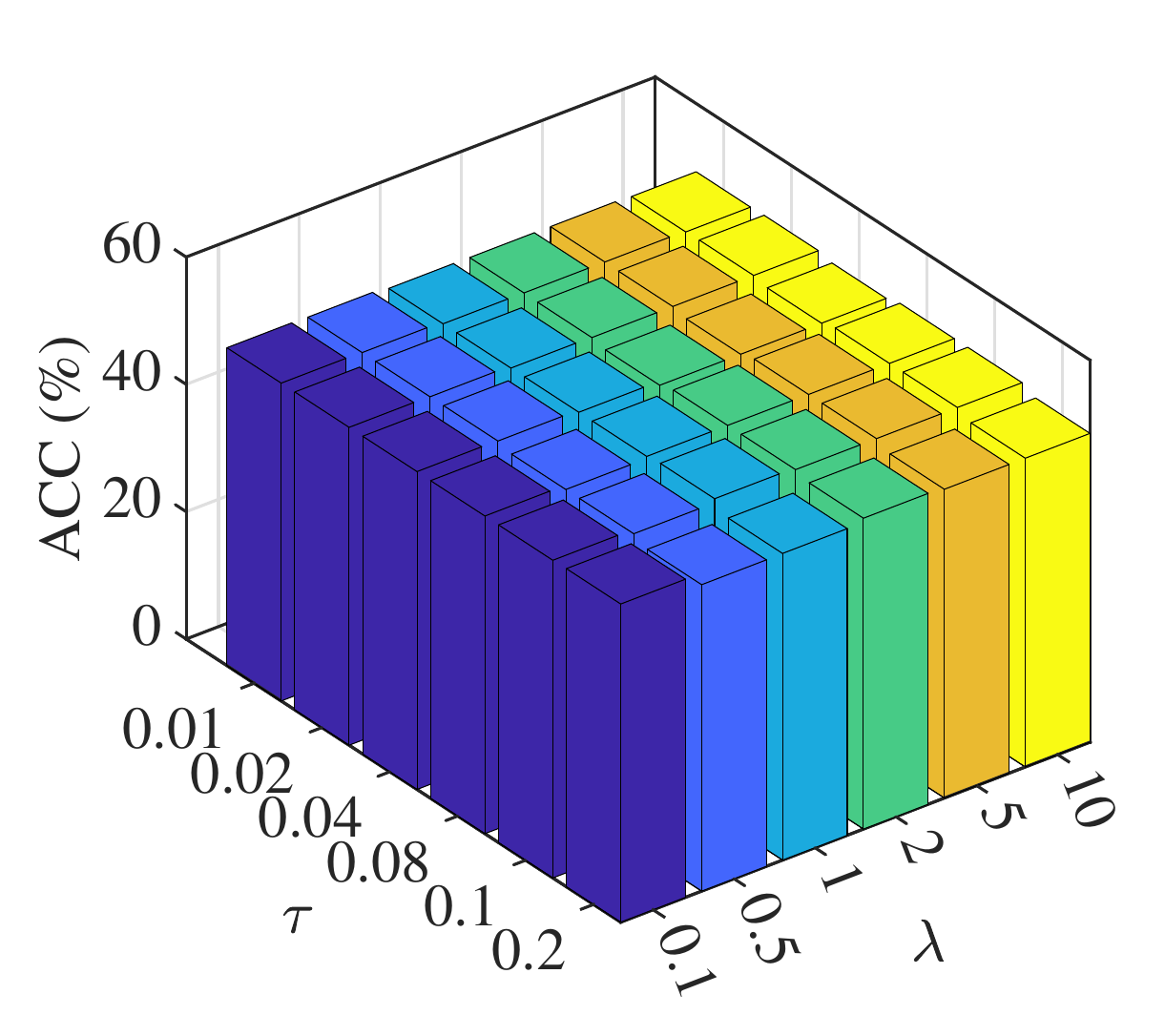}&
\includegraphics[width=0.22\linewidth]{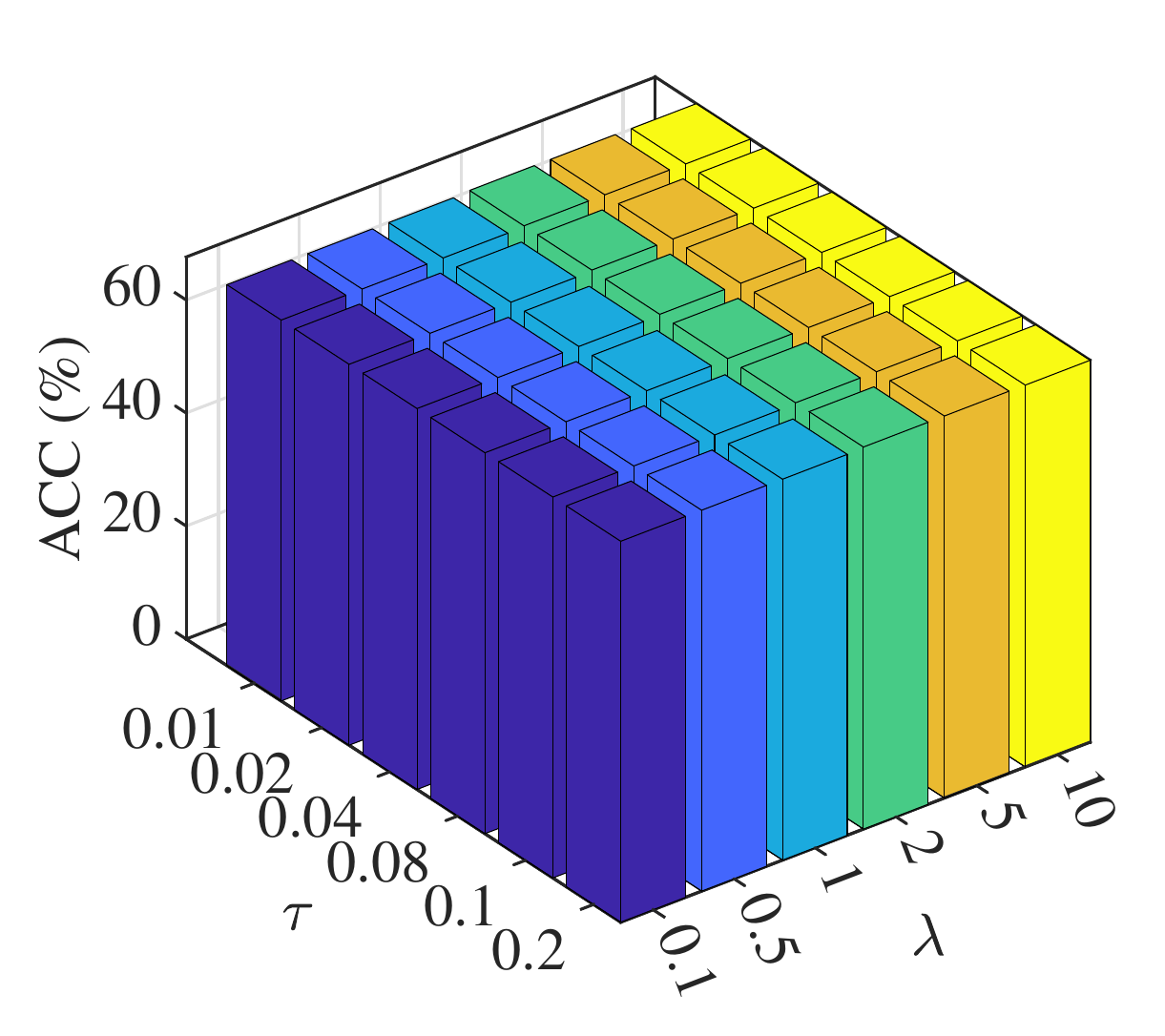}\\
(e) Nursery & (f) DryBean & (g) JungleChess2pcs & (h) SensIT
\end{tabular}
\begin{tabular}{@{}c@{\hspace{.03\linewidth}}c@{\hspace{.03\linewidth}}c@{\hspace{.03\linewidth}}c@{}}
\includegraphics[width=0.22\linewidth]{figure/EMNIST_hyper}&
\includegraphics[width=0.22\linewidth]{figure/MHEALTH_hyper}&
\includegraphics[width=0.22\linewidth]{figure/NFTON_hyper}&
\includegraphics[width=0.22\linewidth]{figure/KDDCUP_hyper}\\
(i) EMNIST & (j) MHEALTH & (k) NF-ToN-IoT & (l) KDDCup99
\end{tabular}
\caption{ACC w.r.t. $\tau$ and $\lambda$.}
\label{fig:parameter_all}
\end{figure*}
\section{Additional Experimental Results}
\label{app:additional_experiments}

\subsection{Replication Robustness on Additional Datasets}
Figures~\ref{fig:replication_part1}--\ref{fig:replication_part3} provide the replication results on additional datasets using the same protocol as Section~\ref{sec:experiments}. Across these datasets, \method{} generally shows smaller performance variation as the replication multiplicity increases. The behavior remains stable across the tested perturbation rates, while the competing methods are more sensitive to repeated or near-repeated decisions on several datasets. These results complement the main-text experiment and show that the observed multiplicity robustness is consistent across different data scales and cluster granularities.

To further examine whether simple preprocessing can resolve the multiplicity issue, we compare \method{} with three competing methods equipped with exact deduplication (ED), namely FSEC+ED, FastMICE+ED, and RANGE+ED. Before consensus clustering, ED removes base partitions that induce exactly the same clustering decision, while treating label-permuted representations of the same partition as equivalent. As shown in Figure~\ref{fig:exact_dedup}, when $\eta=0$, exact replicas can be removed directly, and the resulting performance is consequently almost insensitive to $L$. This indicates that exact deduplication can mitigate multiplicity effects when the repeated clustering decisions are exactly identical. Once the replicas are perturbed, however, they are no longer exactly equivalent and therefore remain in the ensemble. Under $\eta\in\{0.01,0.05,0.10\}$, the deduplicated competing methods again exhibit noticeable variation as $L$ increases, whereas \method{} remains substantially more stable. Moreover, ED relies on an explicit preprocessing step that collapses exactly equivalent partitions before consensus learning. In contrast, \method{} operates directly on the supplied ensemble without removing partition columns: equivalent decisions are retained in the input representation, while their contribution to the objective depends only on the aggregate mass of the corresponding decision-equivalence class. Consequently, exact multiplicity is neutralized within the consensus model rather than through hard removal. More importantly, when repeated decisions are only approximately equivalent, exact deduplication can no longer collapse them, whereas the redundancy geometry in \method{} continues to characterize their dependence. These results show that exact deduplication can handle literal repetitions to some extent, but does not provide the same robustness once redundant decisions become near-repeated rather than exactly identical.
\subsection{Statistical Significance Analysis}
To further assess the overall statistical differences among the compared methods, we conduct the Friedman test followed by the Nemenyi post-hoc comparison. The average rank of each method is calculated over the evaluated datasets, where a lower rank indicates better overall performance. As shown in Figure~\ref{fig:friedman}, \method{} achieves the best average rank among all competing methods, demonstrating its consistently favorable performance across different datasets. The critical-distance intervals further provide a statistical comparison between methods, where non-overlapping intervals indicate significant performance differences. These results complement the dataset-wise comparisons and provide additional evidence for the overall effectiveness of \method{}.
\subsection{Parameter Sensitivity on All Datasets}
Figure~\ref{fig:parameter_all} reports the complete sensitivity results for $\tau$ and $\lambda$ on all twelve datasets. Performance remains relatively stable over broad parameter regions on most datasets, although more noticeable variations occur on ALOI100, Nursery, and MHEALTH. Overall, relatively small $\tau$ and moderate $\lambda$ values tend to yield favorable performance across datasets, with $\tau\in[0.01,0.04]$ and $\lambda\in[2,5]$ providing a consistently effective range.
\end{document}